\documentclass[preprint,12pt,nopreprintline]{elsarticle}
\usepackage[a4paper,margin=1in]{geometry}

\usepackage{amsmath}
\usepackage{amssymb}
\usepackage{amsthm}
\usepackage{bm}

\usepackage{algpseudocode}
\usepackage{algorithm}

\usepackage{subcaption}
\usepackage[section]{placeins}
\usepackage{booktabs}
\usepackage{multirow}
\usepackage{tabularx}
\usepackage{array}

\usepackage{makecell}
\usepackage{microtype}
\usepackage[hidelinks]{hyperref}
\hypersetup{pdftitle={Convergence-theory-aligned learning for multigrid smoothers: generalization from minimal data},pdfauthor={Cuong T. Nguyen, Suvranu De}}

\biboptions{sort&compress}

\begin{document}

\begin{frontmatter}

\title{Convergence-theory-aligned learning for multigrid smoothers: generalization from minimal data}

\author[label1]{Cuong T. Nguyen\corref{cor}}
\cortext[cor]{Corresponding author.}\ead{cnguyen@eng.famu.fsu.edu}
\author[label1]{Suvranu De}

\affiliation[label1]{
	organization={Florida Agricultural and Mechanical University--Florida State University College of Engineering},
    addressline={2525 Pottsdamer St.},
    city={Tallahassee},
    postcode={32310},
    state={FL},
    country={USA.}}

\begin{abstract}

\noindent
Machine learning for partial differential equations has largely focused on replacing the numerical solution process with learned approximations. Physics-informed neural networks typically require problem-specific optimization, while neural operators learn solution maps over problem families but commonly require substantial offline solution data; neither automatically inherits the convergence and error-control properties of classical numerical methods. A complementary strategy retains the numerical discretization and solver while learning selected components that are difficult to design or tune. However, existing approaches do not consistently train learned solver components in the algorithmic context that determines their contribution to convergence, creating a potential mismatch between the training objective and the component’s numerical role. We formulate Convergence-Theory-Aligned Learning (CTAL) to address this mismatch by using convergence analysis to determine both the quantity to be optimized and the algorithmic context in which it is evaluated.\\

\noindent
We realize CTAL for multigrid, where smoothing and coarse-grid correction have complementary roles. Rather than training the smoother as an isolated relaxation map, we train a nonlinear graph neural network smoother inside a complete two-grid cycle by minimizing the resulting energy contraction over high-pass-filtered random errors. Coarse-grid correction therefore enters the training pathway directly, so the smoother is optimized for its contribution to the complete two-grid convergence mechanism. Training requires neither PDE solution data nor precomputed smoother targets and is performed on a single small two-grid problem. Despite this limited training scale, the learned smoother transfers without retraining to multilevel preconditioners for Flexible GMRES on problems nearly five orders of magnitude larger and across the tested variations in mesh resolution, geometry, boundary conditions, forcing function, and hierarchy depth. For two- and three-dimensional Poisson problems, Krylov iteration counts remain essentially mesh independent over the tested refinement sequences. Relative to the same network trained to imitate classical smoothers, CTAL yields lower empirical contraction measures and fewer Krylov iterations. For a two-dimensional plane-strain linear elasticity problem, a separately trained network with the same architecture also yields essentially mesh-independent Krylov iteration counts for systems with up to 2.09 million unknowns.
\end{abstract}


\end{frontmatter}

\section{Introduction}\label{sec:introduction}
\noindent
Machine learning for partial differential equations has largely focused on learned approximations of solutions or solution operators \cite{lagaris1998artificial, raissi2019physics, lu2021deeponet, kovachki2023neural}.
Physics-informed neural networks typically require problem-specific optimization,
whereas neural operators learn solution maps over problem families but commonly require substantial offline solution data.
These approaches can be effective surrogates, but their approximation error is part of the computed answer
and they do not automatically inherit the convergence and error-control properties of classical discretization and solution methods \cite{de2024numerical}.
A complementary strategy retains the numerical discretization and solver while learning selected algorithmic components that are difficult to design or tune.\\

\noindent
In solver-augmented learning, the learned component is useful through its effect on the convergence and cost of the complete numerical algorithm \cite{greenfeld2019learning, luz2020learning, huang2022learning, taghibakhshi2023mg, chen2025graph, hausner2025learning, nastorg2024implicit, nastorg2024multi, katrutsa2020black, kuznichov2022learning}.
Existing approaches do not consistently train learned solver components in the algorithmic context that determines this contribution,
creating a potential mismatch between the training objective and the component's numerical role.
We formulate Convergence-Theory-Aligned Learning (CTAL) to address this mismatch by using convergence analysis
to identify both the quantity to be optimized and the algorithmic context in which it should be evaluated.\\

\noindent
CTAL is a design principle where the host algorithm remains explicit, and learning is confined to a parameterized component.
When the outer algorithm provides an independently checkable stopping criterion,
the learned component can be used to reduce the cost of reaching the discrete solution without replacing the discretization itself.
The present work realizes this principle for multigrid smoothing \cite{briggs2000multigrid}
and evaluates the resulting nonlinear multigrid preconditioner with Flexible GMRES (FGMRES) \cite{saad1993flexible}.\\

\begin{figure}[!htbp]
	\centering
	\includegraphics[width=\linewidth]
	{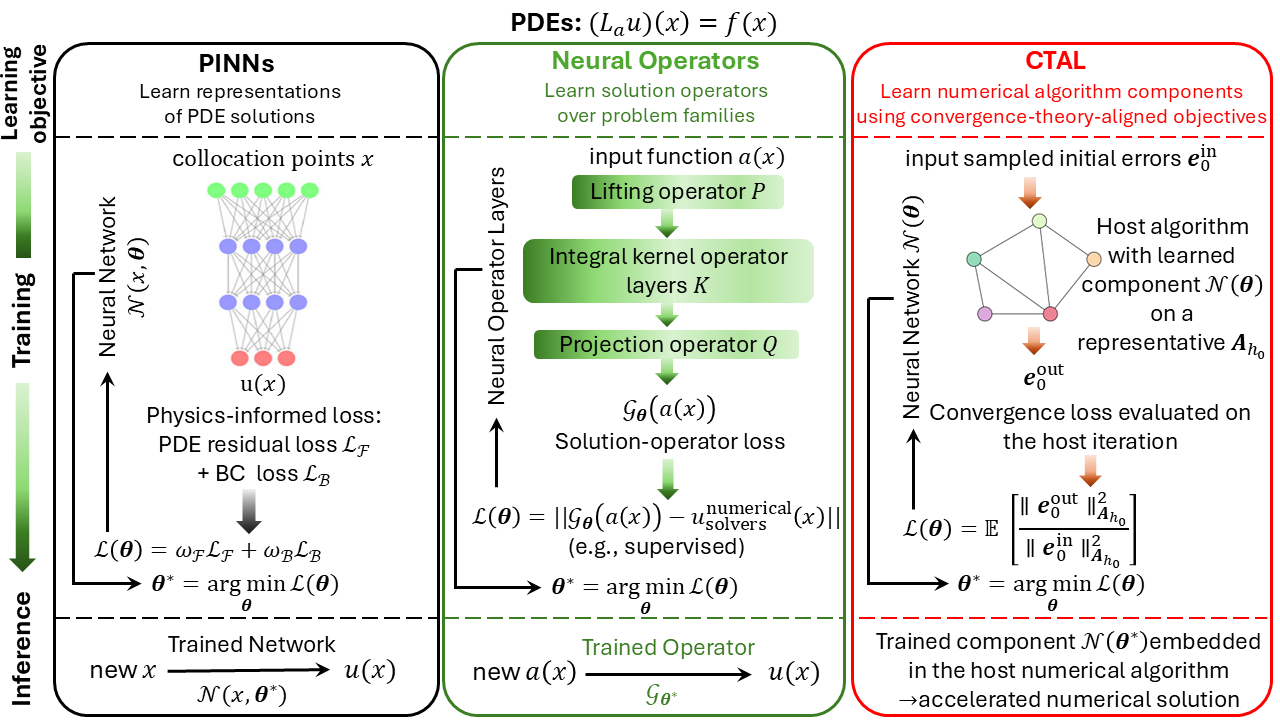}

	\vspace{0.2cm}

	\small
	\resizebox{\linewidth}{!}{%
	\begin{tabular}{lccc}
		\hline
		Feature  & PINNs & Neural Operators & CTAL \\
		\hline
		Learns & Solution & Solution operator & Algorithmic operator \\
		Training objective & PDE residual & Solution approximation & Convergence-theoretic quantity  \\
		Requires solution data & No & Typically & No\\
		Primary output & PDE solution & PDE solution & Accelerated numerical algorithm \\
		\hline
	\end{tabular}}

	\caption{Three paradigms for incorporating machine learning into the numerical solution of partial differential equations.
		Physics-informed neural networks (left) approximate solutions through problem-specific training,
		while neural operators (center) learn solution maps over problem families.
		CTAL (right, this work) instead learns a component of an explicit numerical algorithm.
		In the present realization, the learned component is a multigrid smoother trained using expected one-cycle energy contraction evaluated after a complete two-grid cycle.
		The discrete operators, coarse-grid correction, and outer residual criterion remain explicit numerical components.}
	\label{fig:three paradigms}
\end{figure}

\noindent
Figure~\ref{fig:three paradigms} summarizes the distinction between the three major learning paradigms for partial differential equations: solution learning, solution-operator learning, and solver-augmented learning.
CTAL belongs to the third category: convergence analysis of the host algorithm motivates the training objective,
and the learned component is evaluated in the algorithmic context in which it operates. In the present realization,
the learned component is the multigrid smoother and the relevant context is a complete two-grid cycle.

\noindent
We consider the Poisson equation as a controlled elliptic test problem for developing and evaluating the CTAL realization.
To examine a vector-valued problem with coupled unknowns, we also consider two-dimensional plane-strain linear elasticity.
Continuous piecewise linear finite-element discretization produces large sparse symmetric positive definite systems
whose conditioning deteriorates under mesh refinement \cite{evans2022partial, ciarlet2002finite, brenner2008mathematical, elman2014finite}.
Krylov methods therefore require effective preconditioning to maintain scalable iteration counts \cite{saad1986gmres, benzi2002preconditioning}.\\

\noindent
Multigrid methods are effective solvers and preconditioners for elliptic problems
because smoothing and coarse-grid correction address complementary error components \cite{brandt1977multi, briggs2000multigrid, trottenberg2001multigrid, hackbusch2013multi}.
Classical smoothers such as weighted Jacobi and Gauss-Seidel are inexpensive,
but their effectiveness is problem dependent; more elaborate relaxations can improve convergence at additional implementation or parallelization cost.
This problem dependence motivates learning selected multigrid components,
while the established two-grid theory provides a natural way to evaluate those components in the context that determines multigrid convergence.\\

\noindent
Learning-based methods have already been developed for several components of multigrid methods.
Greenfeld et al. \cite{greenfeld2019learning} and Luz et al. \cite{luz2020learning} learn prolongation operators using unsupervised objectives and demonstrate transfer beyond the training scale.
Huang, Li, and Xi \cite{huang2022learning} learn CNN smoothers on small problems using a supervised loss derived from multigrid convergence theory. Taghibakhshi et al. \cite{taghibakhshi2023mg} use an unsupervised objective to learn parameters for two-level domain-decomposition methods on graphs. Convergence-informed optimization is also explicit in the stochastic spectral-radius functional of Katrutsa et al. \cite{katrutsa2020black} and in Kuznichov's two-grid/Gelfand-formula training of relaxation parameters \cite{kuznichov2022learning}.
What remains less developed is the direct training of a learned solver component in the algorithmic context that determines its numerical role.
For smoothers, this distinction is important: supervised smoother learning \cite{huang2022learning} optimizes against a prescribed target, while Kuznichov \cite{kuznichov2022learning} evaluates a prescribed relaxation parameterization through a two-grid convergence objective.
The former does not train through coarse-grid correction, whereas the latter incorporates the two-grid iteration but restricts learning to parameters of a predefined relaxation scheme.\\

\noindent
CTAL addresses this gap by aligning both the training quantity and the context in which it is evaluated with the convergence mechanism of the host algorithm. In multigrid, smoothing and coarse-grid correction have complementary roles:
the smoother need not reduce all error components uniformly, but should act effectively on errors not removed by coarse-grid correction.
We therefore train the nonlinear GNN smoother inside the complete two-grid cycle,
with coarse-grid correction explicitly in the training pathway.
The loss consequently measures the energy contraction of the combined smoothing-coarse-grid mechanism rather than the performance of the smoother in isolation.
This is the specific realization of CTAL considered here.
Because the learned smoother is nonlinear,
the loss is formulated as a stochastic one-cycle energy-contraction functional
and is not interpreted as the induced norm or spectral radius of a fixed linear error-propagation operator.\\

\noindent
A graph neural network is a natural parameterization for this realization because finite-element stiffness matrices define sparse graphs and multigrid smoothing is local. Shared message-passing parameters make the smoother independent of the global number of degrees of freedom,
while Jacobi scaling provides a consistent representation across mesh refinement \cite{davis2006direct, scarselli2008graph, battaglia2018relational}.
These architectural properties support transfer, but the paper does not attribute transfer to architecture alone;
the numerical studies separately examine the effect of the CTAL objective.\\

\noindent
Related work has also learned preconditioners more directly.
Chen \cite{chen2025graph} develops graph neural preconditioners for sparse systems,
H\"ausner et al. \cite{hausner2025learning} learn incomplete-factorization preconditioners for GMRES,
and Nastorg et al. \cite{nastorg2024implicit, nastorg2024multi} develop implicit and multilevel GNN solvers/preconditioners.
These works reinforce the value of solver-augmented learning, but they differ in the learned object, training objective, and deployment setting.
The comparison relevant here is therefore not `learning versus no learning,'
but how a learned numerical component is trained relative to the convergence mechanism of its host algorithm.\\

\noindent
The strongest empirical question for the present realization is whether a smoother trained on a small hierarchy
remains effective far outside the training scale.
Classical multigrid motivates this possibility because smoothing is local
and two-grid convergence can remain bounded under refinement when appropriate smoothing and approximation properties are maintained \cite{brandt1977multi, briggs2000multigrid, trottenberg2001multigrid, hackbusch2013multi}.
CTAL exploits this structure rather than assuming that a generic neural network will extrapolate with problem size.
The experiments therefore emphasize unchanged deployment of the trained smoother,
Krylov iteration counts under refinement, and sensitivity to the training objective.\\

\noindent
As the first realization of CTAL, we learn only the smoother in an otherwise classical geometric multigrid hierarchy.
Restriction, prolongation, coarse-grid correction, hierarchy construction, and the outer FGMRES iteration remain explicit numerical components.
The GNN smoother is trained on a small two-grid hierarchy using the stochastic one-cycle energy-contraction objective described in Section \ref{ssec:ctal realization}
and is then embedded without retraining in deeper multilevel preconditioners.\\

\noindent
Our contributions can be summarized as follows:

\begin{itemize}
	\item We formulate CTAL as a general design principle for solver-augmented learning:
	convergence analysis identifies a convergence-relevant quantity
	and the algorithmic context in which a learned component should be evaluated.
	\item For multigrid, we train a nonlinear GNN smoother inside a complete two-grid cycle,
	with coarse-grid correction in the training pathway.
	The objective is an expected one-cycle energy contraction over high-pass-filtered random errors;
	it requires neither PDE solution data nor precomputed smoother targets.
	\item We demonstrate transfer from a small training hierarchy to multilevel FGMRES preconditioners on problems nearly five orders of magnitude larger. Over the tested two- and three-dimensional Poisson refinement sequences,
	Krylov iteration counts are essentially mesh independent.
	We observe the same behavior for a two-dimensional plane-strain linear elasticity problem using a separately trained network with the same architecture.
	Controlled imitation baselines show an advantage of the CTAL-trained network over the tested imitation objectives,
	while timing results quantify the setup and solve costs of the complete CTAL configuration. When the trained network is evaluated in an algebraically equivalent fused form, CTAL has shorter setup, solve, and total times than the AMG configurations on every mesh tested.
\end{itemize}

\noindent
The paper is structured as follows.
Section \ref{sec:methodology} introduces the proposed CTAL framework and its realization for multigrid smoothers, including the model problem, graph representation, classical multigrid framework, and the resulting graph neural network-based smoother embedded within multigrid preconditioners for FGMRES. Section \ref{sec:numerical results} presents numerical experiments evaluating the convergence, transferability, and computational efficiency of the proposed CTAL-based preconditioner for two- and three-dimensional Poisson problems and a two-dimensional plane-strain linear elasticity problem. Finally, Section \ref{sec:conclusions} concludes the paper with a discussion of the broader implications of CTAL, its current limitations, and directions for future research.

\section{Methodology}\label{sec:methodology}
\subsection{Convergence-theory-aligned learning}\label{ssec:ctal}
\noindent
Convergence-Theory-Aligned Learning is a design principle for learning components of numerical algorithms.
Rather than selecting a loss solely from supervision, residual reduction, or imitation,
CTAL begins with convergence analysis of the host algorithm.
The analysis identifies a convergence-relevant quantity and, critically,
the algorithmic context in which the learned component contributes to that quantity.
A computable training functional is then constructed to evaluate the parameterized component in that context.

\subsubsection{Definition 2.1 (Convergence-Theory-Aligned Learning)}
\noindent
Let $\Phi_\theta$ denote a parameterized numerical method, or a parameterized component embedded in a host numerical algorithm,
with trainable parameters $\theta$.
Let $z\in \mathcal{Z}$ denote a training instance relevant to the convergence analysis of the host algorithm
and let $\mathcal{D}$ be a probability distribution on $\mathcal{Z}$.
Suppose convergence analysis identifies a convergence-relevant functional $J\left(\Phi_\theta;\,z\right)$
that evaluates the parameterized method in its relevant algorithmic context. CTAL determines the parameters by
\begin{equation}
	\theta^* = \operatorname*{arg\,min}_{\theta}
	\mathbb{E}_{z \sim \mathcal{D}}
	\left[J(\Phi_{\theta}; z)\right].
\end{equation}
The functional $J$ need not be an exact worst-case convergence factor;
it may be a computable stochastic or surrogate quantity motivated by the convergence analysis of the host algorithm.
In particular, when $\Phi_\theta$ is nonlinear,
$J$ need not correspond to an induced operator norm or the spectral radius of a fixed linear error-propagation operator.\\

\noindent
The present work specializes CTAL to geometric multigrid.
Here, $\Phi_\theta = \mathcal{S}_\theta$ is the nonlinear GNN smoother,
$z$ is a sampled high-pass-filtered initial error,
and $J$ is the one-cycle energy contraction resulting from a complete two-grid cycle.
Thus, coarse-grid correction enters the evaluation of $J$ even though it contains no learned parameters,
and the smoother is optimized for its contribution to the combined smoothing-coarse-grid convergence mechanism.\\

\noindent
The remainder of this section develops this specialization.
We first introduce the model problem and its graph representation,
then review the classical multigrid framework, and finally describe the proposed CTAL realization
through a graph neural network-based smoother.

\subsection{Model problem and its graph representation}\label{ssec:model problem}
\noindent
We consider the Poisson equation defined on a bounded domain $\Omega \subset \mathbb{R}^d$,
\begin{equation}
	\begin{cases}
		-\Delta u(x) &= f(x),\quad x\in\Omega,\\
		u(x) &= 0,\quad x\in\Gamma_D,
	\end{cases}
\end{equation}
where $f\in L^2(\Omega)$ is a given source term and
homogeneous Dirichlet boundary conditions are imposed on the boundary $\Gamma_D$.
We employ continuous piecewise linear finite elements on triangular meshes in two dimensions
and tetrahedral meshes in three dimensions, yielding
\begin{equation}
	\bm{Au = f},
	\label{eqFE}
\end{equation}
where $\bm{A} \in \mathbb{R}^{n \times n}$ is the sparse symmetric positive-definite stiffness matrix.
Under mesh refinement, $n = \mathcal{O}(h^{-d})$ and $\kappa\left(\bm{A}\right)=\mathcal{O}(h^{-2})$,
motivating multigrid preconditioning \cite{trottenberg2001multigrid}
and providing a standard setting in which to study the convergence and scalability of the learned smoother.
\\

\noindent
The finite element stiffness matrix $\bm{A}$
can be represented by a graph $\mathcal{G} = (\mathcal{V}, \mathcal{E})$,
where each vertex $i \in \mathcal{V}$ corresponds to a degree of freedom and
each edge $(i,j) \in \mathcal{E}$ corresponds to a nonzero off-diagonal entry $a_{ij}$.
To enable consistent representations across mesh resolutions,
we apply the diagonal (Jacobi) scaling to the stiffness matrix as follows:
\begin{equation}
	\widehat{\bm{A}} = \bm{D}^{-1/2} \bm{A} \bm{D}^{-1/2},
	\qquad
	\bm{D} = \operatorname{diag}\left(\bm{A}\right).
\end{equation}
The scaled equation can now be written as
\begin{equation}
	\widehat{\bm{A}} \widehat{\bm{u}} = \widehat{\bm{f}},
\end{equation}
where $\widehat{\bm{f}} = \bm{D}^{-1/2}\bm{f}$.
Once the scaled equation is solved for $\bm{\widehat{u}}$,
the solution of the original system is recovered as $\bm{u} = \bm{D}^{-1/2}\bm{\widehat{u}}$.\\

\noindent
The Jacobi-scaled operator normalizes the magnitude of matrix entries
and removes trivial variations associated with mesh refinement,
yielding a dimensionless operator that is more suitable for learning-based processing.
From the scaled matrix $\widehat{\bm{A}}$,
we construct the graph $\mathcal{G}$ by associating each node with node features $\widehat{f}_i$
and each edge $(i,j)$ with non-zero scalar weights $\widehat{a}_{ij}$.
The resulting graph preserves the sparsity and locality of the underlying finite element discretization,
while remaining invariant to the global size of the discretization.

\subsection{Multigrid preconditioners}\label{ssec:multigrid preconditioners}
\noindent
Multigrid methods address mesh-dependent convergence by combining relaxation with coarse-grid correction.
Relaxation preferentially reduces error components that are poorly represented on the coarse space,
whereas coarse-grid correction acts on components represented by that space.
Their combined action is the convergence mechanism relevant to the CTAL objective developed below.

\subsubsection{Two-grid correction scheme}\label{sssec:two-grid correction scheme}
\noindent
Consider the linear system $\bm{Au=f}$, introduced in Section \ref{ssec:model problem}.
In the multigrid framework, we denote $\Omega_h$ as the fine grid and $\Omega_H$ for the coarse grid.
Then, let $\bm{P} \in \mathbb{R}^{n \times n_c}$ denote a prolongation operator mapping coarse-grid
corrections to the fine grid, i.e., $\bm{P}=\bm{I}_H^h:\Omega_H\rightarrow\Omega_h$;
and let $\bm{R} \in \mathbb{R}^{n_c \times n}$ be the corresponding restriction operator, $\bm{R}=\bm{I}_h^H:\Omega_h\rightarrow\Omega_H$.
These matrices are constructed geometrically based on the two associated grid levels as described in \cite{saad2003iterative}.
In this work, we assume $\bm{R} = \bm{P}^{\top}$, which is standard in Galerkin multigrid for symmetric positive definite problems.
The coarse-grid operator is defined by the Galerkin projection
\begin{equation}
	\bm{A}_c = \bm{RAP}.
\end{equation}
Given an initial approximation $\bm{u}_0$,
a single two-grid V-cycle algorithm is summarized in Algorithm \ref{alg:TG}:
\begin{algorithm}[H]
	\caption{Two-grid V-cycle}
	\begin{algorithmic}[1]
		\State \textbf{pre-smooth:} apply $\nu_1$ iterations of a relaxation method to reduce high-frequency error components,
		i.e., $\bm{u}^h \leftarrow \mathrm{smooth}^{\nu_1}\left(\bm{A},\,\bm{u}_0^h,\,\bm{f}^h\right)$.
		\State compute the residual as $\bm{r}^h = \bm{f}^h - \bm{A} \bm{u}^h$,
		restrict it to the coarse grid via $\bm{r}^H = \bm{R}\bm{r}^h$,
		and solve $\bm{A}_c\bm{e}_c = \bm{r}^H$ for $\bm{e}_c$.
		\State update the fine-grid solution as $\bm{u}^h \leftarrow \bm{u}^h + \bm{P} \bm{e}_c$.
		\State \textbf{post-smooth:} apply $\nu_2$ additional relaxation steps to damp errors introduced by prolongation,
		i.e., $\bm{u}^h \leftarrow \mathrm{smooth}^{\nu_2}\left(\bm{A},\,\bm{u}^h,\,\bm{f}^h\right)$.
	\end{algorithmic}
	\label{alg:TG}
\end{algorithm}
\noindent
The two-grid cycle captures the interaction between smoothing
and coarse-grid correction used to construct the CTAL objective in Section \ref{ssec:ctal realization}.
The trained smoother is subsequently embedded without modification in multilevel V-cycle preconditioners.

\subsubsection{Smoothing operators}\label{sssec:smoothing operators}
\noindent
Let $\bm{M}_{\mathrm{s}}$ denote a smoothing operator,
such that a single relaxation step can be written as
\begin{equation}
	\bm{u}_{s+1} = \bm{u}_{s} + \bm{M}_{\mathrm{s}}^{-1}\!\left(\bm{f} - \bm{Au}_s\right).
\end{equation}
Classical choices include weighted Jacobi and Gauss--Seidel,
each of which corresponds to a particular choice of $\bm{M}_{\mathrm{s}}$.
In particular, $\bm{M}_{\mathrm{s}}=\omega^{-1}\bm{D}$ for the former,
and $\bm{M}_{\mathrm{s}}=\bm{D-L}$ for the latter,
in which $\bm{D}$ is the diagonal of $\bm{A}$ and $-\bm{L}$ is its strictly lower part.\\

\noindent
Let $\bm{e}_s = \bm{u}_\ast - \bm{u}_s$ be the error at smoothing step $s$, where $\bm{u}_\ast$ is the exact solution of Equation (\ref{eqFE}).
Since $\bm{A}\bm{u}_\ast = \bm{f}$, we can relate the errors at two successive steps as
\begin{equation}
	\bm{e}_{s+1} = \bm{G}\bm{e}_s,
	\text{ where } \bm{G} := \bm{I} - \bm{M}_{\mathrm{s}}^{-1} \bm{A}
	\label{eqG}
\end{equation}
is the corresponding iteration matrix.\\

\noindent
The smoother attenuates error components not effectively represented on the coarse space,
complementing coarse-grid correction.
Its local action makes it a natural component to parameterize by the GNN introduced below.

\subsubsection{Two-grid error-propagation operator}\label{sssec:two-grid operator}
\noindent
Using the smoother defined in Section \ref{sssec:smoothing operators},
the two-grid method reviewed in Section \ref{sssec:two-grid correction scheme}
can be analyzed through its associated error-propagation operator.
Let $\bm{e}_{k}^{\mathrm{TG}} = \bm{u}_\ast - \bm{u}_{k}^{\mathrm{TG}}$ denote the error after the $k$-th iteration.
One step of pre-smoothing followed by coarse-grid correction
and then by one step of post-smoothing yields
\begin{equation}
	\bm{e}_{k+1}^{\mathrm{TG}} =
	\bm{E}_{\mathrm{TG}} \, \bm{e}_k^{\mathrm{TG}},
\end{equation}
where the two-grid error-propagation operator is given by
\begin{equation}
	\bm{E}_{\mathrm{TG}} =
	\left(\bm{I} - \bm{M_{\mathrm{s}}}^{-1} \bm{A}\right)
	\left(\bm{I} - \bm{P} \bm{A}_c^{-1} \bm{R} \bm{A}\right)
	\left(\bm{I} - \bm{M_{\mathrm{s}}}^{-1} \bm{A}\right).
	\label{eqE_TG}
\end{equation}

\noindent
For a fixed linear smoother,
classical two-grid theory characterizes convergence through the linear error-propagation operator.
Its spectral radius describes asymptotic convergence of the stationary iteration,
while contraction over a single cycle can be measured in the energy norm. For an error vector $\bm{v}$,
the energy norm is defined as
\begin{equation}
	\| \bm{v} \|_{\bm{A}} = \sqrt{\bm{v}^{\top} A \bm{v}}.
\end{equation}
Under appropriate smoothing and approximation properties,
two-grid convergence can be bounded independently of mesh size.\\

\noindent
These classical quantities motivate, but are distinct from, the CTAL objective.
Because the learned smoother is nonlinear, we evaluate the sample-wise energy contraction after a complete two-grid cycle and minimize its expectation rather than interpreting the loss as an induced operator norm or spectral radius of a fixed linear error-propagation operator.

\subsubsection{Multigrid as a preconditioner}\label{sssec:multigrid as a preconditioner}
\noindent
In practice, multigrid methods are commonly employed as preconditioners for Krylov subspace methods
rather than as end-to-end solvers for large-scale problems,
as shown in Figure~\ref{fig:ctal}(c).
Let $\bm{M}_{\mathrm{MG}}^{-1}$ denote the action of a single multigrid V-cycle,
then the right-preconditioned linear system is
\begin{equation}
	\bm{A} \bm{M}_{\mathrm{MG}}^{-1}\bm{y} = \bm{f},
\end{equation}
and the solution of the original system is recovered as
\begin{equation}
	\bm{u} = \bm{M}_{\mathrm{MG}}^{-1}\bm{y}.
\end{equation}
In the present work, the GNN smoother makes the multigrid V-cycle nonlinear.
We therefore use FGMRES \cite{saad1993flexible},
which stores each preconditioned direction explicitly and accommodates the nonlinear preconditioner without assuming a single fixed preconditioned matrix. Each preconditioning action consists of one complete V-cycle.
Only the smoother is learned; the transfer operators, coarse solve, and outer Krylov iteration remain classical.

\subsection{CTAL realization through a GNN-based multigrid smoother}\label{ssec:ctal realization}
\begin{figure}[!htbp]
	\centering
	\includegraphics[width=\linewidth]
	{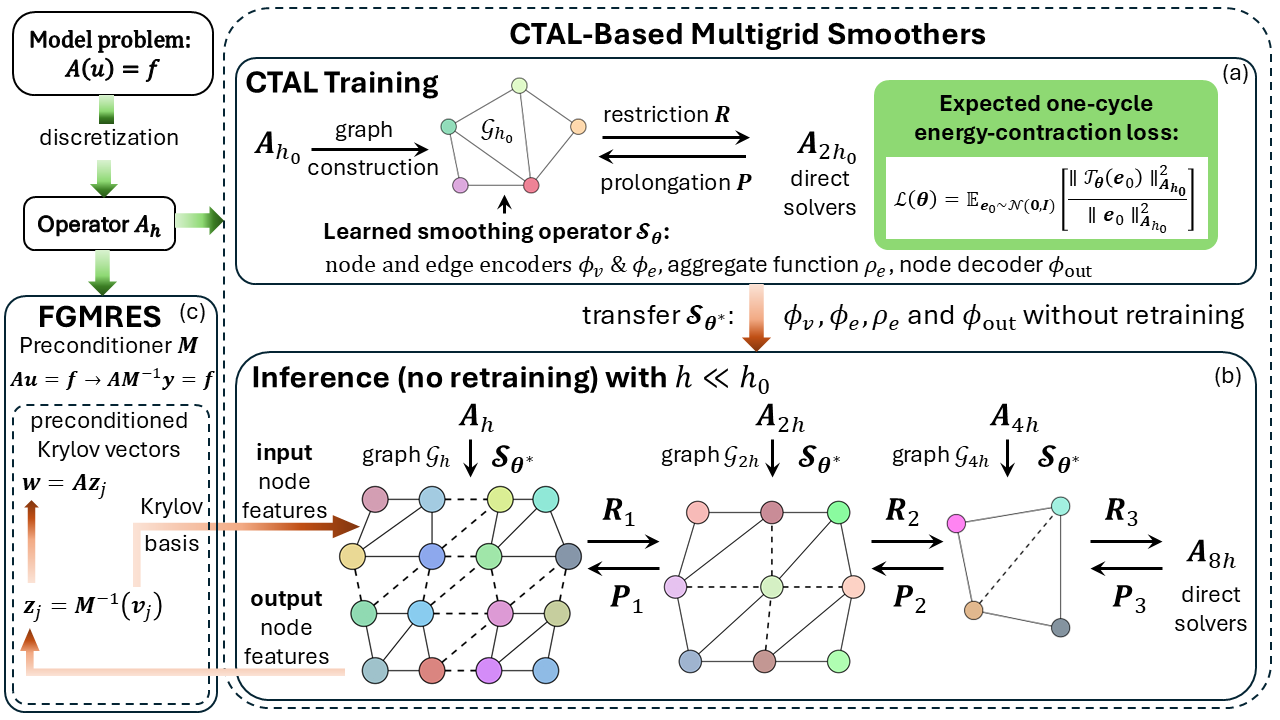}
	\caption{Realization of CTAL for multigrid smoothing:
		(a) The GNN smoother is trained within a two-grid cycle using a stochastic energy-contraction loss,
		while the transfer operators and coarse solve remain classical;
		(b) The trained smoother is transferred without retraining to a multilevel V-cycle;
		(c) The resulting nonlinear V-cycle is used as a right preconditioning action within FGMRES.}
	\label{fig:ctal}
\end{figure}

\noindent
Figure~\ref{fig:ctal} illustrates the multigrid realization of the CTAL smoother.
During training, the GNN smoother is trained within a complete two-grid cycle using a stochastic energy-contraction loss.
The trained smoother is then transferred without retraining to all non-coarsest levels of a multilevel V-cycle,
which is used as a nonlinear right preconditioning action within FGMRES.

\subsubsection{Nonlinear two-grid error map}\label{sssec:learning-based two-grid error-propagation operator}
\noindent
Let $\bm{\mathcal{S}}_\theta$ denote the nonlinear error-update map induced by one application of the GNN smoother,
with the same map used for pre- and post-smoothing. Let
\begin{eqnarray}
	\bm{C} = \bm{I} - \bm{P}\bm{A}_c^{-1}\bm{RA},\;\bm{A}_c = \bm{RAP},
\end{eqnarray}
denote the Galerkin coarse-grid correction on the fine-grid error.
Repeated smoothing denotes composition of $\bm{\mathcal{S}}_\theta$, not matrix powers.
Given an initial fine-grid error $\bm{e}_0$,
one two-grid cycle is summarized in Algorithm \ref{alg:TG-GNN}.

\begin{algorithm}[H]
	\caption{Two-grid V-cycle with a GNN-based smoother $\bm{\mathcal{S}}_\theta$}
	\begin{algorithmic}[1]
		\State \textbf{pre-smooth:} relax the system $\nu_1$ times on the fine-grid
		$\bm{e} \leftarrow \bm{\mathcal{S}}_\theta^{\nu_1} \left(\bm{e}_0\right)$,
		where $\bm{\mathcal{S}}_\theta^\nu$ denotes $\nu$-fold composition of the nonlinear smoother.
		\State compute the fine-grid residual as $\bm{r} = \bm{Ae}$
		\State restrict the fine-grid residual to the coarse grid by $\bm{r_c} = \bm{Rr}$
		\State form the coarse-grid system by $\bm{A_c} = \bm{RAP}$
		\State solve $\bm{A_c e_c} = \bm{r}_c$ by direct solvers on the coarse-grid
		\State interpolate the coarse-grid error to the fine-grid $\bm{e} \leftarrow \bm{e} - \bm{Pe}_c$
		\State \textbf{post-smooth:} relax $\nu_2$ times by $\bm{e} \leftarrow \bm{\mathcal{S}}_\theta^{\nu_2}\left(\bm{e}\right)$
	\end{algorithmic}
	\label{alg:TG-GNN}
\end{algorithm}

\noindent
Accordingly, the nonlinear one-cycle error map is
\begin{equation}
	\bm{\mathcal{T}}_{\theta}\left(\bm{e}\right) =
	\bm{\mathcal{S}}_\theta^{\nu_2}
		\big(
			\bm{C}
			\bm{\mathcal{S}}_\theta^{\nu_1}
				\left(\bm{e}\right)
		\big).
	\label{eqT}
\end{equation}

\noindent
For a sampled fine-grid error $\bm{e}\ne \bm{0}$, define the sample-wise one-cycle energy-contraction ratio as

\begin{equation}
	q_\theta\left(\bm{e}\right) =
		\frac
			{\left\|\bm{\mathcal{T}}_\theta\left(\bm{e}\right)\right\|_{\bm{A}}^2}
			{\left\|\bm{e}\right\|_{\bm{A}}^2}.
	\label{eqQ}
\end{equation}

\noindent
Equation (\ref{eqT}) defines a nonlinear map rather than a fixed error-propagation matrix.
Consistent with the CTAL formulation, the training objective introduced below
minimizes the expected one-cycle energy-contraction ratio in Equation (\ref{eqQ}),
thereby evaluating the learned smoother within the complete two-grid convergence mechanism.

\subsubsection{Training problem}\label{sssec:training problem}
\begin{figure}[!htbp]
	\centering
	{\includegraphics[width=0.45\textwidth]
	{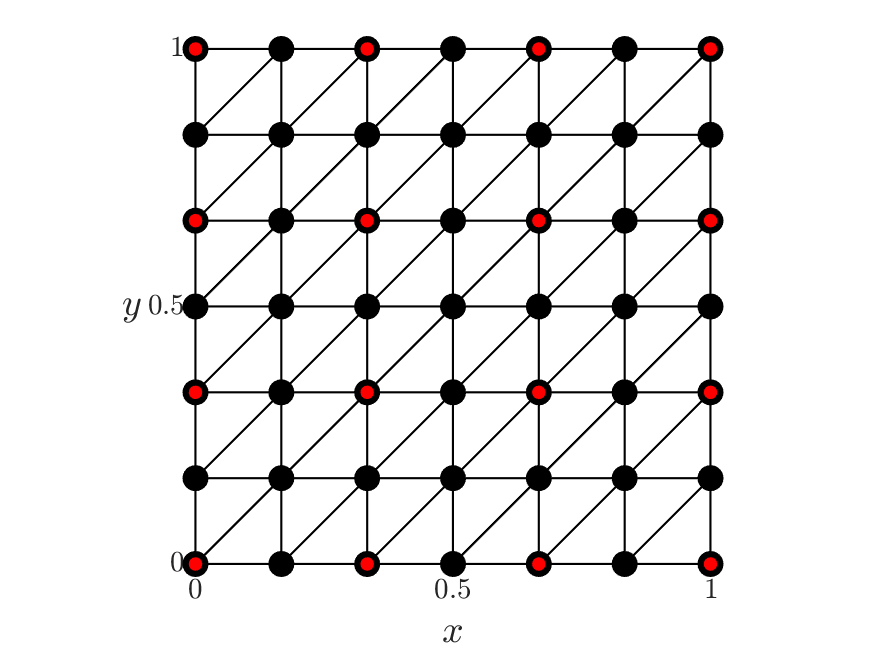}}
	{\includegraphics[width=0.48\textwidth]
	{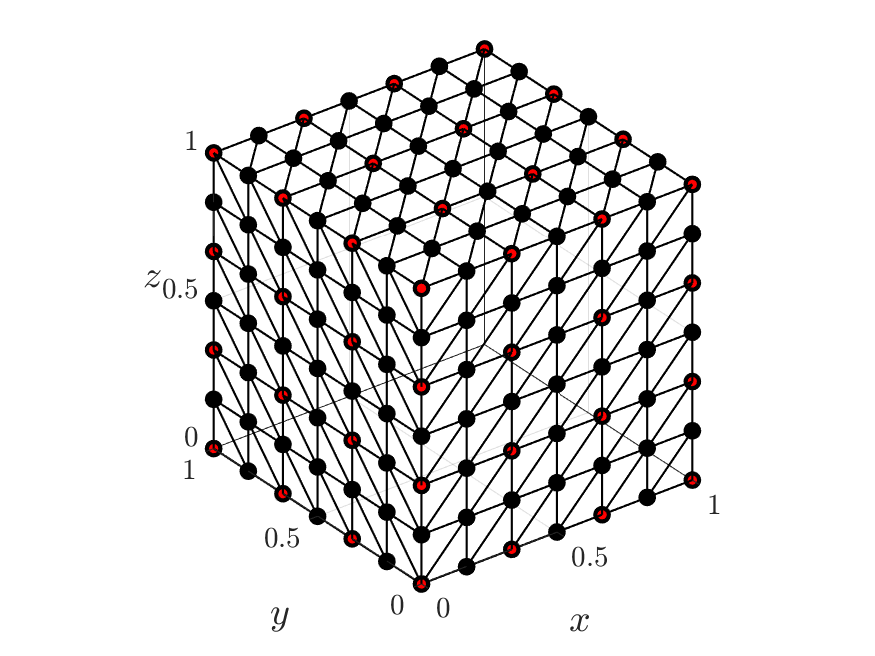}}
	\caption{Nested training grids, including boundary nodes,
		for the two-dimensional (left) and three-dimensional (right) problems.
		Fine- and coarse-grid nodes are shown in black and red, respectively.}
	\label{fig:training_data}
\end{figure}

\noindent
Unlike supervised learning methods, the proposed CTAL realization requires neither solution data nor labeled training examples
and is performed on a single small two-grid problem.
For the two-dimensional Poisson problem, the fine-grid operator $\bm{A}_{h_0}$ is constructed on a 6×6 grid with 25 interior unknowns,
and $\bm{A}_{2h_0}$ on the associated coarse grid with 4 interior unknowns.
The three-dimensional hierarchy extends the same construction in the $z-$direction (Figure \ref{fig:training_data}).
The $6\times6$ training problem is used in the main experiments to provide a stringent test of transfer from a deliberately small training hierarchy to substantially larger deployment problems.
It is not selected as an optimal training size; the effect of training-problem size is examined in Section \ref{sssec:2D sensitivity analysis}.

\subsubsection{Loss function}\label{sssec: loss function}
\noindent
The training errors are sampled and high-pass filtered before evaluation through the complete nonlinear two-grid cycle.
We sample $\bm{e}_0 \sim \mathcal{N}\left(\bm{0},\,\bm{I}\right)$ and define
\begin{equation}
	\bm{e}_0^{\mathrm{HF}} = \left(\bm{I - PR}\right)\bm{e}_0,\quad
	\widehat{\bm{e}}_0^{\mathrm{HF}} =
		\frac{\bm{e}_0^{\mathrm{HF}}}
			 {\|\bm{e}_0^{\mathrm{HF}}\|}.
\end{equation}
The filter $\left(\bm{I-PR}\right)$ biases the sampled errors away from components represented by the coarse space.
It is used here as a sampling filter and should not be identified with the Galerkin coarse-grid correction:
\begin{eqnarray}
	\bm{C} = \bm{I} - \bm{P}\bm{A}_c^{-1}\bm{RA},
\end{eqnarray}
or, without additional assumptions, with an $\bm{A}$-orthogonal projector.\\

\noindent
Using the sample-wise contraction ratio $q_\theta$ defined in Equation (\ref{eqQ}), the CTAL training loss is
\begin{equation}
	\mathcal{L}\left( \theta \right) =
		\mathbb{E}_{\bm{e}_0 \sim \mathcal{N}\left(\bm{0},\,\bm{I}\right)}
		\left[q_\theta\left(\widehat{\bm{e}}_0^{\mathrm{HF}}\right)\right].
	\label{eqLoss}
\end{equation}
\noindent
Thus, $\mathcal{L}\left( \theta \right)$ is the expected one-cycle squared energy-norm contraction over the sampled training distribution.
Because $\bm{\mathcal{T}}_\theta$ is nonlinear,
this quantity is not interpreted as an induced $\bm{A}$-norm or the spectral radius of a fixed linear error-propagation operator.\\

\noindent
The loss is evaluated after the complete two-grid cycle, so coarse-grid correction enters the training objective directly.
Consistent with the CTAL definition in Section \ref{ssec:ctal},
the learned smoother is therefore optimized in the algorithmic context that determines its contribution to convergence.
This differs from supervised learning of a smoother using a convergence-theory-derived loss \cite{huang2022learning}
and from two-grid optimization of parameters within a prescribed relaxation scheme \cite{kuznichov2022learning}.
Here, the nonlinear smoother itself is trained through the complete smoothing-coarse-grid action.
The objective depends only on the discrete operators and sampled errors and requires neither PDE solution data nor precomputed smoother targets.\\

\noindent
Training uses Adam with learning rate $\eta = 10^{-3}$ and minibatches of sampled errors.
The GNN architecture is given in \ref{appendix:GNN architecture} and is unchanged between training and deployment.
After training, the learned smoother is transferred without retraining from the small two-grid training hierarchy to the multilevel problems considered in Section \ref{sec:numerical results}.
The shared local GNN parameterization and Jacobi-scaled graph representation allow the same learned parameters to be applied across mesh sizes.
Section \ref{sec:numerical results} evaluates this transfer empirically under mesh refinement and the tested changes
in geometry, boundary conditions, forcing function, and hierarchy depth.
Two- and three-dimensional models are trained separately.

\subsubsection{Multigrid hierarchy}\label{sssec:multigrid hierarchy}
\begin{figure}[!htbp]
	\centering
	\includegraphics[width=.9\linewidth]
	{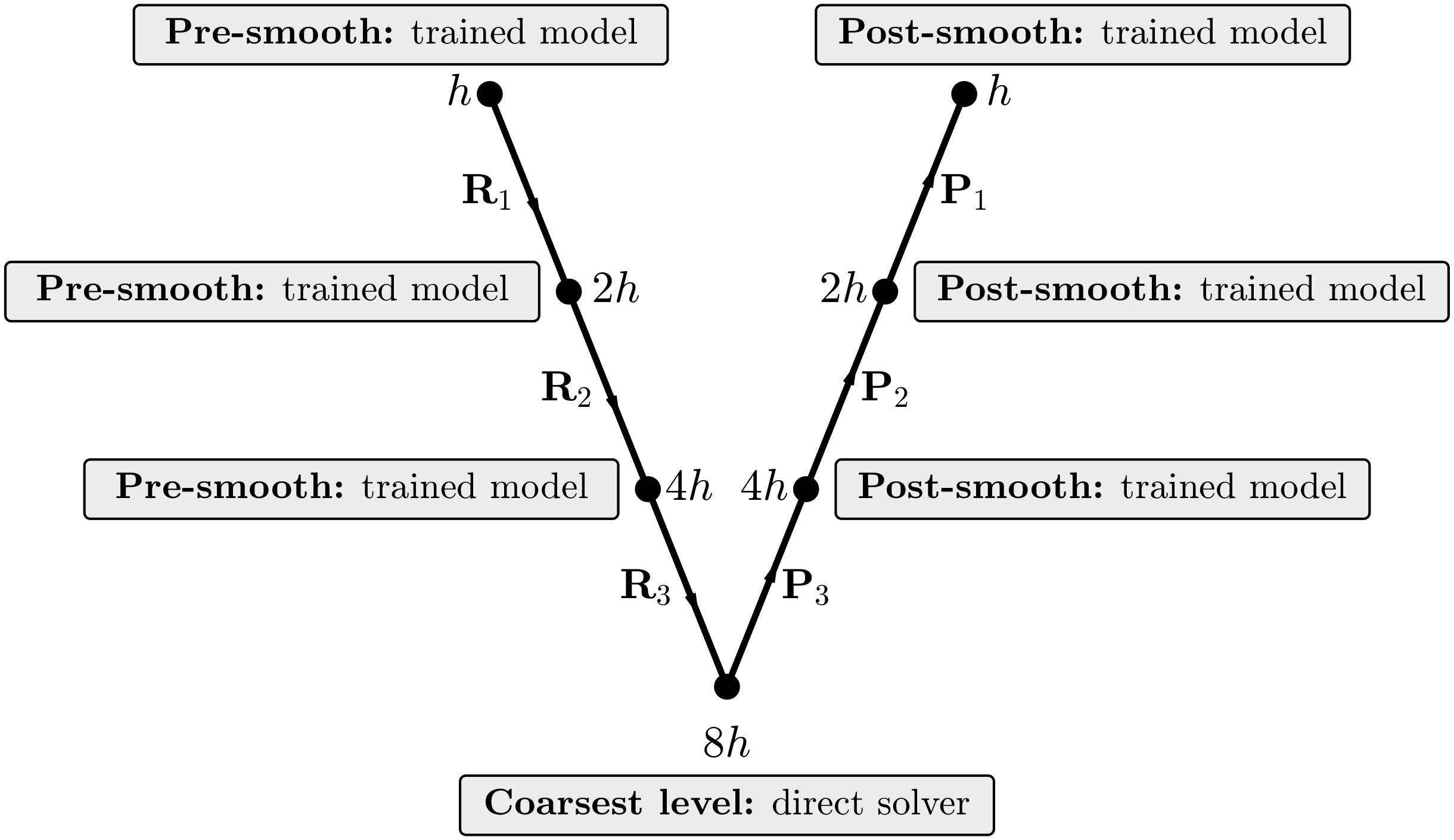}
	\caption{Multilevel CTAL preconditioner with the same learned smoother used for pre- and post-smoothing on all non-coarsest levels,
		the coarsest level is solved by direct solvers.}
	\label{fig:multilevel}
\end{figure}

\noindent
The trained smoother is embedded, without retraining, as the pre- and post- smoother on each non-coarsest level of the multigrid V-cycle.
For a four-level hierarchy $\{h,\,2h,\,4h,\,8h\}$, the same learned parameters are used at levels $h,\,2h$ and $4h$. Restriction, prolongation, and Galerkin coarse-grid operators remain classical, and the coarsest-level problem is solved directly. Figure \ref{fig:multilevel} illustrates the resulting multilevel preconditioner,
and Algorithm \ref{alg:multilevel} gives the corresponding V-cycle.

\begin{algorithm}[H]
	\caption{Multigrid V-cycle with the two-grid  CTAL-based smoother $\bm{\mathcal{S}}_\theta$}
	\begin{algorithmic}[1]
		\State \textbf{pre-smooth:} relax the system $\nu_1$ times on the fine-level
		$\bm{u}^{(l)} \leftarrow \bm{\mathcal{S}}_\theta^{\nu_1} \left(\bm{u}^{(l)}\right)$,
		where $\bm{\mathcal{S}}_\theta^{\nu}$ denotes $\nu$-fold composition of the nonlinear smoother.
		\State compute the residual on the fine-level
		$\bm{r}^{(l)} = \bm{f}^{(l)} - \bm{A}^{(l)}\bm{u^{(l)}}$
		\State restrict the fine-level residual to the next level by
		$\bm{r}^{(l+1)} = \bm{R}^{(l)} \bm{r}^{(l)}$
		\State form the next level system by
		$\bm{A}^{(l+1)} = \bm{R}^{(l)} \bm{A}^{(l)} \bm{P}^{(l)}$
		\If{$l+1$ is the last level (coarsest)}
		\State solve $\;\bm{A}^{(l+1)} \bm{u}^{(l+1)} = \bm{r}^{(l+1)}$ using direct solvers.
		\Else
		\State call multigrid V-cycle recursively with
		$l \leftarrow l+1$, $\bm{f}^{(l+1)} \leftarrow \bm{r}^{(l+1)}$,
		and $\bm{u}^{(l+1)} \leftarrow \bm{0}$
		\EndIf
		\State prolongate the coarse-level approximation and correct the fine-level approximation
		$\bm{u}^{(l)} \leftarrow \bm{u}^{(l)} + \bm{P}^{(l)}\bm{u}^{(l+1)}$
		\State \textbf{post-smooth:} relax the system $\nu_2$ times on the fine-level $\bm{u}^{(l)} \leftarrow \bm{\mathcal{S}}_\theta^{\nu_2} \left(\bm{u}^{(l)}\right)$
	\end{algorithmic}
	\label{alg:multilevel}
\end{algorithm}

\section{Numerical results}\label{sec:numerical results}
\noindent
As the first realization of the proposed CTAL framework,
we evaluate a graph neural network-based multigrid smoother embedded within classical multigrid preconditioners.\\

\noindent
We consider the two- and three-dimensional Poisson equations
with homogeneous Dirichlet boundary conditions prescribed on $\Gamma_D$. Section~\ref{ssec:elastic} also considers two-dimensional plane-strain linear elasticity with a clamped boundary.
Elimination of the Dirichlet boundary degrees of freedom yields sparse,
symmetric positive definite linear systems whose dimension increases with mesh refinement.
Unless otherwise stated, all systems are solved using Flexible GMRES with a relative residual tolerance of $10^{-8}$. Implementation details of the FGMRES solver are provided in \ref{appendix:B}.
The following preconditioners are compared for the Poisson problems:
\begin{itemize}
	\item \textbf{Blk-Jacobi}: a classical block-diagonal preconditioner, the block size is chosen to maximize its convergence performance.
	\item \textbf{AMG}: the classical Ruge-St\"uben algebraic multigrid preconditioner using the PyAMG package (\cite{bell2022pyamg}).
		Ruge–St\"uben AMG is included as a standard multigrid reference rather than as a controlled smoother baseline. On each mesh, its hierarchy has the same number of levels as the CTAL hierarchy.
		The CTAL and AMG preconditioners use different hierarchy-construction strategies:
		CTAL uses a prescribed geometric hierarchy,
		whereas Ruge-St\"uben AMG constructs the hierarchy algebraically.
		The comparison therefore evaluates the complete preconditioners and does not isolate the effect of the learned smoother.
	\item \textbf{CTAL}: geometric multigrid with the learned GNN smoother trained using the CTAL objective.
		The GNN architecture is described in \ref{appendix:A}.
\end{itemize}
For the plane-strain problem, CTAL is compared with smoothed-aggregation AMG (SA-AMG),
the standard algebraic multigrid method for linear elasticity.
Section~\ref{ssec:elastic} describes the SA-AMG configuration.
The CTAL implementation is available at the GitHub repository %
\footnote{\href{https://github.com/CuongMuse/CTAL-S}{https://github.com/CuongMuse/CTAL-S}}.\\

\subsection{Two-dimensional problems}\label{ssec:2D}
\noindent
We first consider the Poisson equation on the unit square $\Omega=\left[0,\,1\right]^2$,
with homogeneous Dirichlet boundary conditions specified on the entire boundary $\Gamma_D=\partial\Omega$.
The right-hand side is chosen such that the corresponding exact solution is given as
\begin{equation}
	f^{\mathrm{2D}}(x,\,y) = \sin{\left(\pi x\right)} \sin{\left(\pi y\right)}
	\Rightarrow
	u^{\mathrm{2D}}_{\mathrm{exact}} = \frac{1}{2\pi^2}
	\sin{\left(\pi x\right)}
	\sin{\left(\pi y\right)}.
\end{equation}
The problem is discretized using continuous piecewise linear finite elements on a sequence of uniformly refined triangular meshes.
The learned smoother is trained only once on the small two-grid problem described in Section \ref{sssec:training problem}
and subsequently deployed, without retraining, on all finer meshes using the same network parameters.
The resulting graph neural network contains only 37 trainable parameters, providing a compact parameterization of the learned smoother.
Unless otherwise stated, the network architecture and all training hyperparameters remain fixed throughout the study;
these implementation details are provided in \ref{appendix:A}.

\subsubsection{Convergence behavior and Arnoldi diagnostic}\label{sssec:2D conv}
\begin{figure}[!htbp]
	\centering

	\begin{minipage}[t]{0.48\linewidth}
		\centering
		\includegraphics[width=\linewidth]{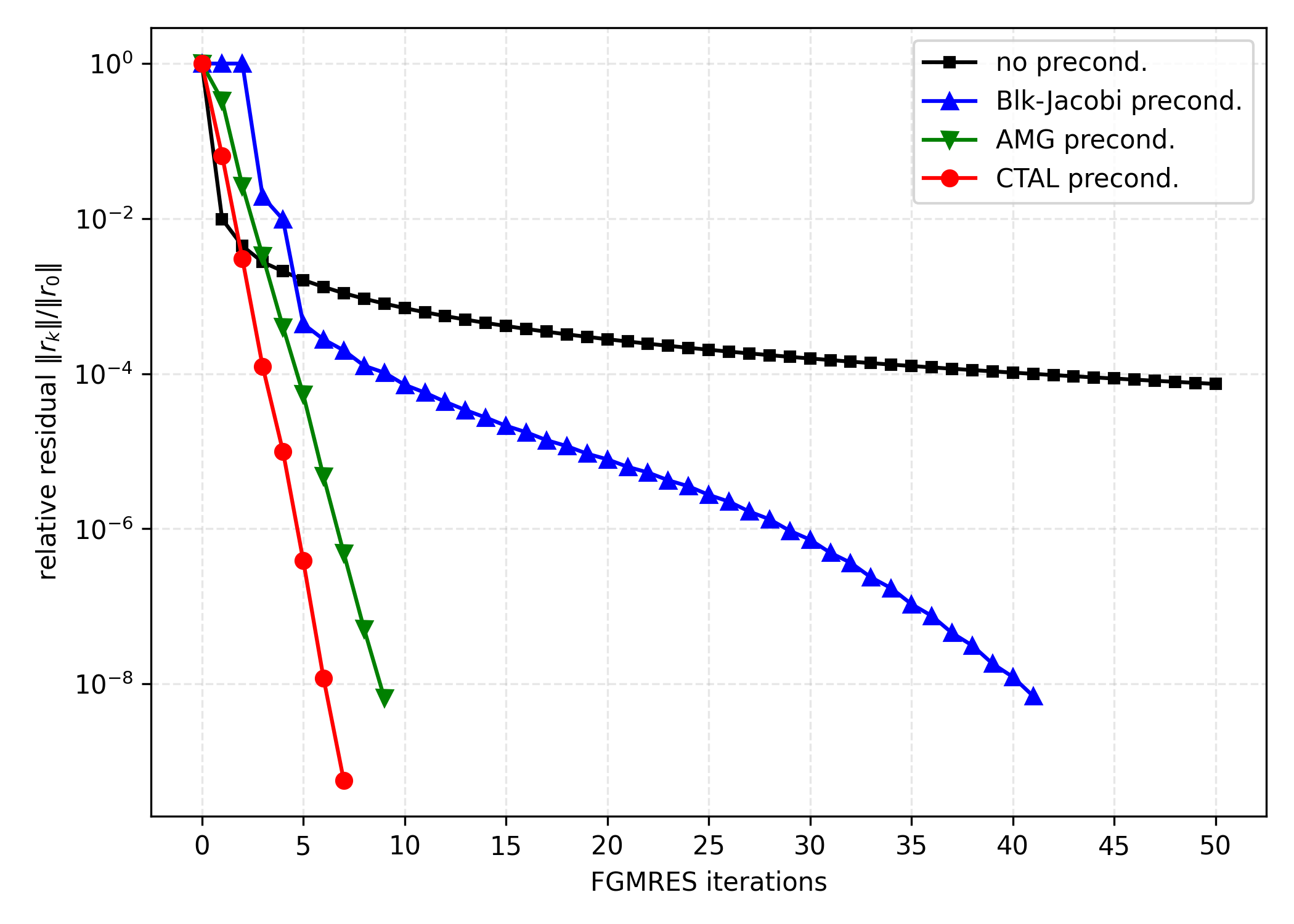}\par
		(a)
	\end{minipage}\hfill
	\begin{minipage}[t]{0.48\linewidth}
		\centering
		\includegraphics[width=\linewidth]{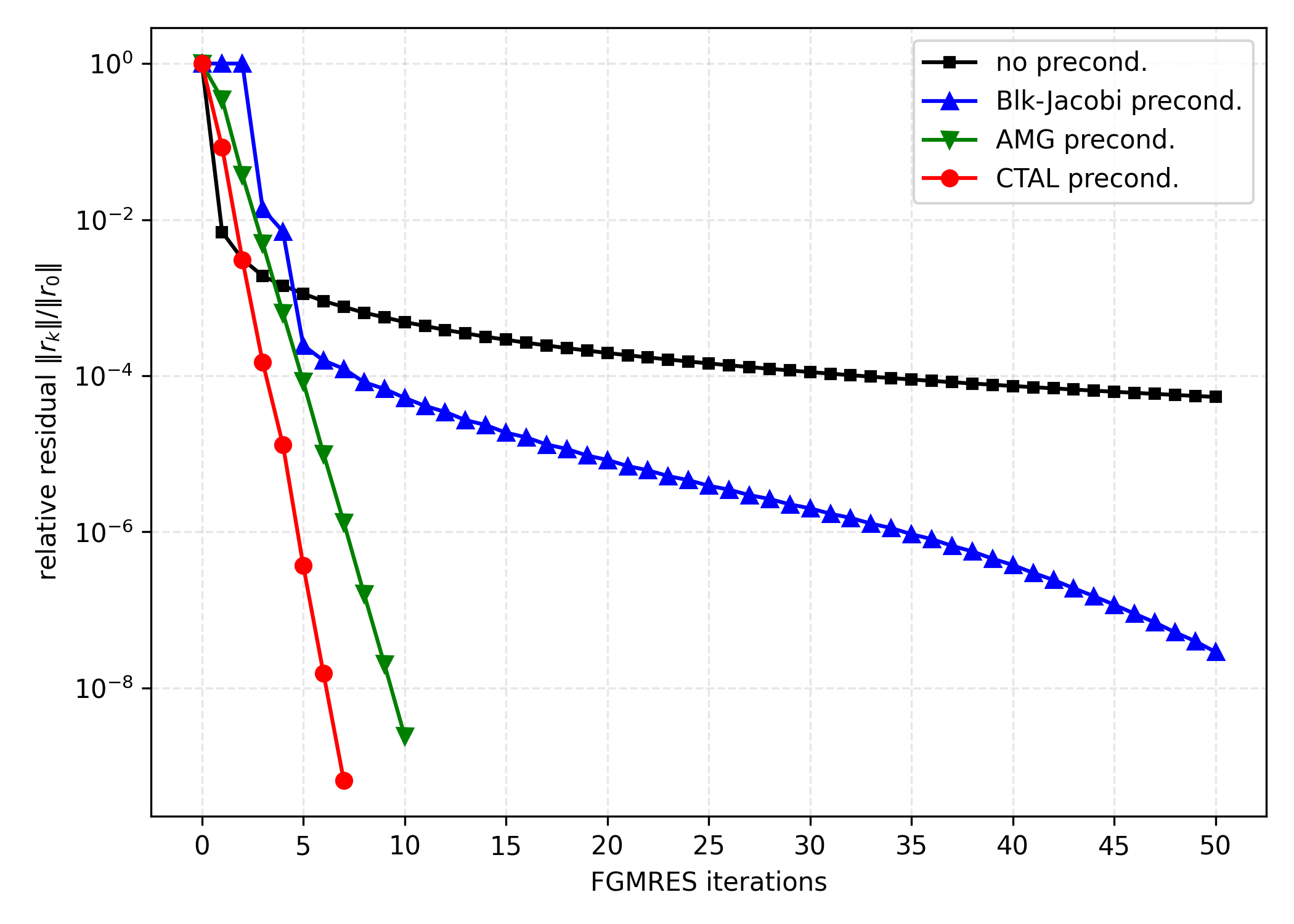}\par
		(b)
	\end{minipage}\par\medskip
	\begin{minipage}[t]{0.48\linewidth}
		\centering
		\includegraphics[width=\linewidth]{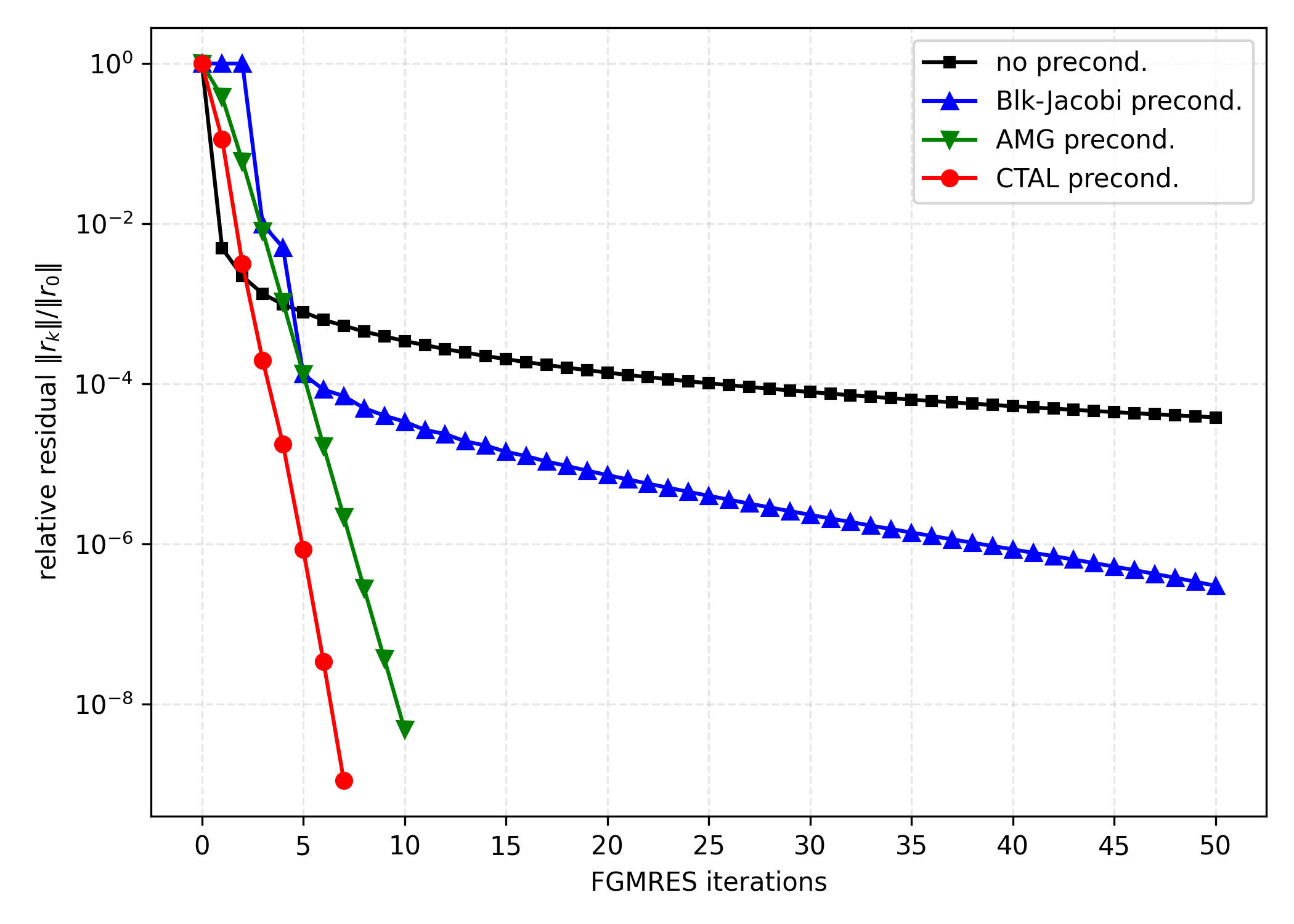}\par
		(c)
	\end{minipage}\hfill
	\begin{minipage}[t]{0.48\linewidth}
		\centering
		\includegraphics[width=\linewidth]{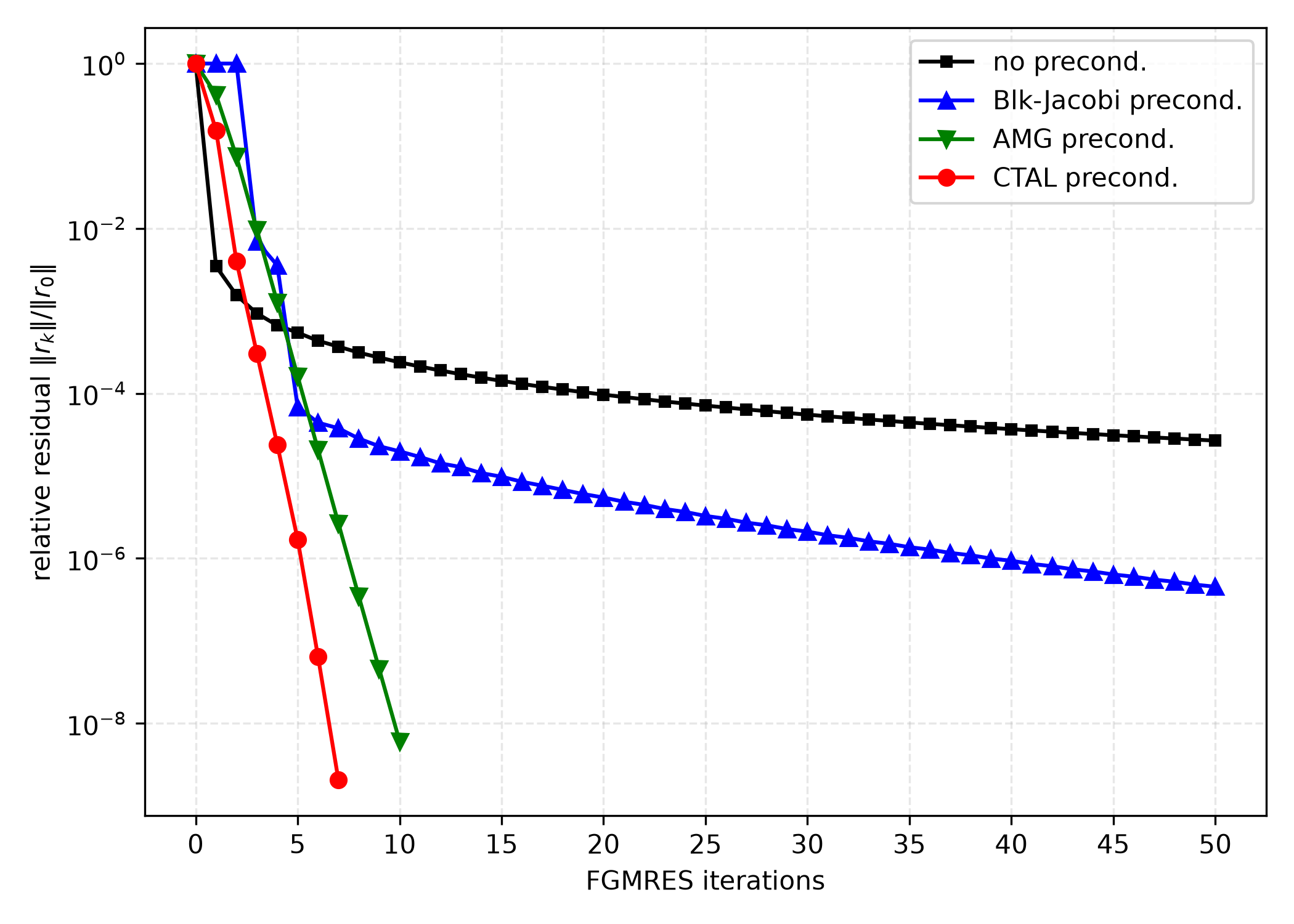}\par
		(d)
	\end{minipage}
	\caption{FGMRES relative residual histories for the two-dimensional Poisson problem under mesh refinement,
		(a) mesh $256\times256$,
		$n_{\mathrm{levels}} = 4$;
		(b) mesh $512\times512$,
		$n_{\mathrm{levels}} = 5$;
		(c) mesh $1024\times1024$,
		$n_{\mathrm{levels}} = 6$;
		(d) mesh $2048\times2048$,
		$n_{\mathrm{levels}} = 7$.}
	\label{fig:2d_conv}
\end{figure}

\noindent
Figure~\ref{fig:2d_conv} shows FGMRES residual histories under two-dimensional mesh refinement.
CTAL converges to the prescribed tolerance of $10^{-8}$ in seven iterations for each of the four meshes,
even as the multigrid hierarchy increases from $n_\mathrm{levels}=4$ on the $256\times256$ mesh
to $n_\mathrm{levels}=7$ on the $2048\times2048$ mesh.
This demonstrates essentially mesh-independent Krylov convergence over the tested refinement sequence
and across the corresponding increase in hierarchy depth.
The same network parameters are used throughout,
from training on a 25-unknown problem to deployment on systems nearly five orders of magnitude larger.
Ruge-St\"uben AMG also exhibits nearly mesh-independent convergence,
but requires more iterations, whereas the iteration count for block Jacobi increases substantially with refinement.

\begin{figure}[!htbp]
	\centering
	\includegraphics[width=1.0\textwidth]
	{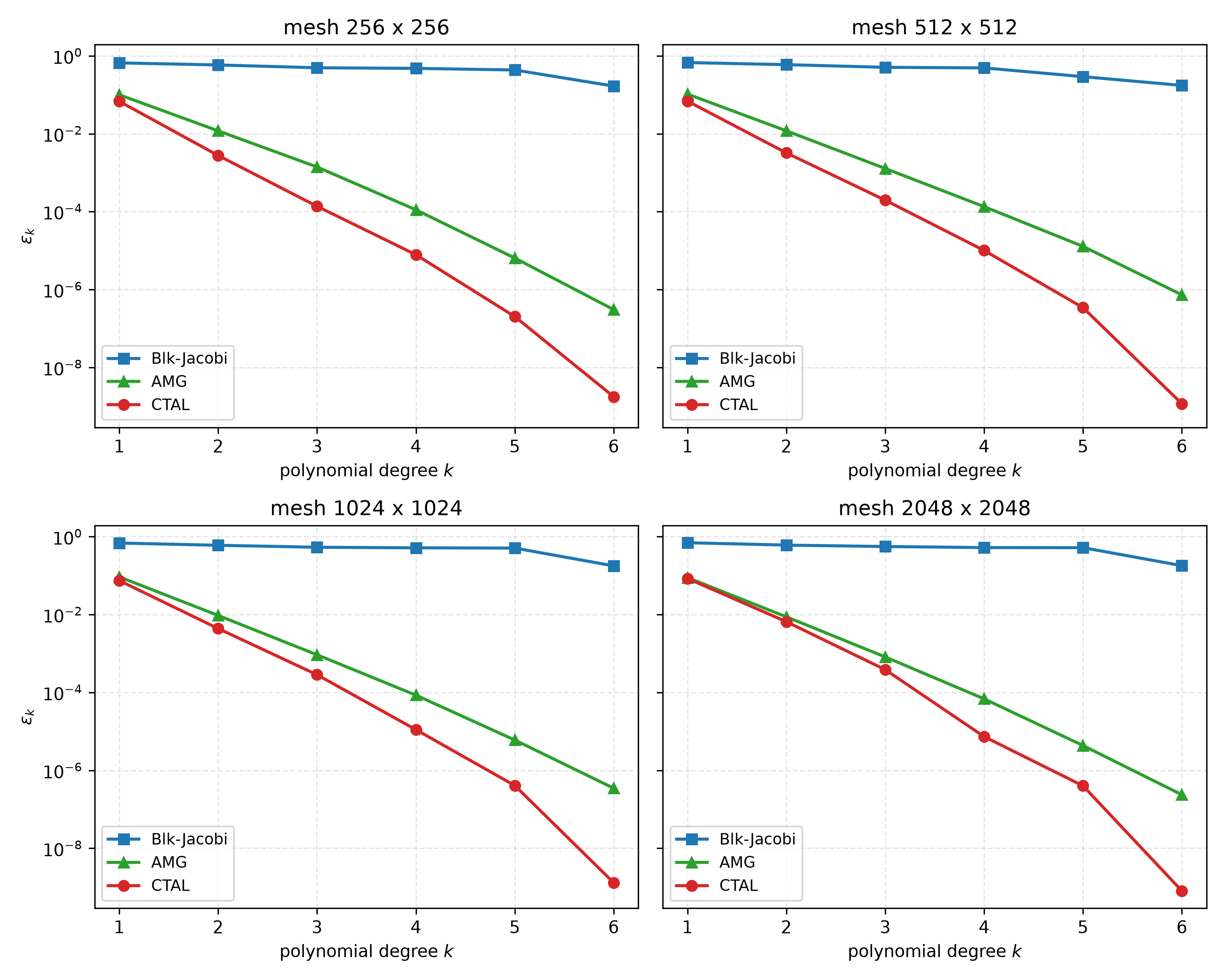}
	\caption{RMS polynomial diagnostic $\epsilon_k$ computed from the eigenvalues of
		the FGMRES Hessenberg matrix $\bm{H}_{m=7}$ for the two-dimensional problem under mesh refinement.}
	\label{fig:2d_Ritz}
\end{figure}

\noindent
Because the CTAL V-cycle defines a nonlinear preconditioning action,
the FGMRES iteration cannot be associated with a single fixed preconditioned matrix $\bm{AM}^{-1}$.
We therefore use the Hessenberg matrix generated by the flexible Arnoldi process only as a finite-iteration diagnostic.
Let $\bm{\Theta}_m$ denote the eigenvalues of the $m\times m$ Hessenberg matrix $\bm{H}_m$ generated after seven FGMRES steps,
with the same initial residual used for each preconditioner. We define
\begin{equation}
	\varepsilon_k=\min_{\substack{p\in\mathbb{P}_k\\ p(0)=1}}
	\Bigl(\tfrac{1}{m}\textstyle\sum_{i}|p(\lambda_i)|^{2}\Bigr)^{1/2},
	\qquad p(z) := 1 + c_1z + c_2z^2 + \dots + c_kz^k.
	\label{eq:eps_k}
\end{equation}
Equation (\ref{eq:eps_k}) is a descriptive diagnostic of the finite Arnoldi relation produced in each run;
it is neither a Ritz analysis of a fixed preconditioned operator nor a convergence bound for FGMRES.
Figure~\ref{fig:2d_Ritz} shows smaller values of $\epsilon_k$ for CTAL over the plotted polynomial degrees,
consistent with the faster residual reduction observed in Figure~\ref{fig:2d_conv}.
This solver-level diagnostic is distinct from the one-cycle energy-contraction objective in (\ref{eqLoss}) used to train the CTAL smoother.

\begin{figure}[!htbp]
	\centering
	\includegraphics[width=.9\linewidth]
	{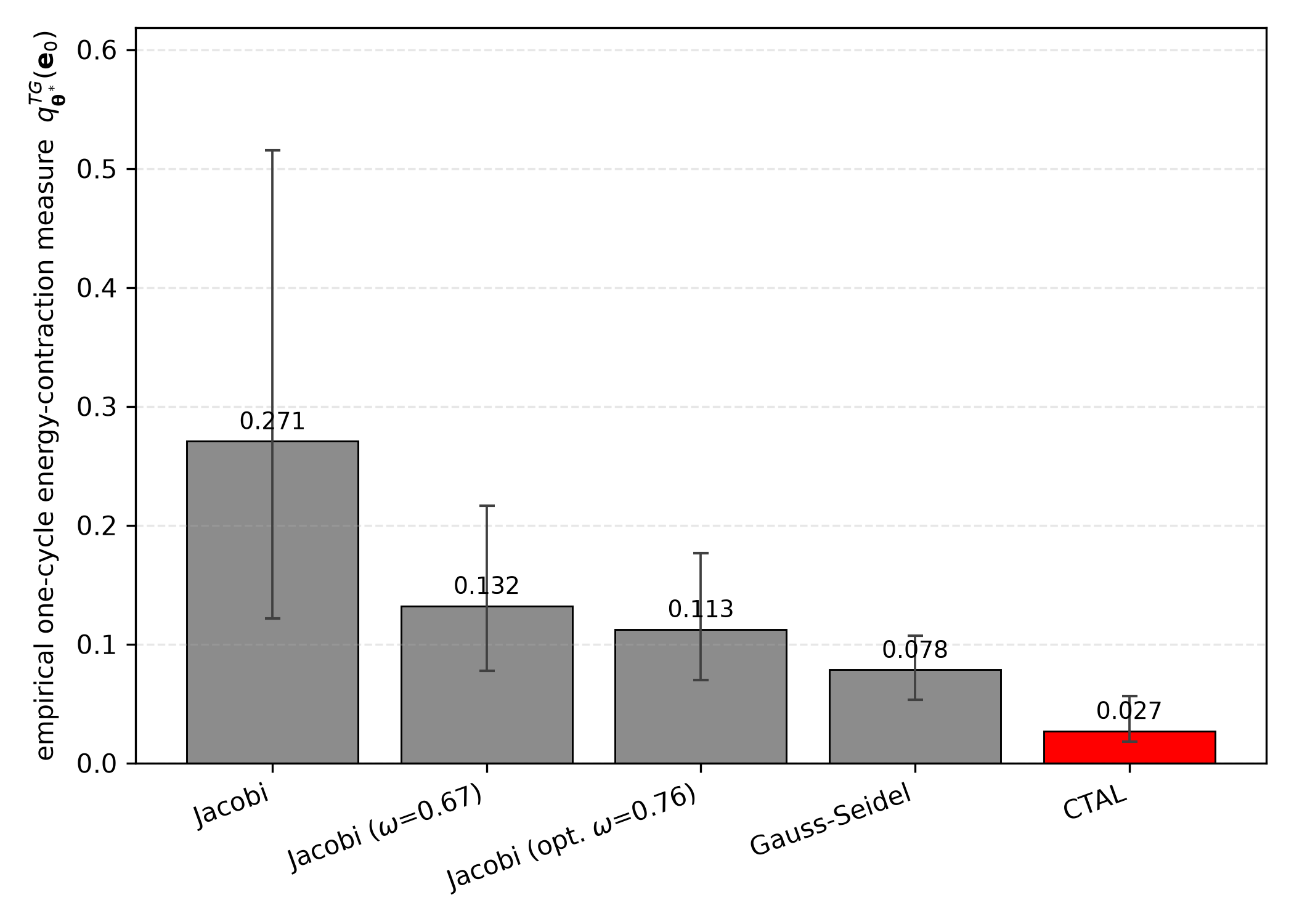}
	\caption{Empirical one-cycle energy-contraction measure on the training problem for the tested smoothers.
		Bars show the sample mean;
		error bars indicate the observed [min, max] range over the same 25 initial fine-grid errors $\bm{e}_0$.}
	\label{fig:2d_E_TG_training}
\end{figure}

\begin{figure}[!htbp]
	\centering
	\includegraphics[width=.9\linewidth]
	{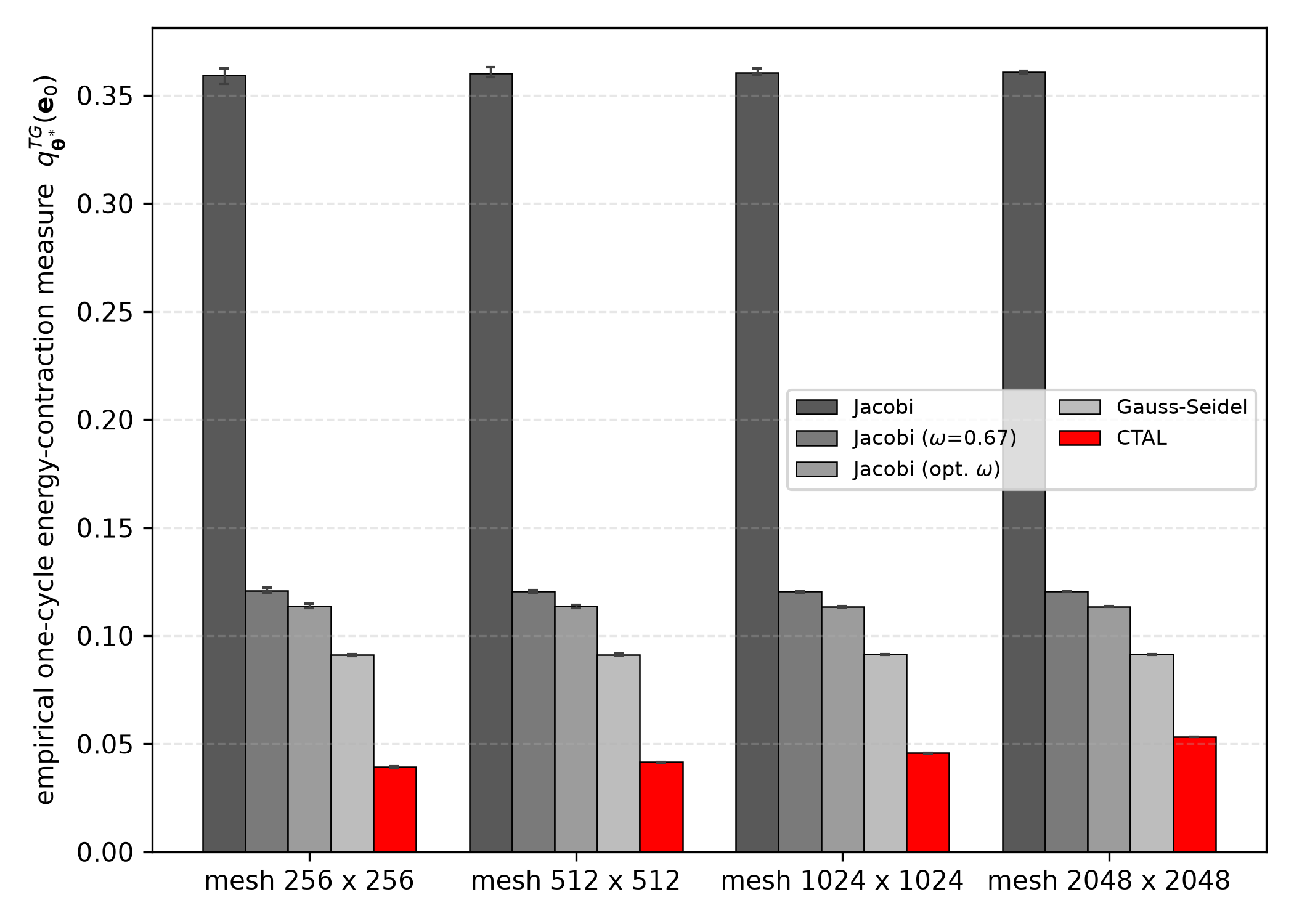}
	\caption{Empirical one-cycle energy-contraction measure on the deployment meshes for the tested smoothers,
		the number of sampled initial errors defined on the fine-grid mesh is chosen as $n_{\bm{e}_0}^{\mathrm{samples}}=32$.}
	\label{fig:2d_E_TG_inference}
\end{figure}

\noindent
Figures~\ref{fig:2d_E_TG_training} and \ref{fig:2d_E_TG_inference} report the empirical one-cycle energy-contraction measure
$q_{\bm{\theta}^*}^{\mathrm{TG}}\left(\bm{e}_0\right)$ corresponding to the sampled evaluation of (\ref{eqLoss}),
first on the training problem and then on larger deployment meshes, with the following definition:
\begin{equation}
	q_{\bm{\theta}^*}^{\mathrm{TG}}\left(\bm{e}_0\right) =
	\mathbb{E}_{\bm{e}_0 \sim \mathcal{N}\left(\bm{0},\,\bm{I}\right)}
	\sqrt{q_{\bm{\theta}^*}\left(\bm{e}_0\right)}.
\end{equation}
CTAL yields the smallest measured contraction in these comparisons among the tested smoothers on both the training and deployment problems.
The contraction remains small under mesh refinement,
consistent with the essentially mesh-independent Krylov iteration counts observed in Figure~\ref{fig:2d_conv}.
Because the CTAL smoother is nonlinear, these values represent empirical contractions over the sampled error distribution
and should not be interpreted as the induced $\bm{A}$-norm or spectral radius of a fixed error-propagation operator.

\begin{figure}[!htbp]
	\centering
	\includegraphics[width=.7\textwidth]
	{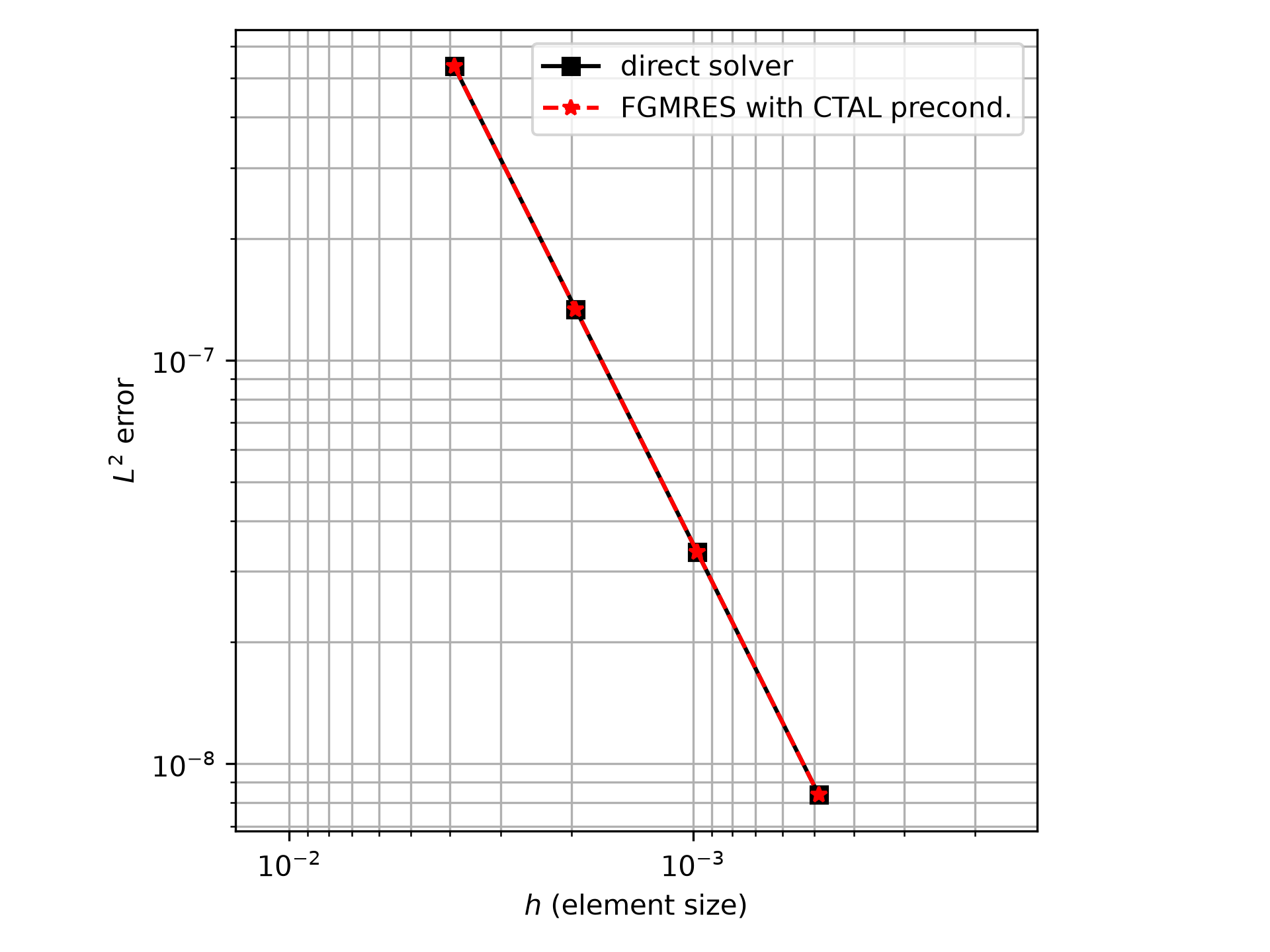}
	\caption{$L^2$-error under h-refinement for the two-dimensional problem, comparing FGMRES with CTAL preconditioning and the direct solver.}
	\label{fig:2d_fem_conv}
\end{figure}

\noindent
Figure~\ref{fig:2d_fem_conv} provides a verification of the iterative solution.
The FGMRES solutions obtained with CTAL agree with the direct-solver solutions and exhibit the expected finite-element h-refinement behavior. Figure~\ref{fig:2d_fem_conv} is a verification of solver accuracy, not a measure of preconditioner effectiveness.

\subsubsection{Computational efficiency}\label{sssec:2D timing}
\noindent
We compare the setup and solve costs of the CTAL geometric multigrid configuration with Ruge-Stüben AMG preconditioners.
Because the two methods use different hierarchy-construction procedures,
the timings represent an end-to-end comparison of the two preconditioner configurations
rather than a controlled comparison of learned and classical smoothers on an identical hierarchy.
Setup and Krylov solution costs are reported separately to distinguish hierarchy construction from repeated preconditioner application.\\

\noindent
For both methods, the hierarchy is constructed on the CPU and the resulting operators are transferred to the GPU.
The coarse-level factorization and the complete FGMRES iteration, including matrix-vector products, preconditioner applications, Arnoldi orthogonalization, and least-squares updates, are performed on the GPU.
Setup time includes hierarchy construction, device transfer, and coarse-level factorization;
solve time includes the complete FGMRES iteration.
The hierarchy and coarse-level factorization are constructed once per linear system and reused throughout the solve.
All GNN evaluations associated with CTAL smoothing are included in the reported solve time.
Both methods store Krylov basis vectors contiguously.
Reported times are medians over 11 runs on each mesh.
Further implementation and timing details are given in \ref{app:implementation}.\\

\begin{figure}[!htbp]
	\centering
	\includegraphics[width=\textwidth]{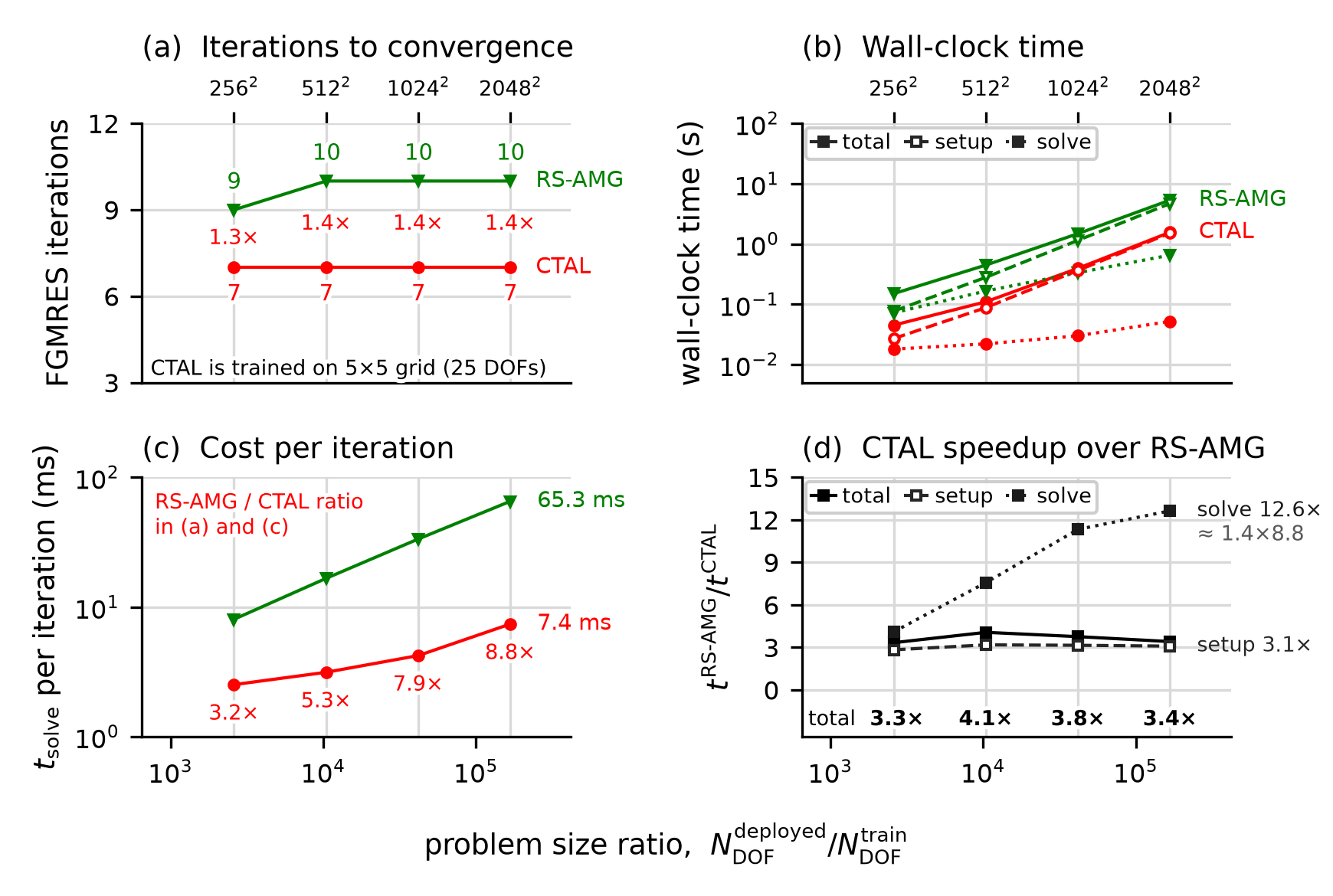}
	\caption{FGMRES iteration counts (a), setup, solve, and total wall-clock times (b),
		solve time per FGMRES iteration (c), and speedup $t^{\mathrm{AMG}}/t^{\mathrm{CTAL}}$ of CTAL in setup, solve, and total time (d) for the two-dimensional problem under mesh refinement
		(0.065 to 4.19 million unknowns), with FGMRES preconditioned by CTAL geometric multigrid or Ruge-St\"uben AMG (RS-AMG).
		The horizontal axis shows the number of unknowns normalized by that of the 25-unknown training problem stated in (a).
		All panels show only the deployed meshes.
		The top axis indicates the mesh resolution.
		CTAL is red and RS-AMG green; curves in (a) and (b) are labeled at their right ends.
		In (b) and (d), setup is dashed and solve dotted.
		Times are medians over 11 runs on each mesh.
		The total time (solid line) is the median of the sums of setup and solve times for individual runs,
		and the bold labels in (d) give the end-to-end speedup $t_{\mathrm{total}}^{\mathrm{AMG}} / t_{\mathrm{total}}^{\mathrm{CTAL}}$.
		In (c), the solve time, including the Krylov update, is divided by the number of FGMRES iterations.}
	\label{fig:2d_timing}
\end{figure}

\noindent
Figure~\ref{fig:2d_timing} plots FGMRES iteration counts and setup, solve, and total wall-clock times under mesh refinement
against the number of unknowns normalized by that of the 25-unknown training problem.
For the deployed meshes, panel~(c) shows the solve time per FGMRES iteration,
and panel~(d) shows the ratio of each AMG time to the corresponding CTAL time.
CTAL has lower setup time on all four meshes, with setup speedups of approximately  2.8--3.1$\times$ relative to Ruge-Stüben AMG (Figure~\ref{fig:2d_timing}(d)).
Both setup times grow nearly in proportion to the number of unknowns, by factors of about 56 for CTAL and 61 for AMG for a 64-fold increase (Figure~\ref{fig:2d_timing}(b)), so this ratio changes little under refinement.
This difference reflects the complete preconditioner construction: CTAL uses a prescribed geometric hierarchy,
whereas Ruge–Stüben AMG performs algebraic coarsening and constructs interpolation and Galerkin coarse-grid operators.
The setup-time advantage therefore cannot be attributed to the learned smoother alone.\\

\noindent
Solve time excludes setup.
Across the four meshes, the solve-time speedup of CTAL over AMG increases from 4.1 to 12.6 (Figure~\ref{fig:2d_timing}(d)),
with CTAL requiring seven FGMRES iterations on every mesh and AMG requiring nine or ten (Figure~\ref{fig:2d_timing}(a)).
Both the iteration count and the cost per iteration contribute to the solve-time ratio.
From the coarsest to the finest mesh, the time per iteration ranges from 2.5 to 7.4~ms for CTAL, compared with 8.0 to 65.3~ms for AMG (Figure~\ref{fig:2d_timing}(c)).
The ratio of iteration counts (red labels in Figure~\ref{fig:2d_timing}(a)) is 1.3 on the coarsest mesh and 1.4 on the other three, whereas the ratio of the costs per iteration (red labels in Figure~\ref{fig:2d_timing}(c)) grows from 3.2 to 8.8,
so the increase in the solve-time speedup under refinement comes mainly from the cost per iteration.
On the finest mesh, the solve-time speedup of 12.6 is the product of the two ratios, approximately $1.4\times8.8$ (gray text in Figure~\ref{fig:2d_timing}(d)).
The difference in cost per iteration mainly reflects the smoothers:
a CTAL smoothing step consists of a residual evaluation and one network evaluation, both of which process all unknowns in parallel,
whereas each Gauss-Seidel sweep in AMG requires a sparse triangular solve, which offers limited parallelism on a GPU.
While the number of unknowns grows about 64-fold, the CTAL solve time grows from 0.018 to 0.052~s.
Over the same meshes, the AMG solve time grows from 0.072 to 0.653~s (Figure~\ref{fig:2d_timing}(b)).\\

\noindent
When setup and solve times are combined, CTAL has lower total wall-clock time for all four meshes,
with end-to-end speedups ranging from 3.3$\times$ to 4.1$\times$.
The total-time ratio is approximately a weighted average of the setup and solve ratios,
with weights equal to the fractions of total CTAL time spent on setup and on the solve.
Its curve in Figure~\ref{fig:2d_timing}(d) therefore lies between the other two.
Because setup accounts for 80--97\% of the total CTAL time on the three finer meshes (Figure~\ref{fig:2d_timing}(b)), the total-time ratio is closer to the setup ratio.
These results characterize the complete solver configurations tested here
and should not be interpreted as a controlled timing comparison between learned
and classical smoothers on an identical multigrid hierarchy.
The principal numerical result is the essentially mesh-independent Krylov convergence of the transferred CTAL smoother;
the timing results quantify the computational cost of its deployment in the present implementation.\\

\subsubsection{Generalization}\label{sssec:2D generalization}
\begin{figure}[!htbp]
	\centering
	\includegraphics[width=\linewidth]
	{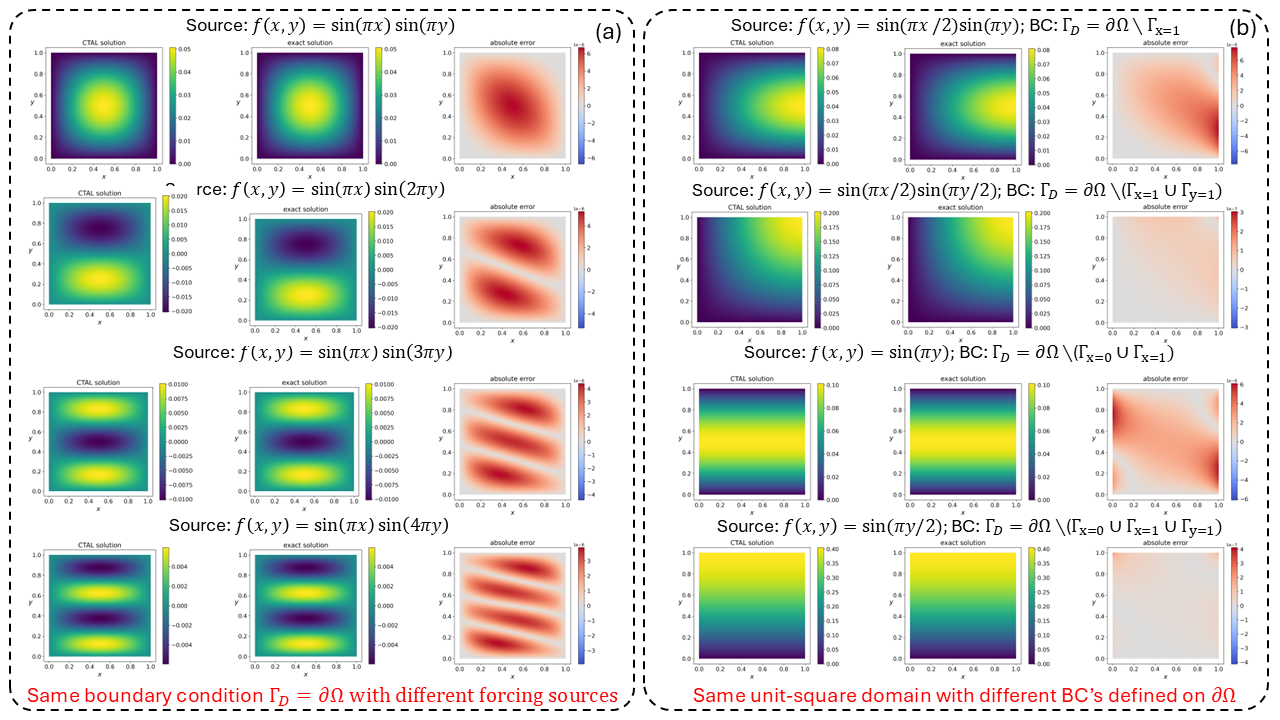}

	\par\smallskip

	\begin{minipage}[t]{0.32\textwidth}
		\vspace{0pt}
		\centering
		\includegraphics[width=\linewidth]
		{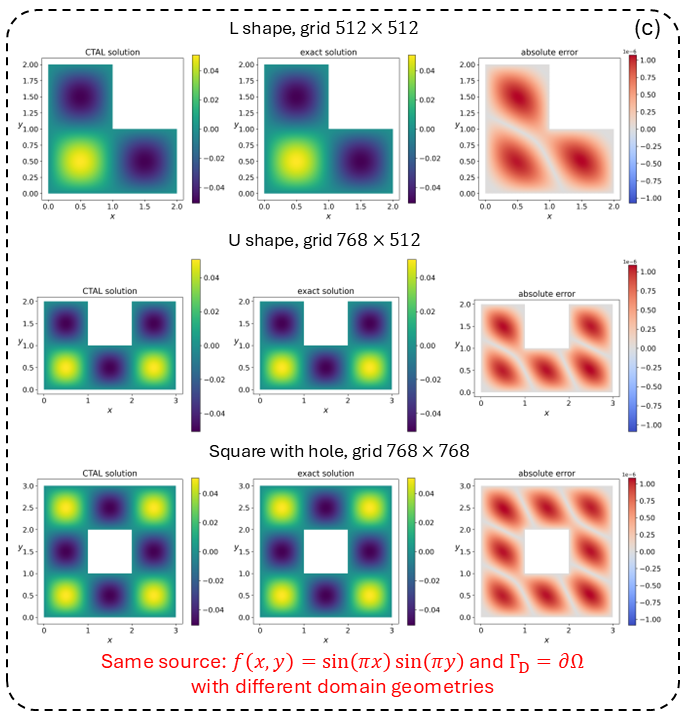}
	\end{minipage}
	\hfill
	\begin{minipage}[t]{0.65\textwidth}
		\vspace{0pt}
		\centering
		\scriptsize
		\setlength{\tabcolsep}{2.5pt}
		\begin{tabular}{cccc}
			\hline
			Test case & \makecell{maximum \\ abs. err.} & \makecell{$L^2$ \\ rel. err.} & \makecell{Krylov \\ iterations}\\
			\hline
			Forcing Source (a) & & & \\
			$f(x,y) = \sin\left(\pi x\right)\sin\left(\pi y\right)$  & 6.700e-8 & 1.322e-6 & 6\\
			$f(x,y) = \sin\left(\pi x\right)\sin\left(2\pi y\right)$ & 5.300e-8 & 2.727e-6 & 6\\
			$f(x,y) = \sin\left(\pi x\right)\sin\left(3\pi y\right)$ & 4.400e-8 & 4.498e-6 & 6\\
			$f(x,y) = \sin\left(\pi x\right)\sin\left(4\pi y\right)$ & 3.900e-8 & 6.739e-6 & 6\\
			\hline
			Boundary Condition (b) & & & \\
			$\Gamma_D = \partial\Omega \setminus \Gamma_{x=1}$
			& 7.700e-8 & 6.747e-7 & 6\\
			$\Gamma_D = \partial\Omega \setminus \left(\Gamma_{x=1} \cup \Gamma_{y=1} \right)$
			& 3.040e-7 & 3.508e-7 & 7\\
			$\Gamma_D = \partial\Omega \setminus \left(\Gamma_{x=0} \cup \Gamma_{x=1} \right)$
			& 6.100e-8 & 3.160e-7 & 6\\
			$\Gamma_D = \partial\Omega \setminus \left(\Gamma_{x=0} \cup \Gamma_{x=1} \cup \Gamma_{y=1} \right)$
			& 4.120e-7 & 9.702e-8 & 7\\
			\hline
			Domain Geometry (c) & & & \\
			L-shape
			& 1.073e-6 & 2.163e-5 & 6\\
			U-shape
			& 1.086e-6 & 2.172e-5 & 6\\
			Square with a hole
			& 1.086e-6 & 2.186e-5 & 6\\
			\hline
		\end{tabular}
	\end{minipage}
	\hfill
	\caption{Deployment of the CTAL smoother without retraining
		for two-dimensional Poisson problems with changes in
		(a) forcing function, (b) Dirichlet boundary data, and (c) computational domain.
		The table reports maximum absolute error, relative $L^2$ error, and FGMRES iteration count for each case.}
	\label{fig:generalization}
\end{figure}

\noindent
We next examine whether the CTAL smoother can be deployed without retraining
when problem characteristics differ from the training configuration.
Figure~\ref{fig:generalization} considers variations in the forcing function, Dirichlet boundary conditions, and computational domain.
In all cases, the same trained network parameters are used without retraining and $n_{\mathrm{levels}}^{\mathrm{deployment}} = 2$.\\

\noindent
Figure~\ref{fig:generalization}(a) varies the forcing function on a fixed $1024\times1024$ mesh.
The CTAL-preconditioned solver converges in six FGMRES iterations for all four forcing functions,
while the converged solutions agree with the analytical solutions, with maximum absolute errors below $6.7\times10^{-8}$.
Thus, for the tested forcing functions, the change in the right-hand side has essentially no effect on the observed Krylov convergence.\\

\noindent
Figure~\ref{fig:generalization}(b) considers four Dirichlet boundary configurations on the same domain and mesh.
The same CTAL smoother converges in six or seven FGMRES iterations without retraining, with maximum absolute errors below $4.12\times10^{-7}$.
The small variation in iteration count indicates that the preconditioner remains effective under the tested changes in boundary conditions.\\

\noindent
Figure~\ref{fig:generalization}(c) considers an L-shaped domain, a U-shaped domain, and a square domain containing an interior hole.
Despite the changes in domain geometry and graph topology,
the unchanged CTAL smoother converges in six FGMRES iterations for all three cases.
The maximum absolute errors remain below $1.09\times10^{-6}$.\\

\noindent
Taken together, these experiments show that the learned smoother retains comparable Krylov convergence
without retraining across the tested variations in forcing function, boundary conditions, and domain geometry.
Across all eleven cases, FGMRES converges in six or seven iterations;
the count remains six for all tested forcing functions and domain geometries and
varies by at most one iteration for the boundary-condition tests.
This complements the refinement study in Figure~\ref{fig:2d_conv}:
Figure~\ref{fig:2d_conv} demonstrates essentially mesh-independent iteration counts
under increasing problem size and hierarchy depth,
whereas Figure~\ref{fig:generalization} demonstrates robustness of the same learned smoother to changes in problem configuration.

\subsubsection{Sensitivity analysis}\label{sssec:2D sensitivity analysis}
\noindent
We examine the sensitivity of the learned smoother to two aspects of training: the training objective and the size of the training problem.\\

\noindent
\textbf{Effect of the training objective:} To compare CTAL with alternative training formulations,
we train the same GNN architecture with CTAL and supervised imitation of weighted-Jacobi and Gauss–Seidel corrections.
The network architecture, optimizer, and sampled training errors are held fixed.
The imitation objectives train the network against classical smoother targets,
whereas CTAL evaluates the learned smoother through the complete two-grid cycle,
with coarse-grid correction included in the training pathway.\\

\noindent
Table~\ref{tab_different_objective} shows a consistent ordering between the training objectives.
Across the four deployment meshes, CTAL gives empirical one-cycle contraction measures of 0.039--0.050,
compared with 0.078--0.080 for Gauss-Seidel imitation and 0.120--0.121 for weighted-Jacobi imitation.
The same ordering is reflected in FGMRES convergence for the two-level deployment used in this comparison ($n_\mathrm{levels}=2$):
CTAL requires six iterations on every mesh, Gauss-Seidel imitation requires seven, and weighted-Jacobi imitation requires eight to nine.
Thus, for the tested formulations, training with the CTAL objective produces lower cycle-level contraction and fewer Krylov iterations than training the same architecture to imitate the classical smoothers.

\begin{table}[!htbp]
	\centering
	\begin{tabular}{lcccc}
		\hline
		Loss/Mesh  & 256$\times$256 & 512$\times$512 & 1024$\times$1024 & 1536$\times$1536\\
		\hline
		weighted Jacobi ($\omega=2/3$)
		& 0.121 (8) & 0.120 (8) & 0.120 (8) & 0.120 (9) \\
		Gauss--Seidel
		& 0.078 (7) & 0.079 (7) & 0.080 (7) & 0.080 (7) \\
		CTAL
		& 0.039 (6) & 0.041 (6) & 0.046 (6) & 0.050 (6) \\
		\hline
	\end{tabular}
	\caption{Empirical one-cycle energy-contraction measure for GNN smoothers trained
		using CTAL and classical-smoother imitation objectives.
		Corresponding Krylov FGMRES iteration counts are shown in parentheses.}
	\label{tab_different_objective}
\end{table}

\begin{figure}[!htbp]
	\centering
	\includegraphics[width=.45\textwidth]{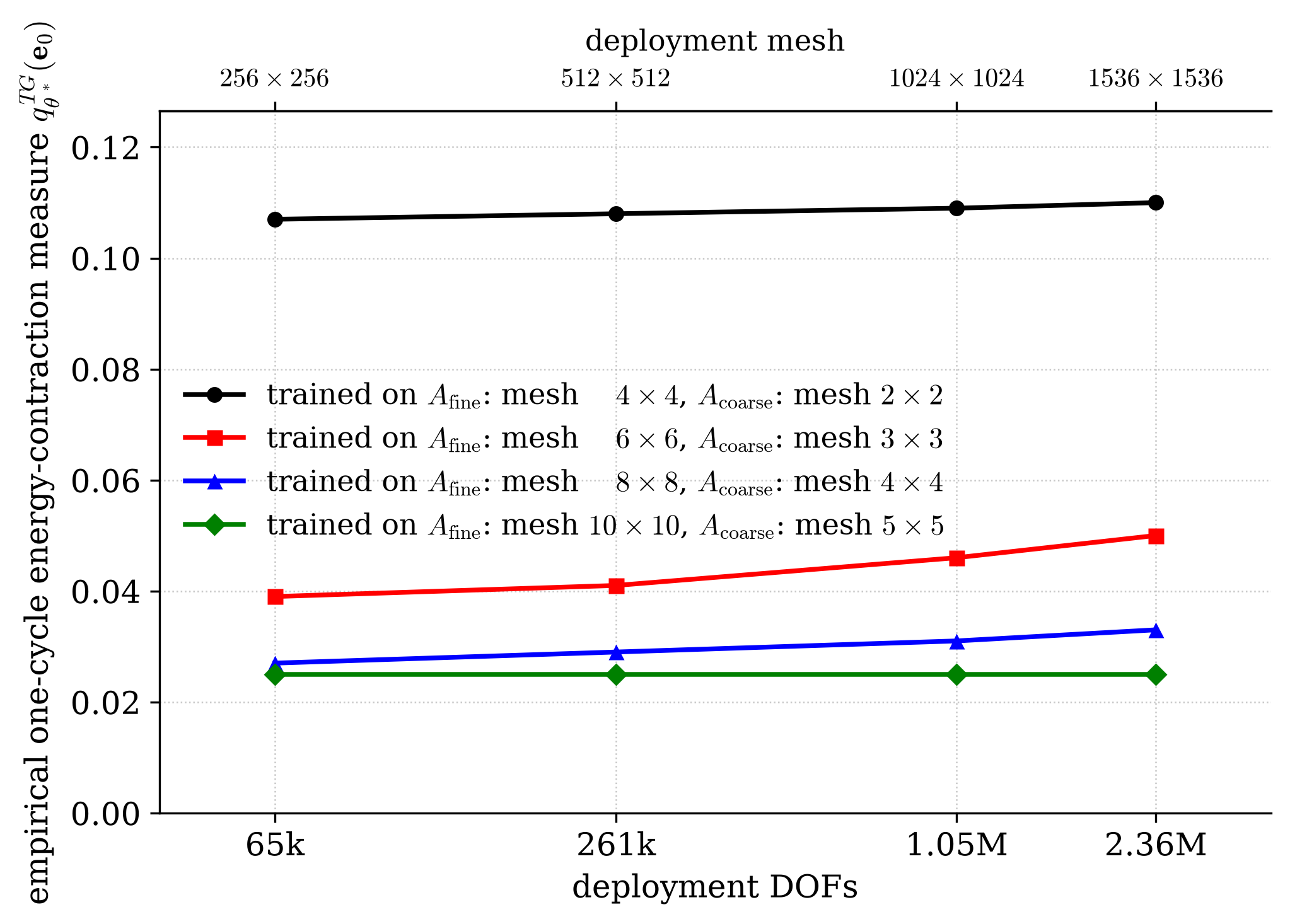}
	\includegraphics[width=.49\textwidth]{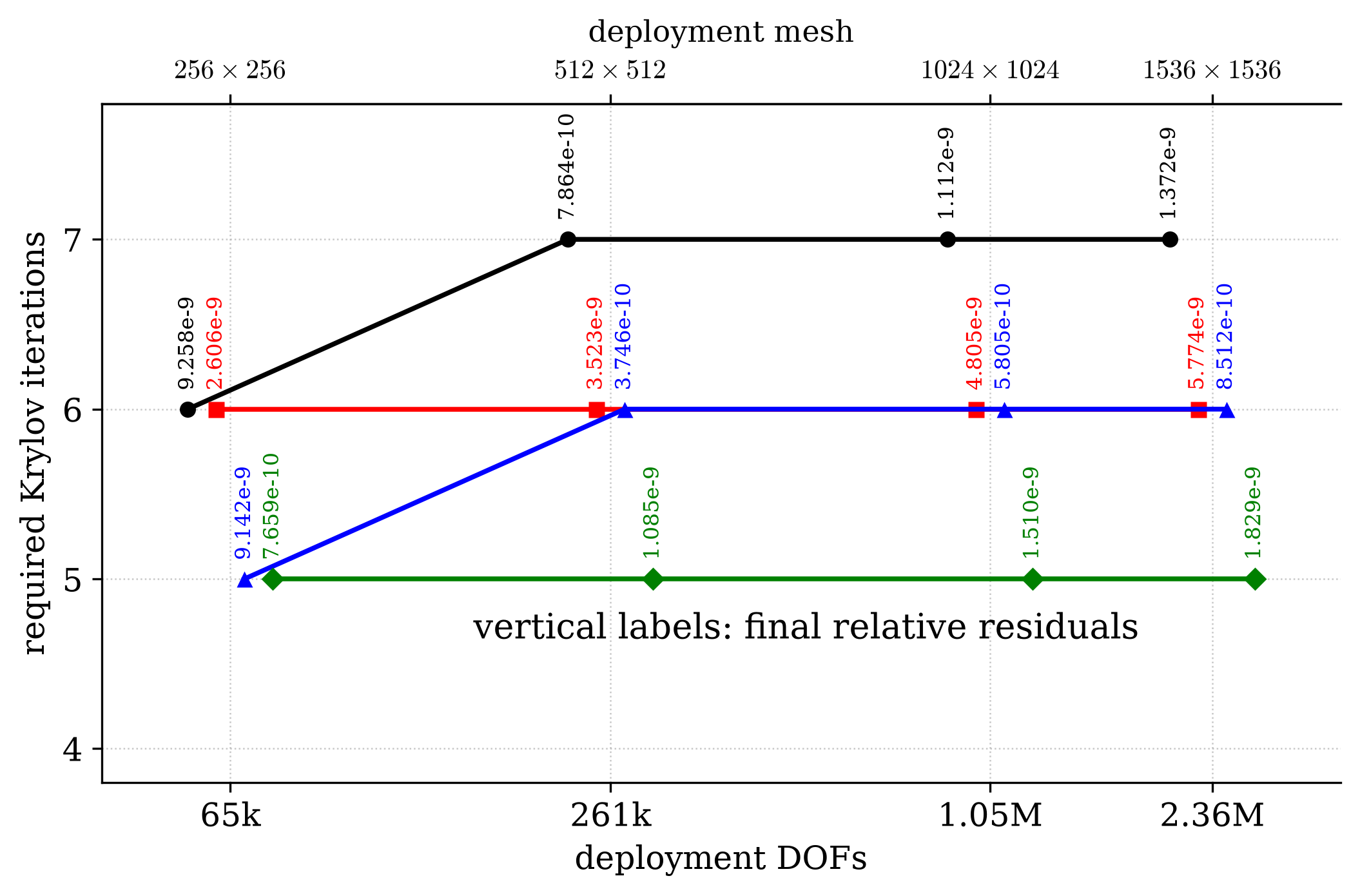}
	\caption{The empirical one-cycle energy-contraction measure versus the number of deployment DOFs for CTAL smoothers trained on different canonical two-grid problems (left); the corresponding Krylov iteration count and final relative residuals (right).}
	\label{fig:sen2}
\end{figure}

\noindent
\textbf{Effect of training-problem size:}
We next examine sensitivity to the size of the two-grid problem used for CTAL training
while holding the network architecture and other training parameters fixed.
Each training problem comprises a fine grid and an associated coarse grid;
Figure~\ref{fig:sen2} identifies the training problem by its fine-grid size.\\

\noindent
Figure~\ref{fig:sen2} shows two distinct effects.
First, larger training problems yield smaller empirical one-cycle contraction measures and fewer Krylov iterations after deployment.
Increasing the training fine-grid size from $4\times4$ to $6\times6$ reduces the contraction measure from approximately 0.11 to 0.04--0.05
and reduces the FGMRES iteration count to six on all four deployment meshes.
Further increases in training size continue to improve convergence: the $8\times8$ model requires five to six iterations,
whereas the $10\times10$ model requires five iterations and gives contraction measures of approximately 0.025.\\

\noindent
Second, for each trained model, the contraction measure and Krylov iteration count vary only weakly as the deployment mesh is refined.
Even the $4\times4$ training case requires only six to seven iterations across deployment meshes ranging from $256\times256$ to $1536\times1536$,
while the $6\times6$ case requires six iterations throughout.
Thus, increasing the training-problem size improves the absolute contraction and Krylov convergence rate,
whereas the weak dependence of iteration count on deployment mesh size is already evident for the smaller training problems.
The $6\times6$ fine-grid case used in the main experiments is therefore a deliberately small two-grid training problem that demonstrates transfer well beyond the training scale; it is not claimed to be the optimal training size.

\FloatBarrier
\subsection{Three-dimensional problems}\label{ssec:3D}
\noindent
We consider the Poisson equation on the unit cube  $\Omega=\left[0,\,1\right]^3$,
with homogeneous Dirichlet boundary conditions on $\partial\Omega$.
The source term is chosen as
\begin{equation}
	f^{\mathrm{3D}}(x,\,y,\,z) = \sin{\left(\pi x\right)} \sin{\left(\pi y\right)} \sin{\left(\pi z\right)},
\end{equation}
for which the exact solution is
\begin{eqnarray}
	u^{\mathrm{3D}}_{\mathrm{exact}} = \frac{1}{3\pi^2}
	\sin{\left(\pi x\right)}
	\sin{\left(\pi y\right)}
	\sin{\left(\pi z\right)}.
\end{eqnarray}

\noindent
The three-dimensional smoother is trained on the $6\times6\times6\rightarrow3\times3\times3$
two-grid hierarchy grids described in Section \ref{sssec:training problem}.
The GNN architecture and hyperparameters are identical to those used in the two-dimensional case, with $d_h=2,\,d_e=2$ and $L=1$.
To accommodate the larger training problem, the number of random training vectors is increased to $n_{\bm{e}_0}=125$,
with a mini-batch size of 25.
All other training parameters are unchanged, including one pre- and one post-smoothing application, $\nu_1=\nu_2=1$.
The training was carried out separately from the two-dimensional problem.
The corresponding training history is reported in Figure~\ref{fig:training_loss}.\\

\noindent
The resulting smoother is deployed without retraining on the three-dimensional test problems
and is applied on each non-coarsest multigrid level.
During deployment, two pre- and two post-smoothing applications are used, $\nu_1=\nu_2=2$.
Thus, the learned network parameters are unchanged between training and deployment,
although the number of smoother applications per multigrid cycle is increased.

\subsubsection{Convergence behavior and flexible-Arnoldi diagnostic}\label{sssec:3D conv}
\begin{figure}[!htbp]
	\centering

	\begin{minipage}[t]{0.48\linewidth}
		\centering
		\includegraphics[width=\linewidth]{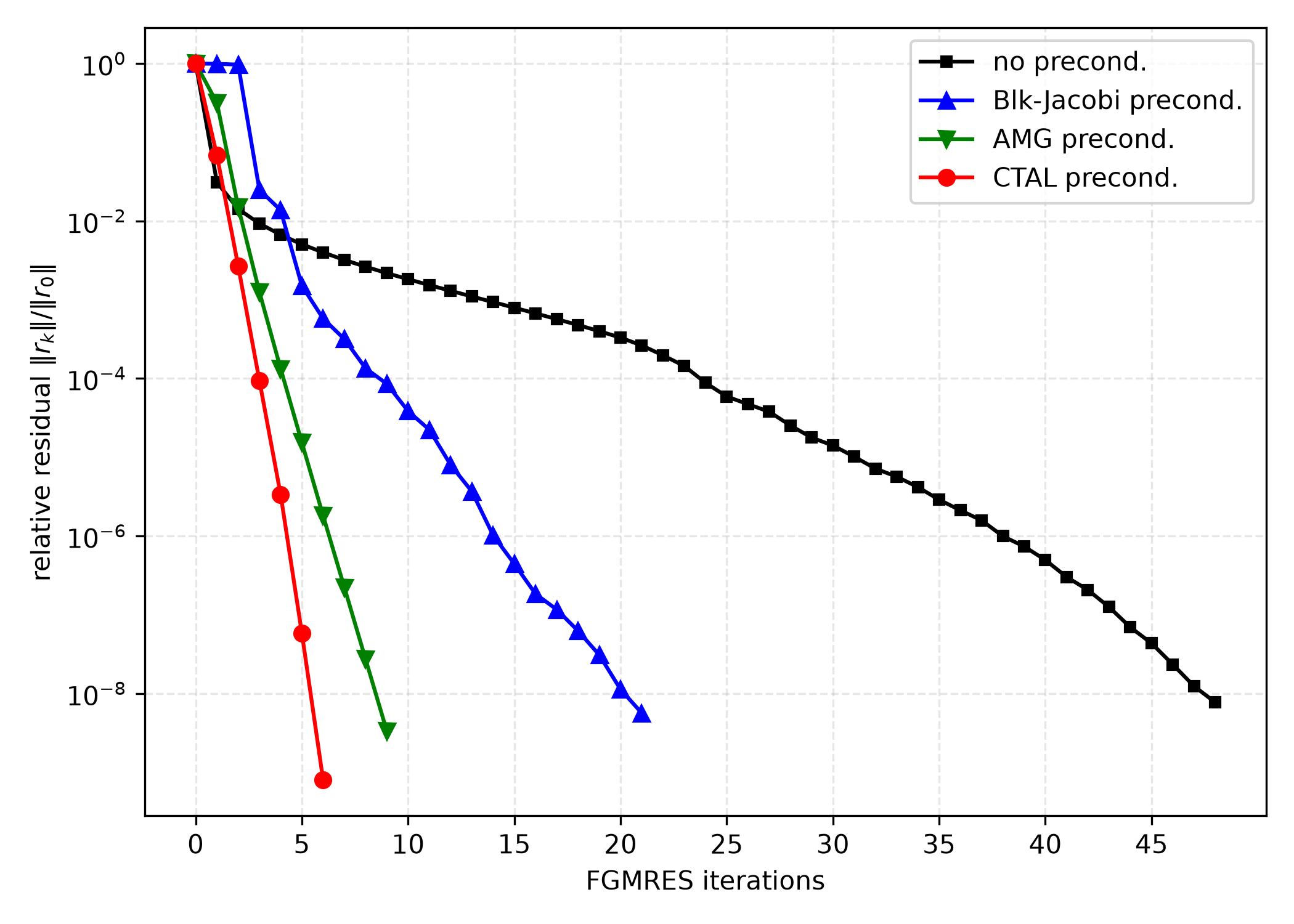}\par
		(a)
	\end{minipage}\hfill
	\begin{minipage}[t]{0.48\linewidth}
		\centering
		\includegraphics[width=\linewidth]{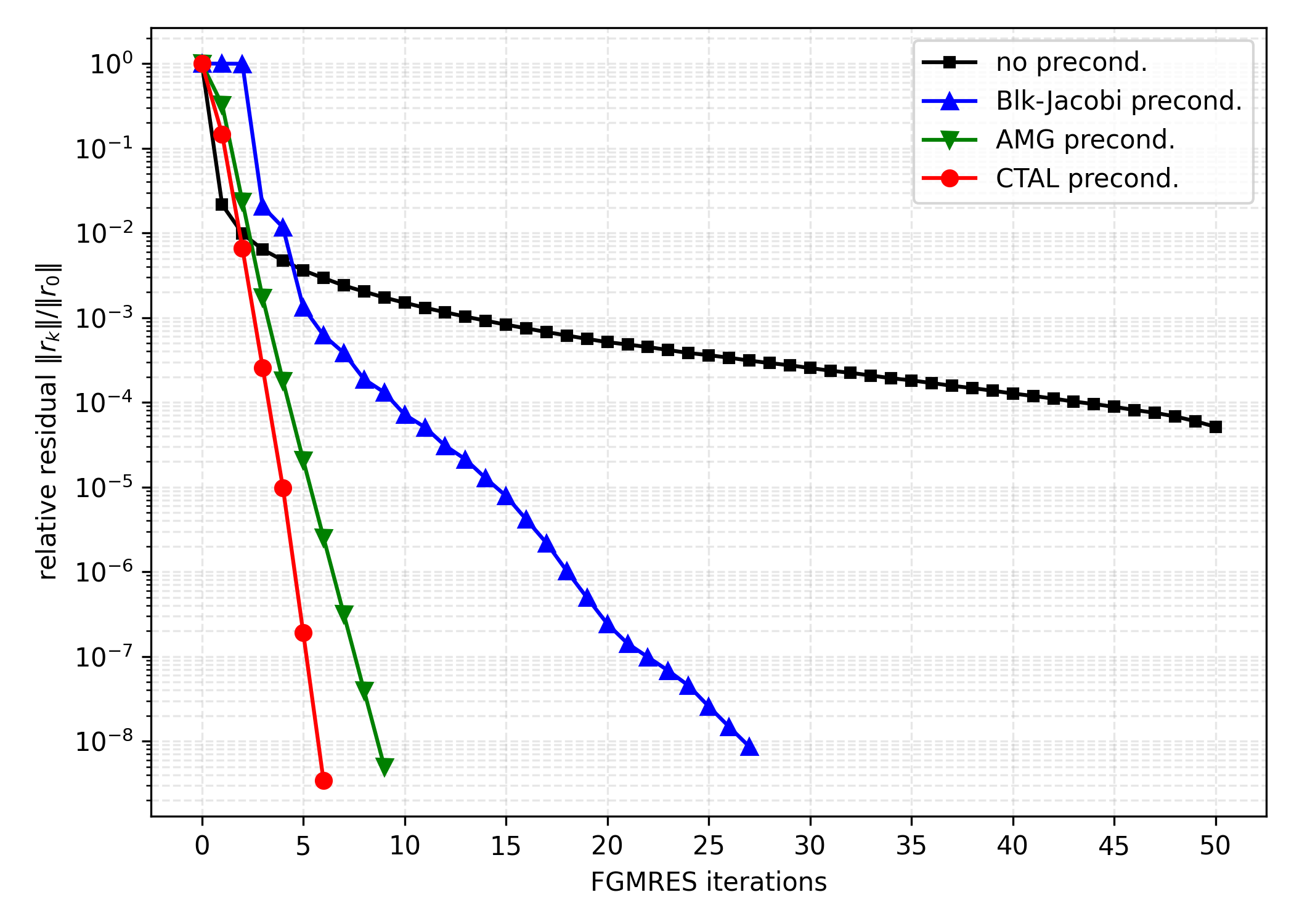}\par
		(b)
	\end{minipage}\par\medskip
	\begin{minipage}[t]{0.48\linewidth}
		\centering
		\includegraphics[width=\linewidth]{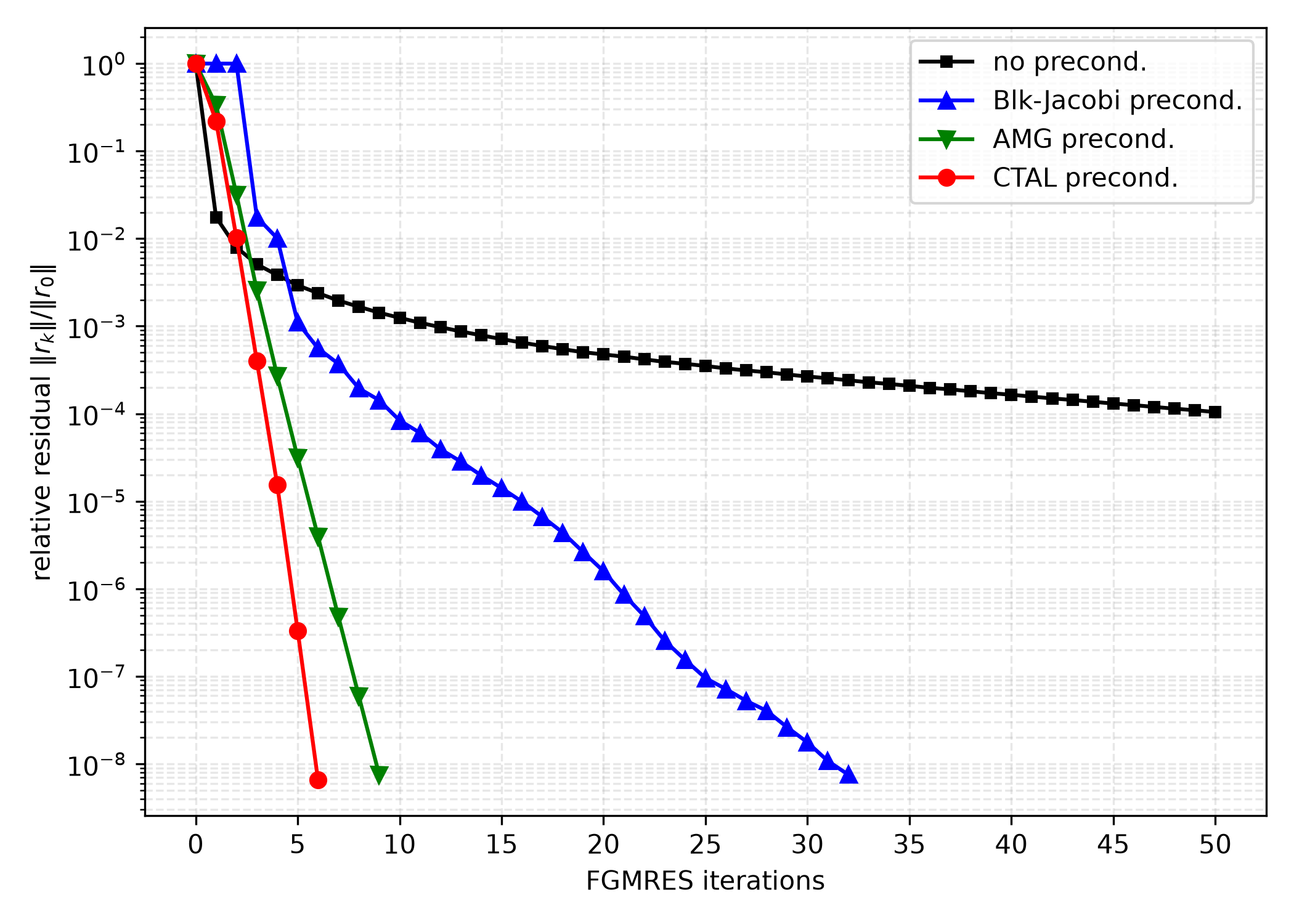}\par
		(c)
	\end{minipage}\hfill
	\begin{minipage}[t]{0.48\linewidth}
		\centering
		\includegraphics[width=\linewidth]{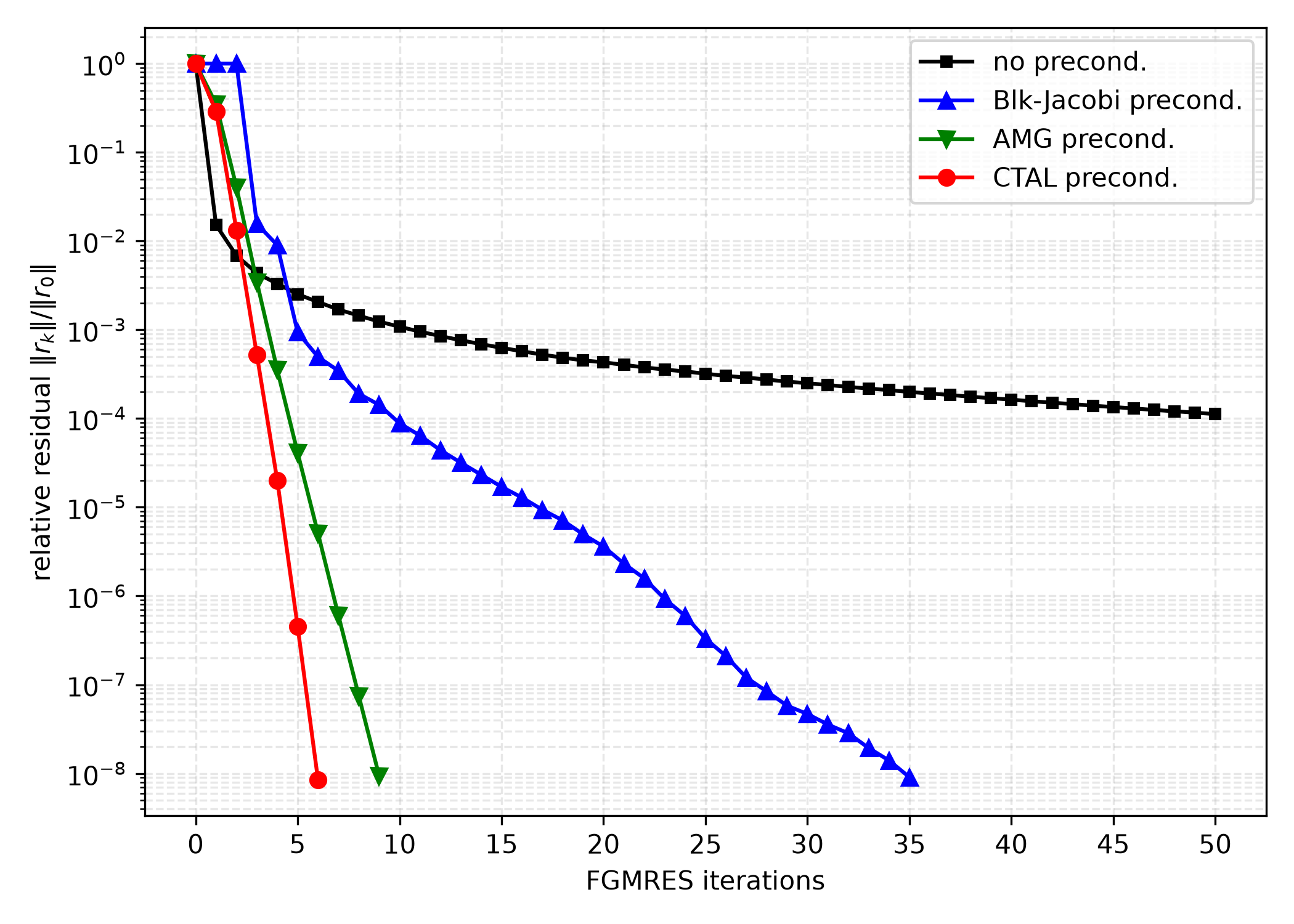}\par
		(d)
	\end{minipage}
	\caption{FGMRES relative residual histories for the three-dimensional problem under mesh refinement,
	(a) $32\times32\times32$, $n_{\mathrm{levels}} = 4$;
	(b) $64\times64\times64$, $n_{\mathrm{levels}} = 5$;
	(c) $96\times96\times96$, $n_{\mathrm{levels}} = 5$;
	(d) $128\times128\times128$, $n_{\mathrm{levels}} = 5$.}
	\label{fig:3d_conv}
\end{figure}

\noindent
Figure~\ref{fig:3d_conv} shows the FGMRES convergence histories for the three-dimensional refinement sequence.
CTAL converges in six iterations on all four meshes,
while Ruge-St\"uben AMG requires nine throughout.
Thus, both multigrid preconditioners exhibit essentially mesh-independent Krylov iteration counts over the tested refinement sequence,
with CTAL consistently requiring fewer iterations.
In contrast, the iteration count for block Jacobi increases with refinement, while the unpreconditioned solver converges substantially more slowly.\\

\begin{figure}[!htbp]
	\centering
	\includegraphics[width=1.0\textwidth]
	{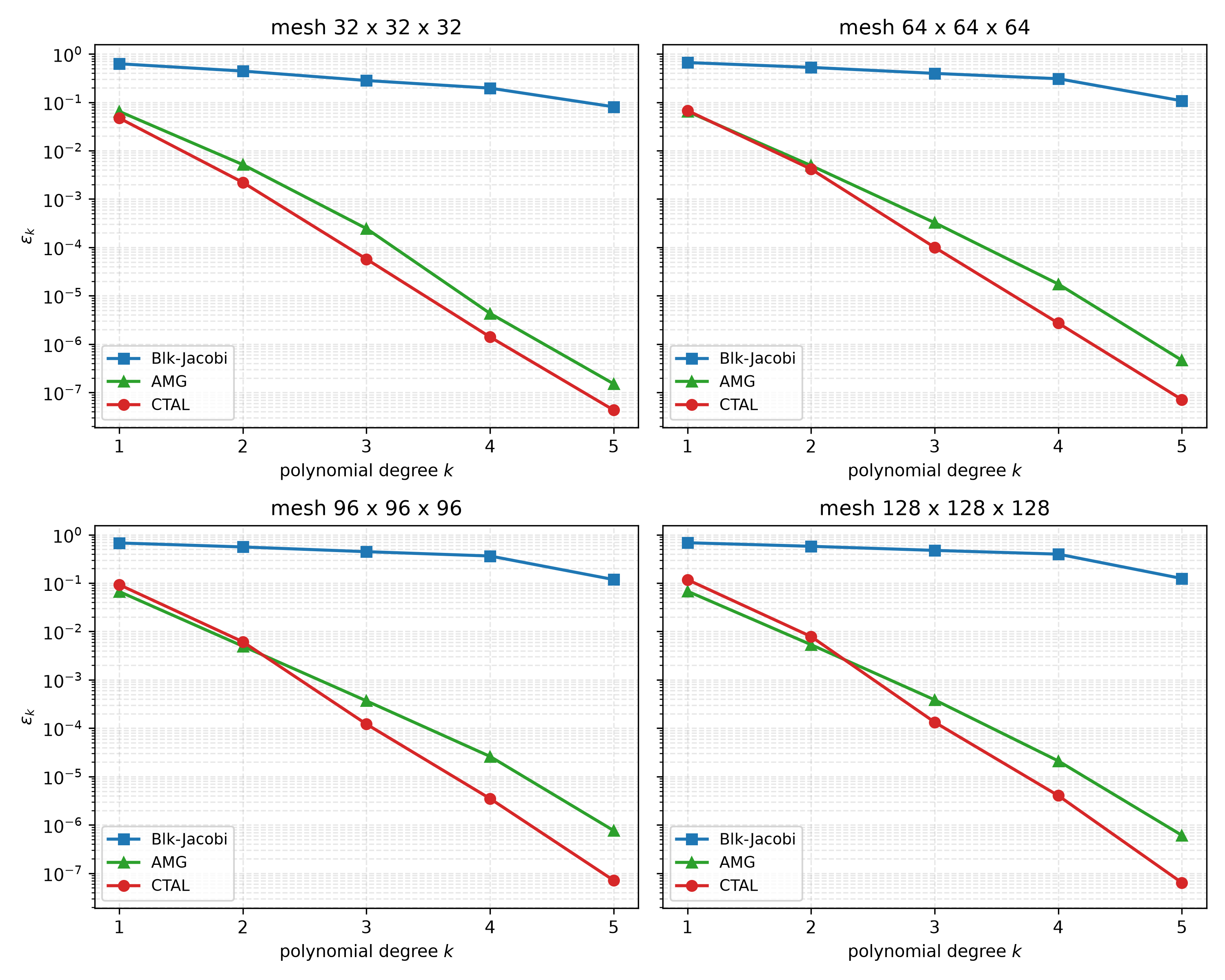}
	\caption{Flexible-Arnoldi Hessenberg-spectrum diagnostic $\epsilon_k$
		for the three-dimensional problem under mesh refinement.
		The diagnostic is computed from the eigenvalues of the Hessenberg matrix generated by FGMRES
		and is not a spectral characterization of a fixed CTAL-preconditioned operator.}
	\label{fig:3d_Ritz}
\end{figure}

\noindent
Figure~\ref{fig:3d_Ritz} reports the flexible-Arnoldi Hessenberg-spectrum diagnostic defined in Equation (\ref{eq:eps_k}).
CTAL produces smaller values of $\epsilon_k$ than block Jacobi over the plotted polynomial degrees and smaller values than AMG at the higher degrees, with the same qualitative behavior observed across the four meshes.
These observations are consistent with the relative convergence behavior in Figure~\ref{fig:3d_conv}.
Because the CTAL V-cycle defines a nonlinear preconditioning action,
however, $\epsilon_k$ is a finite-iteration diagnostic of the generated flexible Arnoldi relation;
it is neither a polynomial approximation measure for a fixed preconditioned operator nor a convergence bound for FGMRES.

\begin{figure}[!htbp]
	\centering
	\includegraphics[width=.5\textwidth]
	{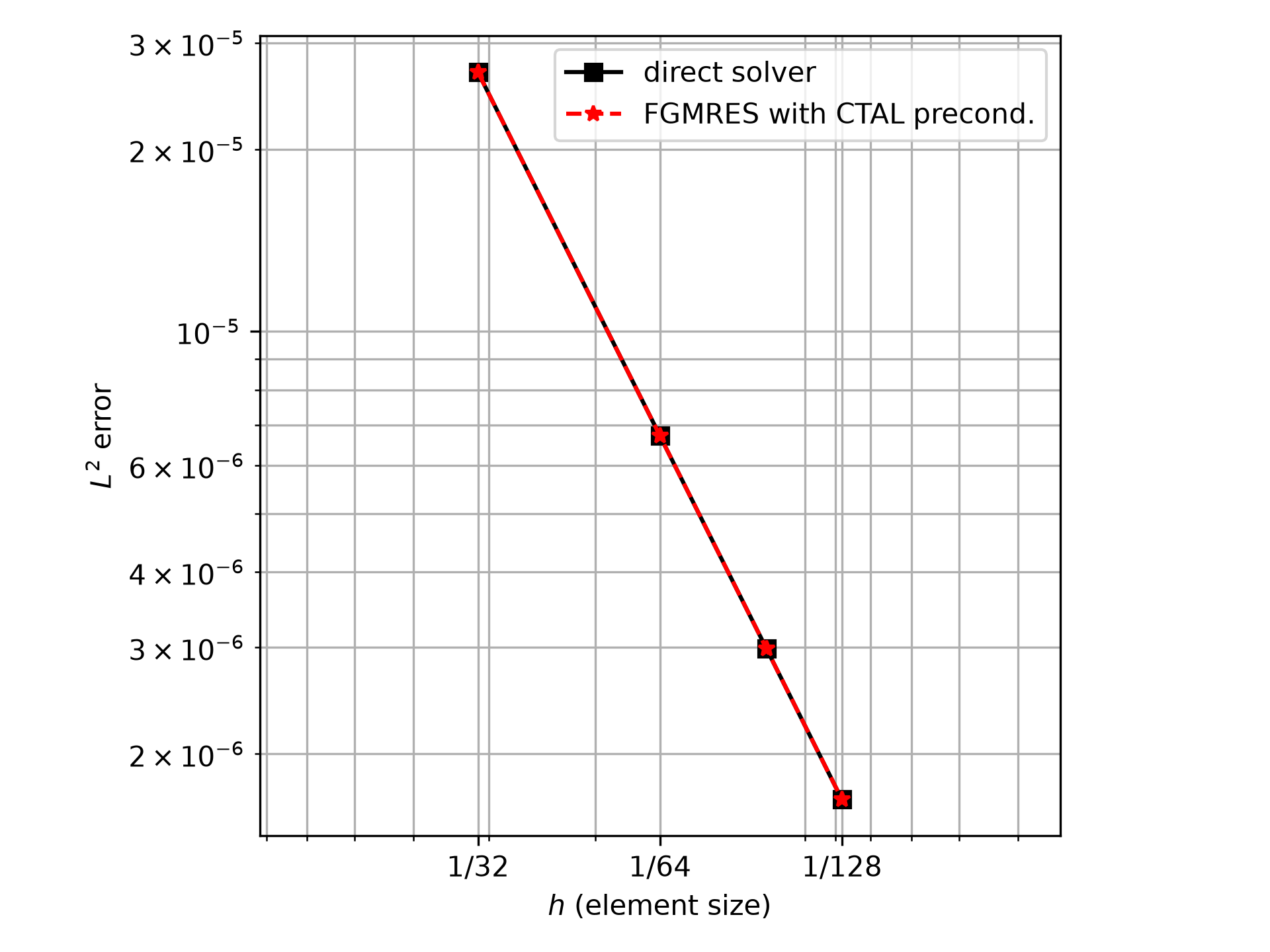}
	\caption{$L^2$-error under $h-$refinement for the three-dimensional problem, comparing FGMRES with CTAL preconditioning and the direct solver.}
	\label{fig:3d_fem_conv}
\end{figure}

\noindent
Figure~\ref{fig:3d_fem_conv} compares the $L^2$-errors obtained with CTAL-preconditioned FGMRES
and the direct solver under $h-$refinement.
It serves as a verification of solution accuracy,
but not a measure of preconditioner effectiveness.

\subsubsection{Computational efficiency}\label{sssec:3D timing}
\begin{figure}[!htbp]
	\centering
	\includegraphics[width=\textwidth]{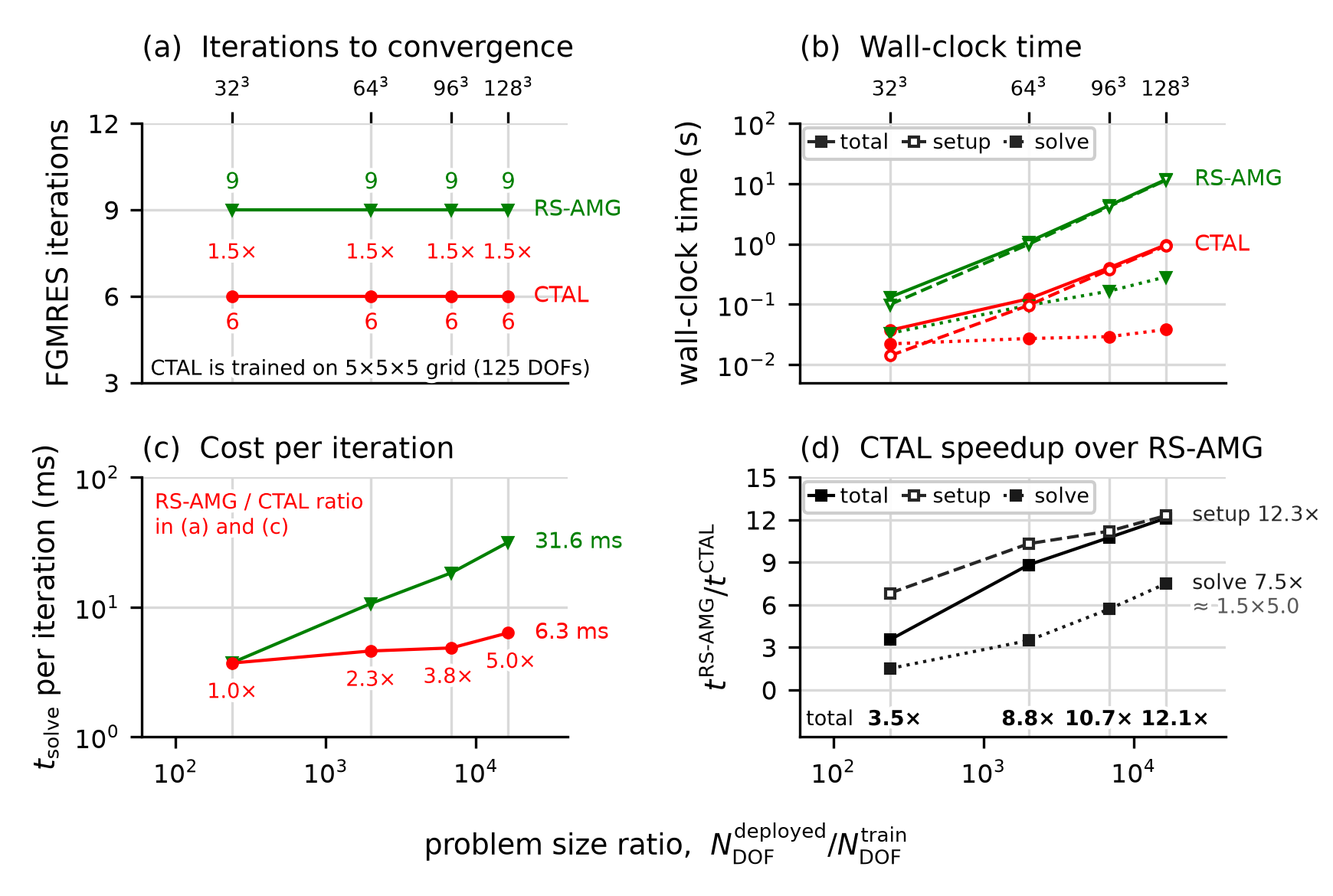}
	\caption{FGMRES iteration counts (a), setup, solve, and total wall-clock times (b),
		solve time per FGMRES iteration (c), and speedup $t^{\mathrm{AMG}}/t^{\mathrm{CTAL}}$ of CTAL in setup, solve, and total time (d) for the three-dimensional problem under mesh refinement
		(0.03 to 2.05 million unknowns), with FGMRES preconditioned by CTAL geometric multigrid or Ruge-St\"uben AMG (RS-AMG).
		The horizontal axis shows the number of unknowns normalized by that of the 125-unknown training problem
		stated in (a).
		All panels show only the deployed meshes.
		The top axis indicates the mesh resolution.
		CTAL is red and RS-AMG green; curves in (a) and (b) are labeled at their right ends.
		In (b) and (d), setup is dashed and solve dotted.
		Times are medians over 11 runs.
		The total time (solid line) is the median of the sums of setup and solve times for individual runs,
		and the bold labels in (d) give the end-to-end speedup $t_{\mathrm{total}}^{\mathrm{AMG}} / t_{\mathrm{total}}^{\mathrm{CTAL}}$.
		In (c), the solve time, including the Krylov update, is divided by the number of FGMRES iterations.}
	\label{fig:3d_timing}
\end{figure}

\noindent
Figure~\ref{fig:3d_timing} compares setup and solve costs for the CTAL geometric multigrid configuration with Ruge-St\"uben AMG for three-dimensional problems.
Panel~(c) shows the solve time per FGMRES iteration, and panel~(d) gives the ratio of each AMG time to the corresponding CTAL time.
As in the two-dimensional study, the two methods use different hierarchy-construction procedures;
the reported timings therefore compare the complete preconditioner configurations
and do not constitute a controlled comparison of learned and classical smoothers on an identical multigrid hierarchy.
As in the two-dimensional study, both methods store Krylov basis vectors contiguously.\\

\noindent
CTAL has lower setup time across the tested three-dimensional meshes.
Relative to CTAL, the AMG setup is approximately 6.8$\times$ to 12.3$\times$
more expensive as the mesh is refined from $32\times32\times32$ to $128\times128\times128$ (Figure~\ref{fig:3d_timing}(d)).
The ratio grows because the AMG setup time increases about 116-fold for a 69-fold increase in the number of unknowns, whereas the CTAL setup time increases about 65-fold (Figure~\ref{fig:3d_timing}(b)).
This difference includes the distinct costs of constructing the prescribed geometric hierarchy used by CTAL and the algebraic coarsening, interpolation, and coarse-grid operators required by Ruge–St\"uben AMG; it therefore cannot be attributed to the learned smoother itself.\\

\noindent
Across the tested meshes, the solve-time speedup of CTAL over AMG ranges from 1.5 to 7.5 (Figure~\ref{fig:3d_timing}(d)),
with CTAL requiring six FGMRES iterations and AMG requiring nine (Figure~\ref{fig:3d_timing}(a)).
Over the four meshes, the CTAL solve time grows from 0.022 to 0.038~s and the AMG solve time from 0.033 to 0.284~s (Figure~\ref{fig:3d_timing}(b)).
The average cost per iteration (Figure~\ref{fig:3d_timing}(c)) is similar for the two methods on the $32\times32\times32$ mesh (3.7~ms each)
and lower for CTAL on the finer meshes (6.3 versus 31.6~ms on the $128\times128\times128$ mesh),
so the solve-time ratio is the product of the ratio of iteration counts (red labels in Figure~\ref{fig:3d_timing}(a)), 1.5, and the ratio of the costs per iteration (red labels in Figure~\ref{fig:3d_timing}(c)), which grows from 1.0 to 5.0 under refinement.
On the finest mesh, this gives $7.5\approx1.5\times5.0$ (Figure~\ref{fig:3d_timing}(d)).
As in the two-dimensional case, the difference in cost per iteration mainly reflects the degree of parallelism each smoother permits.\\

\noindent
When setup and solve costs are combined, CTAL has lower total wall-clock time on all four meshes.
The resulting end-to-end speedup relative to AMG increases from 3.5$\times$ on the $32\times32\times32$ mesh
to 10.7$\times$ and 12.1$\times$ on the $96\times96\times96$ and $128\times128\times128$ meshes.
This advantage is driven by the lower setup cost of the complete CTAL geometric multigrid configuration and should therefore be interpreted as a result for the tested solver configurations and hardware, rather than as an isolated computational advantage of the learned smoother.

\FloatBarrier
\subsection{A plane-strain problem}\label{ssec:elastic}
\noindent
To test the method on a vector-valued problem,
we consider two-dimensional linear elasticity under plane-strain conditions on the unit square $\Omega=\left[0,\,1\right]^2$,
with a clamped boundary $\Gamma_D=\partial\Omega$:
\begin{equation}
	\begin{cases}
		-\nabla\cdot\bm{\sigma}\left(\bm{u}\right) &= \bm{f},\quad \bm{x}\in\Omega,\\
		\bm{u} &= \bm{0},\quad \bm{x}\in\Gamma_D,
	\end{cases}
\end{equation}
where $\bm{u}=\left(u_x,\,u_y\right)$ is the displacement field and the stress and strain tensors are
\begin{equation}
	\bm{\sigma}\left(\bm{u}\right) = 2\mu\,\bm{\varepsilon}\left(\bm{u}\right)
	+ \lambda \operatorname{tr}\left(\bm{\varepsilon}\left(\bm{u}\right)\right)\bm{I},
	\qquad
	\bm{\varepsilon}\left(\bm{u}\right) = \frac{1}{2}\left(\nabla\bm{u} + \nabla\bm{u}^{\top}\right).
\end{equation}
The Lam\'e parameters are $\lambda = E\nu/\left[\left(1+\nu\right)\left(1-2\nu\right)\right]$ and $\mu = E/\left[2\left(1+\nu\right)\right]$,
with Young's modulus $E=1$ and Poisson's ratio $\nu=0.3$.
The body force $\bm{f}$ is derived symbolically from the following manufactured solution
\begin{equation}
	\begin{aligned}
		u_x^{\mathrm{exact}} &= \sin{\left(\pi x\right)}\sin{\left(\pi y\right)}
		+ \frac{1}{2}\sin{\left(3\pi x\right)}\sin{\left(2\pi y\right)},\\
		u_y^{\mathrm{exact}} &= 16\,x\left(1-x\right)y\left(1-y\right)e^{x+y},
	\end{aligned}
\end{equation}
which vanishes on $\partial\Omega$.
Unlike the single-mode manufactured solutions of the Poisson tests in Sections~\ref{ssec:2D} and \ref{ssec:3D},
$u_x^{\mathrm{exact}}$ combines two Fourier modes, $u_y^{\mathrm{exact}}$ is not trigonometric,
and the two displacement components are coupled through the elasticity operator.\\

\noindent
The problem is discretized with continuous, piecewise linear, vector-valued finite elements
on uniformly refined triangular meshes of the same type as in Section~\ref{ssec:2D},
with two displacement unknowns per node.
Eliminating the clamped degrees of freedom yields a sparse symmetric positive definite system of the form (\ref{eqFE}).
Without boundary conditions, the stiffness operator has a three-dimensional kernel spanned by the rigid-body modes,
namely two translations and one infinitesimal rotation. The rotation couples the displacement components.
These modes must be represented accurately by the coarse spaces of an effective multigrid method for elasticity \cite{vanek1996algebraic}.\\

\begin{figure}[!htbp]
	\centering
	\includegraphics[width=0.5\textwidth]
	{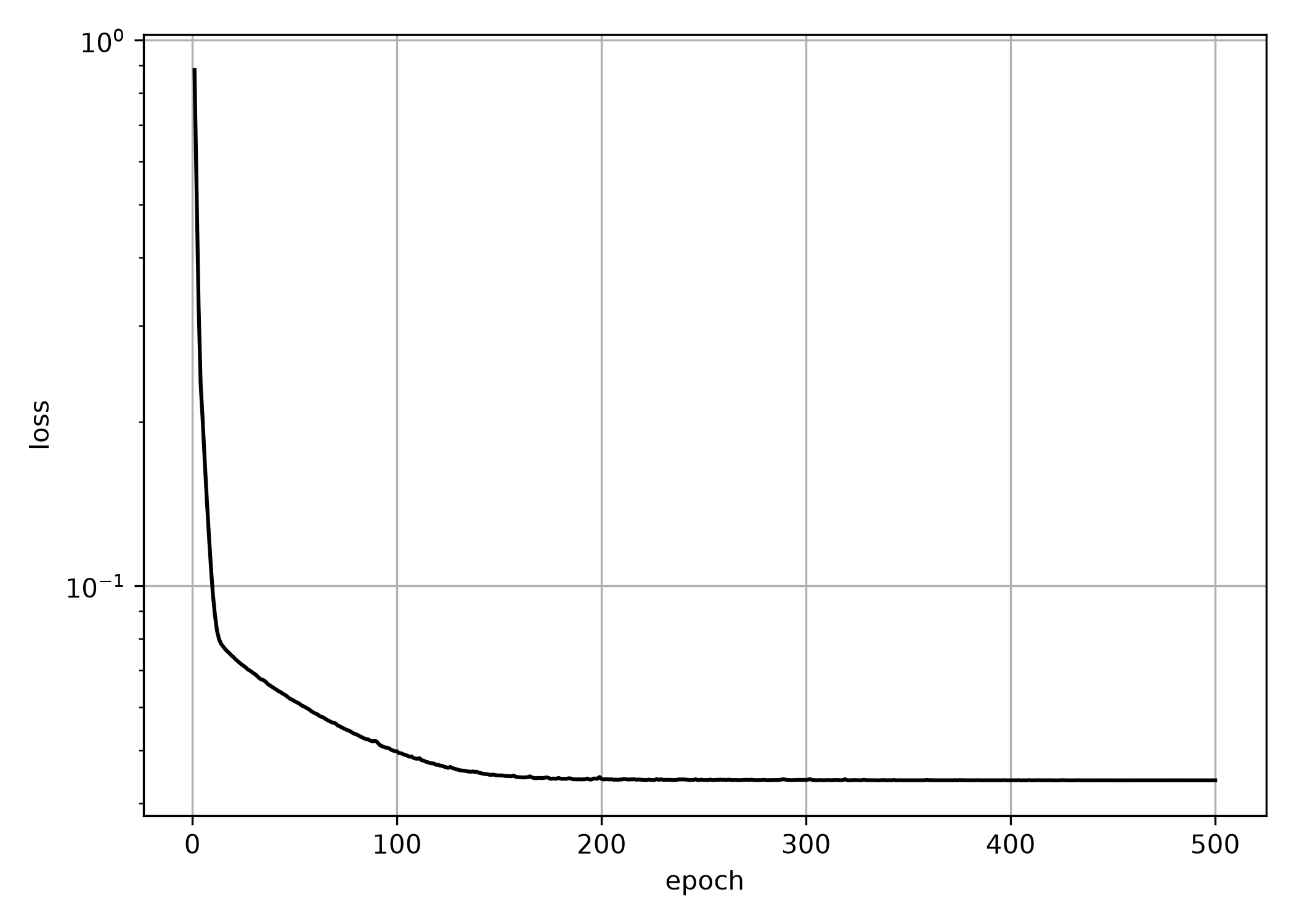}
	\caption{Training loss for the plane-strain problem.}
	\label{fig:elastic_training}
\end{figure}

\noindent
We apply the same CTAL realization to this system.
The Jacobi-scaled graph of Section~\ref{ssec:model problem} is formed directly from the vector-valued stiffness matrix:
each displacement unknown is a graph vertex,
and the edges include the couplings between the two components at the same node and at neighboring nodes.
The network receives no information about which displacement component a vertex represents;
the coupling between the components enters only through the scaled edge weights $\widehat{a}_{ij}$.
The GNN architecture described in \ref{appendix:A}, with 37 trainable parameters, is unchanged,
and we train it separately for this problem.
Training uses the same nested $6\times6\rightarrow3\times3$ grids as for the two-dimensional Poisson problem (Figure~\ref{fig:training_data}).
For elasticity, these grids have 50 fine-grid and 8 coarse-grid unknowns.
As for the Poisson problems, the number of sampled training errors equals the number of fine-grid unknowns, $n_{\bm{e}_0}=50$;
we use a mini-batch size of 5 and train for 500 epochs with one application each of pre- and post-smoothing, $\nu_1=\nu_2=1$.
All other training parameters are identical to those of the two-dimensional Poisson problem,
and the training history is shown in Figure~\ref{fig:elastic_training}.

\noindent
We apply the trained smoother with $\nu_1=\nu_2=1$
on all but the coarsest level of the multigrid V-cycle described in Section~\ref{sssec:multigrid hierarchy}, using the same trained weights throughout.
The vector prolongation is $\bm{P}=\bm{P}_{\mathrm{s}}\otimes\bm{I}_2$,
where $\bm{P}_{\mathrm{s}}$ is the bilinear interpolation operator used for the two-dimensional Poisson problem,
so that each displacement component is interpolated independently.
Restriction is defined by $\bm{R}=\bm{P}^{\top}$, and the coarse-level operators are formed by Galerkin products.
The number of levels is chosen so that the coarsest grid has $16\times16$ cells,
and we compute a dense Cholesky factorization of the coarsest system once on the GPU.\\

\noindent
Ruge-St\"uben AMG, used as the reference for the Poisson problems, targets scalar elliptic problems.
For elasticity, we therefore compare CTAL with smoothed-aggregation algebraic multigrid (SA-AMG) \cite{vanek1996algebraic},
the standard algebraic multigrid approach for this class of problems,
using the implementation in PyAMG \cite{bell2022pyamg}.
SA-AMG operates on $2\times2$ nodal blocks, uses the three rigid-body modes as near-null-space vectors,
smooths the tentative aggregation-based prolongation with one Jacobi step,
and stops coarsening once the coarsest operator has at most 500 block rows.
Unlike the Ruge-St\"uben hierarchies of Sections~\ref{ssec:2D} and \ref{ssec:3D}, the SA-AMG hierarchy can have a different number of levels from CTAL. Coarsening to the CTAL depth with PyAMG's default coarsening threshold adds levels with fewer than 50 unknowns and increases the FGMRES iteration count for SA-AMG on all four meshes. SA-AMG therefore uses its own coarsening threshold and has fewer levels than CTAL.
One forward Gauss-Seidel sweep is used for pre-smoothing and one backward sweep for post-smoothing,
so that the V-cycle defines a symmetric preconditioner.
The SA-AMG hierarchy is constructed on the CPU, and its V-cycle is executed on the GPU
following the host and device assignments described in \ref{app:implementation}.
The Gauss-Seidel sweeps are applied as sparse triangular solves using cuSPARSE,
whose analysis phase is performed once during setup and is included in the setup time.
As in Sections~\ref{ssec:2D} and \ref{ssec:3D}, CTAL and SA-AMG use different hierarchy-construction strategies,
so the comparison evaluates the complete preconditioners and does not isolate the effect of the learned smoother.\\

\noindent
These experiments use the same workstation and software stack as the experiments in Sections~\ref{ssec:2D} and \ref{ssec:3D}. \ref{app:implementation} gives the specifications.
We follow the timing protocol in \ref{app:implementation} and report median times over 11 runs.

\subsubsection{Convergence behavior and flexible-Arnoldi diagnostic}\label{sssec:elastic conv}
\begin{figure}[!htbp]
	\centering

	\begin{minipage}[t]{0.48\linewidth}
		\centering
		\includegraphics[width=\linewidth]{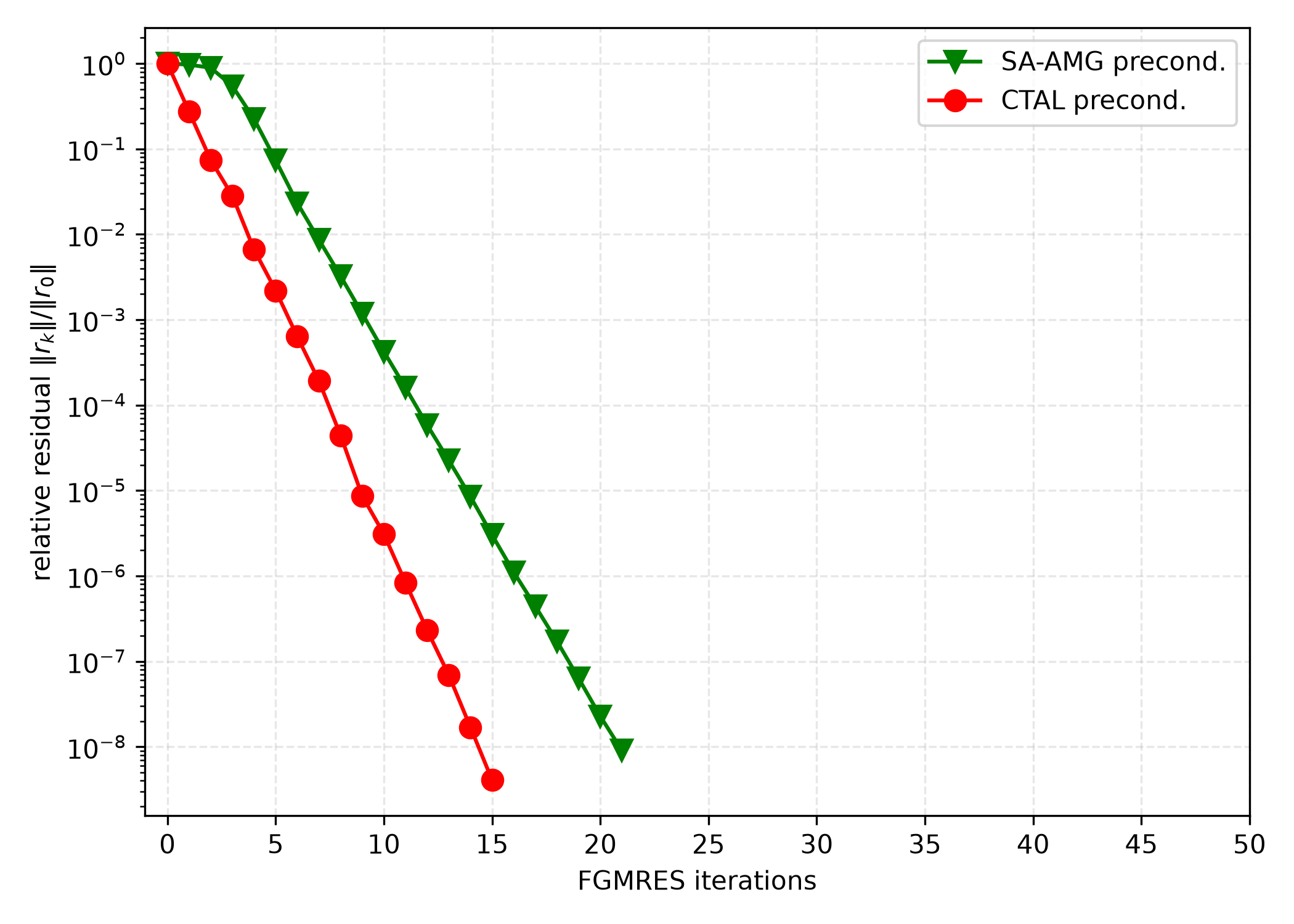}\par
		(a)
	\end{minipage}\hfill
	\begin{minipage}[t]{0.48\linewidth}
		\centering
		\includegraphics[width=\linewidth]{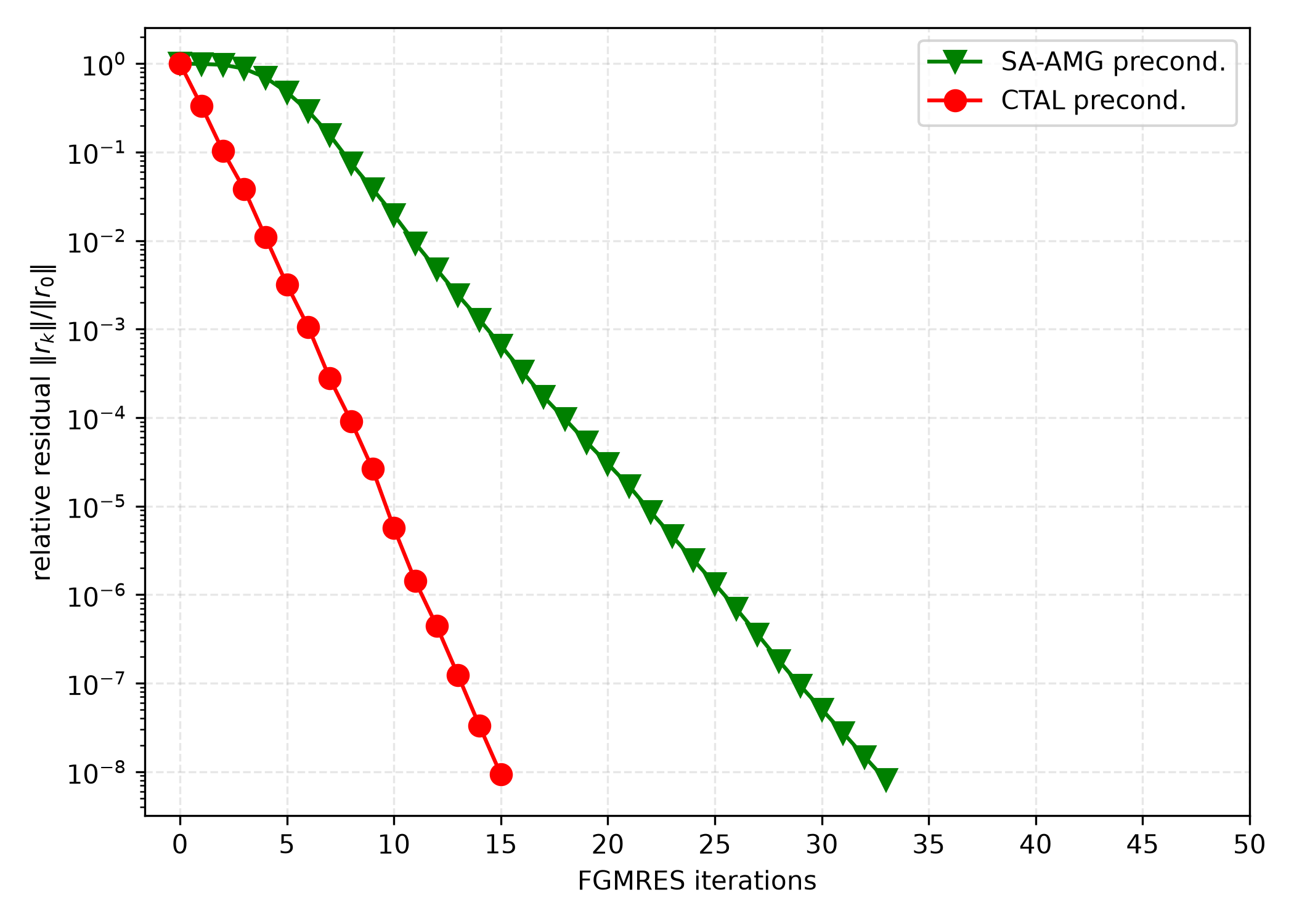}\par
		(b)
	\end{minipage}\par\medskip
	\begin{minipage}[t]{0.48\linewidth}
		\centering
		\includegraphics[width=\linewidth]{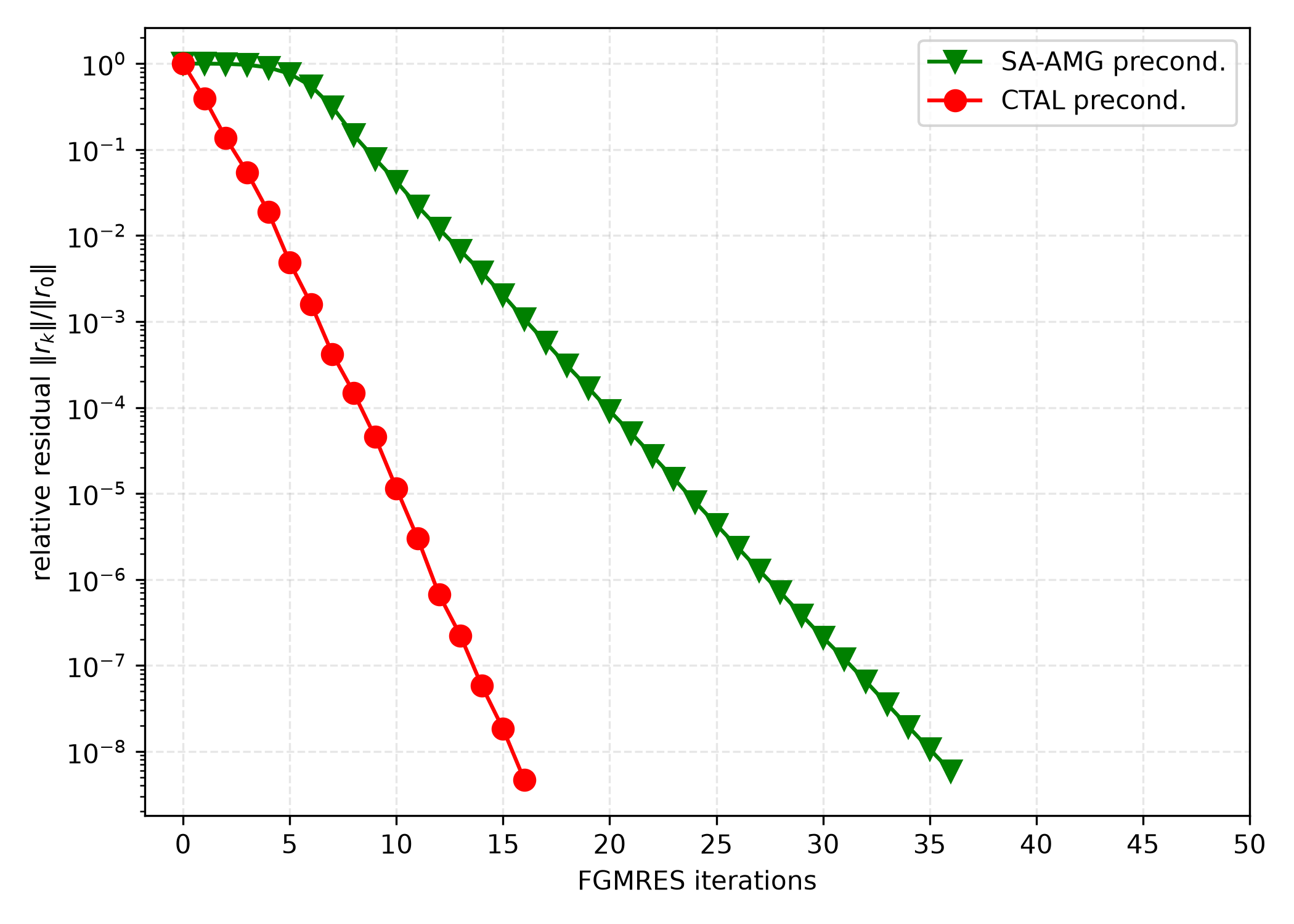}\par
		(c)
	\end{minipage}\hfill
	\begin{minipage}[t]{0.48\linewidth}
		\centering
		\includegraphics[width=\linewidth]{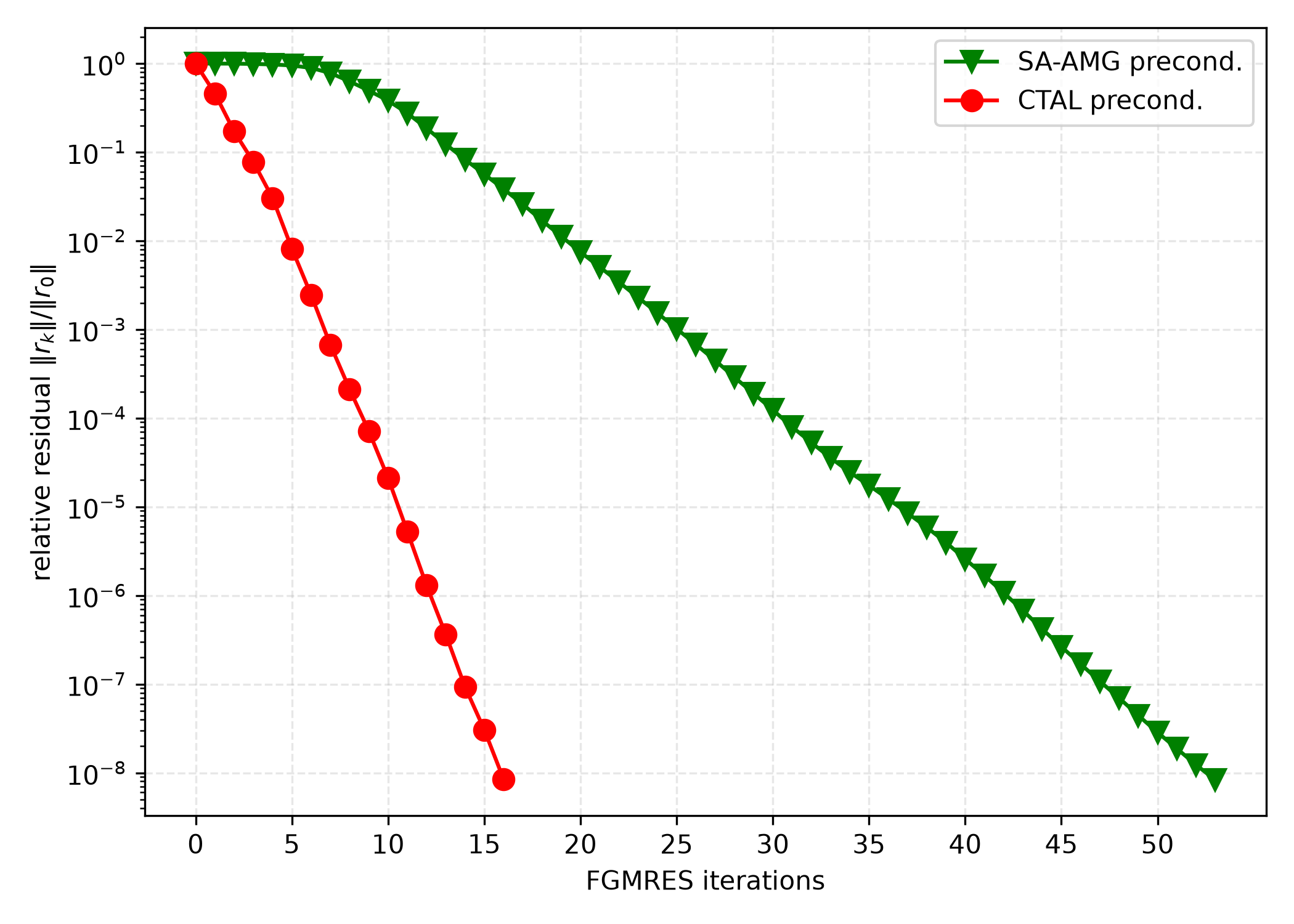}\par
		(d)
	\end{minipage}
	\caption{FGMRES relative residual histories for the plane-strain problem on successively finer meshes:
		(a) mesh $128\times128$,
		$n_{\mathrm{levels}} = 4$;
		(b) mesh $256\times256$,
		$n_{\mathrm{levels}} = 5$;
		(c) mesh $512\times512$,
		$n_{\mathrm{levels}} = 6$;
		(d) mesh $1024\times1024$,
		$n_{\mathrm{levels}} = 7$.
		SA-AMG uses one forward Gauss-Seidel sweep for pre-smoothing and one backward sweep for post-smoothing.}
	\label{fig:elastic_conv}
\end{figure}

\noindent
Figure~\ref{fig:elastic_conv} shows the FGMRES residual histories under mesh refinement from $128\times128$ to $1024\times1024$ cells.
FGMRES with CTAL preconditioning converges to the prescribed tolerance of $10^{-8}$ in 15, 15, 16, and 16 iterations,
while the multigrid hierarchy deepens from $n_\mathrm{levels}=4$ to $n_\mathrm{levels}=7$
and the system grows from 0.032 to 2.09 million unknowns.
The finest system thus exceeds the 50-unknown training problem in size by more than four orders of magnitude.
The CTAL iteration count is therefore essentially independent of the mesh size over the tested refinement sequence.
The tested SA-AMG configuration requires 21, 33, 36, and 53 iterations on the same meshes, so its iteration count grows with refinement.
Both multigrid preconditioners require more iterations here than for the scalar Poisson problem in Section~\ref{ssec:2D}.

\begin{figure}[!htbp]
	\centering
	\includegraphics[width=1.0\textwidth]
	{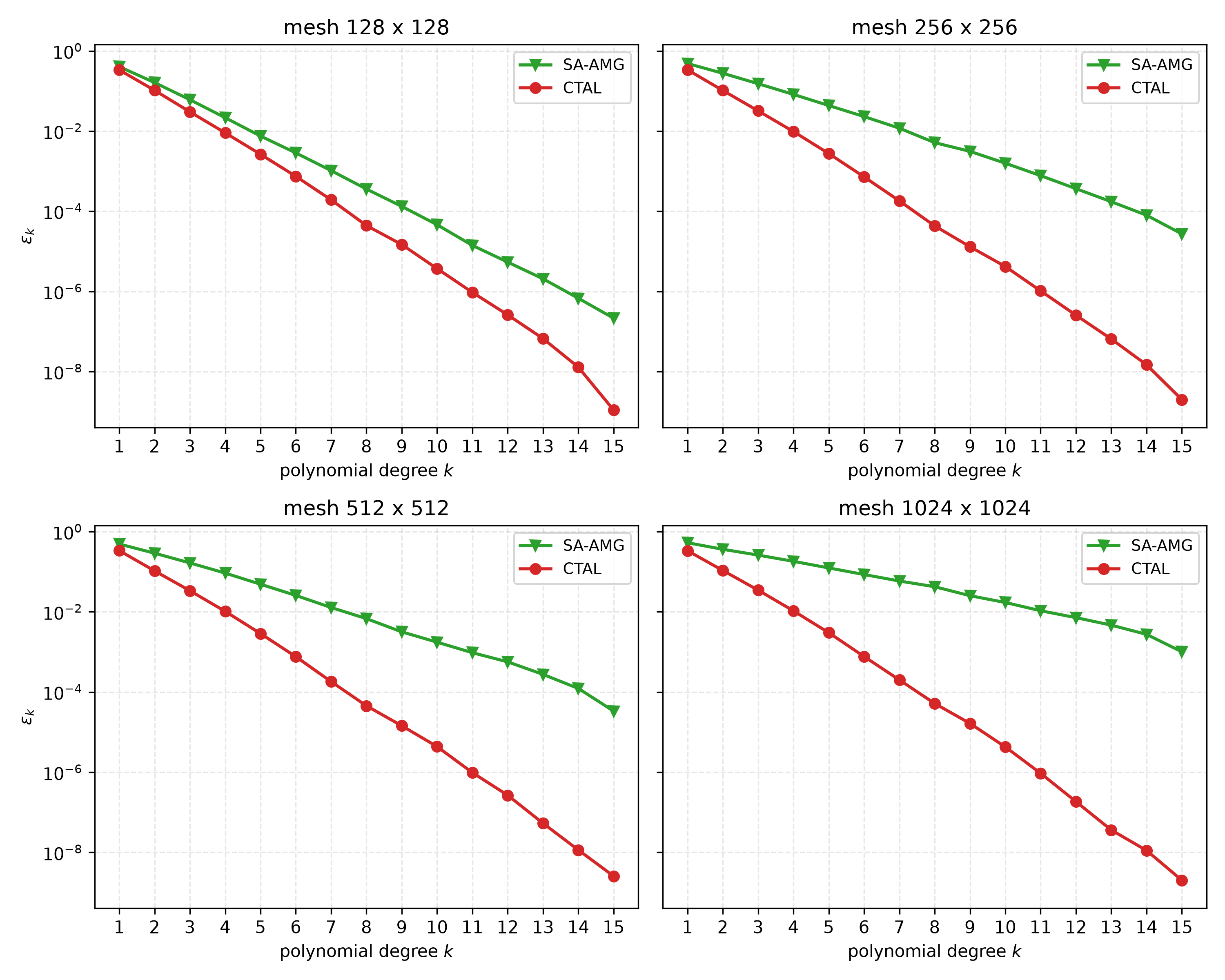}
	\caption{Flexible-Arnoldi Hessenberg-spectrum diagnostic $\epsilon_k$ for the plane-strain problem under mesh refinement,
		computed from the eigenvalues of the Hessenberg matrix $\bm{H}_{m=16}$ generated by FGMRES.
		SA-AMG uses one forward Gauss-Seidel sweep for pre-smoothing and one backward sweep for post-smoothing.
		The diagnostic is not a spectral characterization of a fixed CTAL-preconditioned operator.}
	\label{fig:elastic_Ritz}
\end{figure}

\noindent
Figure~\ref{fig:elastic_Ritz} shows the flexible-Arnoldi Hessenberg-spectrum diagnostic defined in Equation~(\ref{eq:eps_k}),
computed from the eigenvalues of the Hessenberg matrix $\bm{H}_{m}$ generated after $m=16$ FGMRES steps
(the CTAL iteration count on the two finer meshes),
with the same initial residual for both preconditioners.
CTAL produces smaller values of $\epsilon_k$ than SA-AMG at every plotted degree on all four meshes.
The CTAL curves are nearly unchanged under refinement, with $\epsilon_{15}$ between $1\times10^{-9}$ and $3\times10^{-9}$,
whereas the SA-AMG curves flatten, with $\epsilon_{15}$ increasing from $2.1\times10^{-7}$ on the $128\times128$ mesh
to $1.0\times10^{-3}$ on the $1024\times1024$ mesh.
These observations are consistent with the essentially mesh-independent CTAL iteration counts
and the growing SA-AMG iteration counts in Figure~\ref{fig:elastic_conv}.
As in the Poisson studies, $\epsilon_k$ is a finite-iteration diagnostic of the generated flexible Arnoldi relation;
it is neither a polynomial approximation measure for a fixed preconditioned operator nor a convergence bound for FGMRES.

\begin{figure}[!htbp]
	\centering
	\includegraphics[width=.7\textwidth]
	{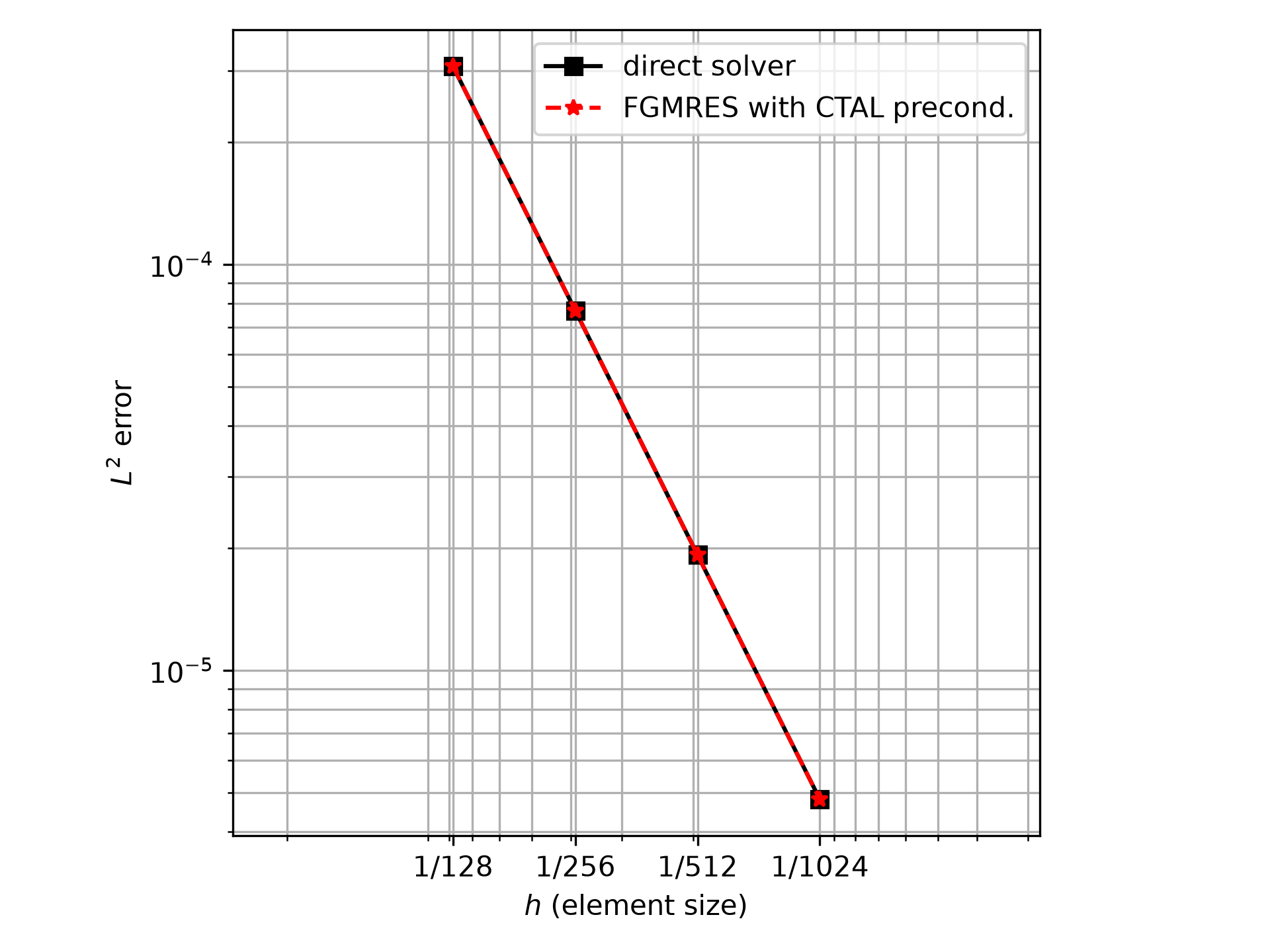}
	\caption{$L^2$-error under $h-$refinement for the plane-strain problem
		using FGMRES with CTAL preconditioning and the direct solver.}
	\label{fig:elastic_fem_conv}
\end{figure}

\noindent
Figure~\ref{fig:elastic_fem_conv} compares the errors of the iterative and direct solutions.
The $L^2$-errors of the  CTAL-preconditioned FGMRES solutions and of the direct solutions, measured against the exact solution,
agree to at least five significant digits on every mesh
and decrease from $3.07\times10^{-4}$ on the $128\times128$ mesh to $4.81\times10^{-6}$ on the $1024\times1024$ mesh,
at the expected second-order rate.
Figure~\ref{fig:elastic_fem_conv} thus verifies solver accuracy without measuring preconditioner effectiveness.

\subsubsection{Computational efficiency}\label{sssec:elastic timing}
\begin{figure}[!htbp]
	\centering
	\includegraphics[width=\textwidth]{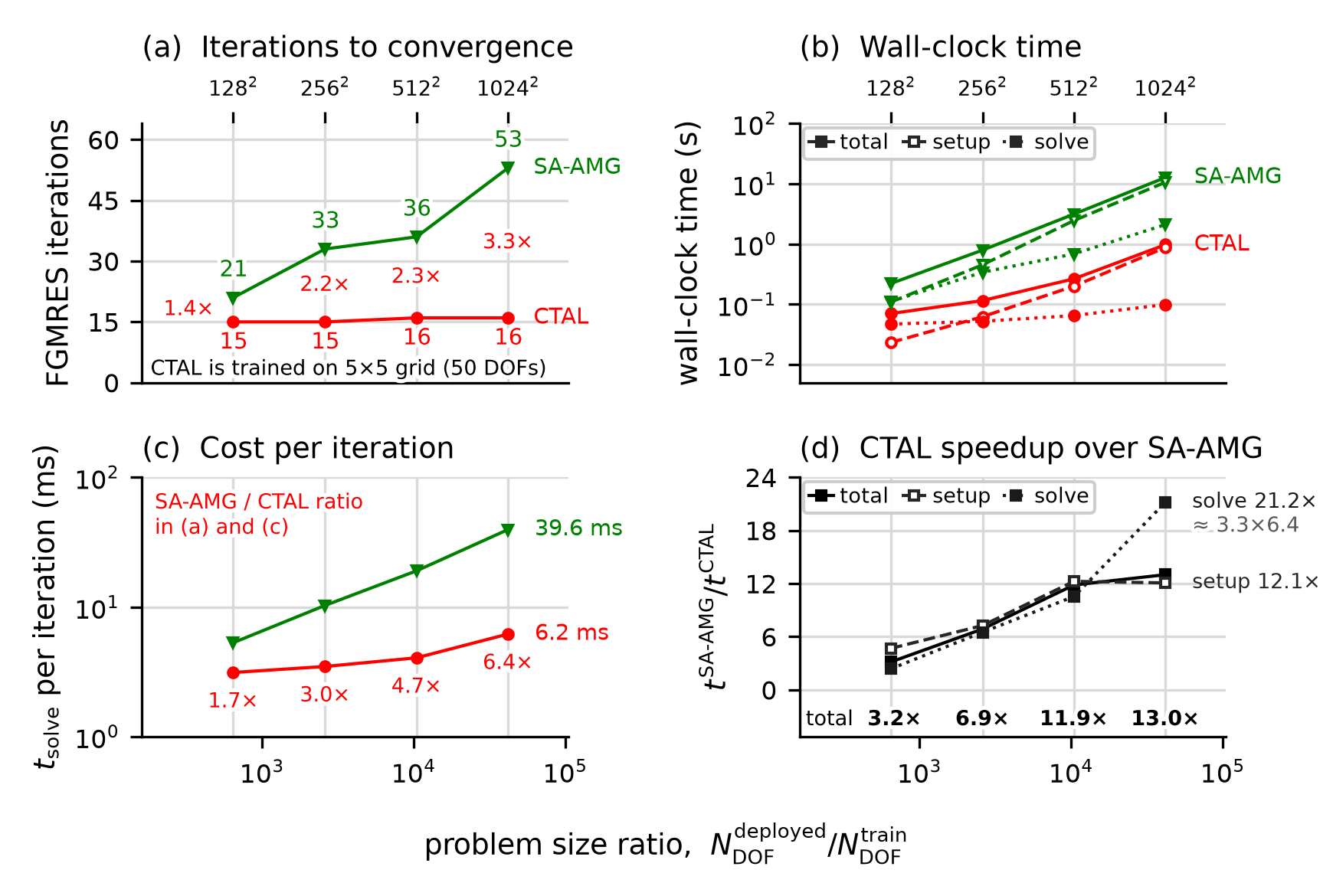}
	\caption{FGMRES iteration counts (a), setup, solve, and total wall-clock times (b),
		solve time per FGMRES iteration (c),
		and ratios of the SA-AMG times to the CTAL times speedup $t^{\mathrm{SA\text{-}AMG}}/t^{\mathrm{CTAL}}$ in setup, solve, and total time (d) for the plane-strain problem under mesh refinement
		(0.032 to 2.09 million unknowns), with FGMRES preconditioned by CTAL geometric multigrid or SA-AMG
		(one forward Gauss-Seidel sweep for pre-smoothing and one backward sweep for post-smoothing).
		On the four meshes, the CTAL hierarchy has 4 to 7 levels and the SA-AMG hierarchy has 3, 4, 4, and 5 levels.
		The horizontal axis shows the number of unknowns normalized by that of the 50-unknown training problem stated in (a).
		All panels show only the deployed meshes.
		The top axis indicates the mesh resolution.
		CTAL is red and SA-AMG green; curves in (a) and (b) are labeled at their right ends.
		In (b) and (d), setup is dashed and solve dotted.
		Times are medians over 11 runs.
		The total time (solid line) is the median of the sums of setup and solve times for individual runs,
		and the bold labels in (d) give the end-to-end speedup $t_{\mathrm{total}}^{\mathrm{SA\text{-}AMG}} / t_{\mathrm{total}}^{\mathrm{CTAL}}$.
		In (c), the solve time, including the Krylov update, is divided by the number of FGMRES iterations.}
	\label{fig:elastic_timing}
\end{figure}

\noindent
Figure~\ref{fig:elastic_timing} compares the setup and solve costs of the CTAL multigrid configuration with those of SA-AMG for the plane-strain problem.
{Panel~(c) gives the solve time per FGMRES iteration, and panel~(d) shows the ratio of each SA-AMG time to the corresponding CTAL time.
As for the Poisson problems, both methods store Krylov basis vectors contiguously.
CTAL setup takes less time than SA-AMG setup on all four meshes.
The ratio of SA-AMG to CTAL setup time is approximately 4.7$\times$ on the $128\times128$ mesh and 12.1$\times$ on the $1024\times1024$ mesh, with a maximum of 12.3$\times$ on the $512\times512$ mesh} (Figure~\ref{fig:elastic_timing}(d)).
The ratio grows from the coarsest to the finest mesh because, for a 65-fold increase in the number of unknowns, the SA-AMG setup time grows about 98-fold and the CTAL setup time only about 38-fold (Figure~\ref{fig:elastic_timing}(b)).\\

\noindent
Solve time excludes setup.
CTAL has a lower solve time than SA-AMG on all four meshes, by factors of 2.4 to 21.2 (Figure~\ref{fig:elastic_timing}(d)).
Over the four meshes, the CTAL solve time grows from 0.047 to 0.099~s and the SA-AMG solve time from 0.111 to 2.096~s (Figure~\ref{fig:elastic_timing}(b)).
Both the iteration count and the average cost per FGMRES iteration contribute to this ratio.
CTAL requires 15 or 16 iterations, compared with 21 to 53 for SA-AMG (Figure~\ref{fig:elastic_timing}(a)),
and an iteration costs 3.1 to 6.2~ms for CTAL, against 5.3 to 39.6~ms for SA-AMG (Figure~\ref{fig:elastic_timing}(c)),
so the ratio of SA-AMG to CTAL time per iteration (red labels in Figure~\ref{fig:elastic_timing}(c)) ranges from 1.7$\times$ to 6.4$\times$ from the coarsest to the finest mesh.
Both factors of the solve-time ratio therefore grow under refinement: the ratio of iteration counts (gray labels in Figure~\ref{fig:elastic_timing}(a)) increases from 1.4 to 3.3, whereas for the Poisson problems it stays between 1.3 and 1.5.
On the finest mesh, the solve-time speedup of 21.2 is approximately $3.3\times6.4$ (Figure~\ref{fig:elastic_timing}(d)):
the cost per iteration remains the larger factor, but the reduction in iterations contributes substantially.
As for the Poisson problems, this difference in cost per iteration mainly reflects the smoothers.
The iteration counts also contribute because the cost of Arnoldi orthogonalization grows with the number of preceding iterations.
When setup and solve times are combined, CTAL has a lower total wall-clock time on all four meshes,
with end-to-end speedups of 3.2$\times$ to 13.0$\times$ relative to SA-AMG.

\section{Conclusions}\label{sec:conclusions}
\noindent
We introduce Convergence-Theory-Aligned Learning (CTAL) as a design principle for solver-augmented learning:
convergence analysis identifies a convergence-relevant training quantity and the algorithmic context
in which a learned component should be evaluated.
In the multigrid realization developed here,
a nonlinear GNN smoother is trained through a complete two-grid cycle rather than as an isolated relaxation map.
Coarse-grid correction therefore enters the training pathway explicitly,
and the learning objective measures the resulting one-cycle energy contraction
over a prescribed distribution of high-pass-filtered random errors.
Because the learned smoother is nonlinear, this stochastic contraction measure
is neither the induced $\bm{A}$-norm nor the spectral radius of a fixed linear error-propagation operator.\\

\noindent
CTAL training requires neither PDE solution data nor target corrections precomputed by a classical smoother.
The smoother is trained on a small two-grid problem.
The trained smoother is then embedded without retraining in deeper multilevel preconditioners.
For the two- and three-dimensional Poisson problems considered here,
the resulting FGMRES iteration counts remain essentially independent of mesh refinement over the tested sequences.
For the two-dimensional plane-strain problem, FGMRES likewise requires only 15 or 16 iterations with a separately trained network of the same architecture for systems ranging from 0.032 to 2.09 million unknowns.
This behavior is consistent with the learned smoother continuing
to reduce the error components not effectively represented on the coarse grid,
thereby preserving its complementary role to coarse-grid correction as the mesh is refined and the multigrid hierarchy is deepened.\\

\noindent
For the two-dimensional Poisson problem, this transfer extends from a 25-unknown training problem to systems nearly five orders of magnitude larger,
and the same trained network remains effective under the tested changes in forcing function, boundary conditions, and domain geometry.
The training-size study further shows that larger training problems reduce the empirical one-cycle contraction and Krylov iteration count, while the weak dependence of iteration count on deployment mesh size is already observed for small training problems.\\

\noindent
The comparison of training objectives provides additional evidence for the role of convergence-aligned training.
With the network architecture and training procedure otherwise fixed,
CTAL produces smaller empirical one-cycle contractions and fewer FGMRES iterations than the same architecture trained to imitate weighted-Jacobi or Gauss-Seidel corrections. This experiment demonstrates an advantage over the tested imitation objectives,
but it does not by itself identify the source of that advantage:
the objectives differ both in the quantity being optimized and in whether coarse-grid correction is included in the training pathway. Accordingly, the results support the proposed cycle-level training strategy without attributing the improvement to either distinction in isolation.\\

\noindent
The timing results distinguish convergence efficiency from computational cost.
CTAL requires fewer Krylov iterations than the tested Ruge-St\"uben AMG configuration for the Poisson problems and fewer than the tested smoothed-aggregation AMG configuration for the plane-strain problem,
and CTAL also has a shorter solve time on every tested mesh when the trained network is evaluated in its algebraically equivalent fused form.
The lower total wall-clock time of the tested CTAL configuration mainly reflects the lower cost of constructing its prescribed geometric hierarchy.
Its shorter solve time reflects both the lower iteration counts and a smoother that, unlike the Gauss-Seidel sweeps of the AMG configurations, updates all unknowns simultaneously.
For the Poisson problems on the finer meshes, most of this speedup comes from the lower cost per iteration; for the plane-strain problem, the lower iteration count contributes substantially as well.
Since the two methods employ different hierarchy-construction procedures,
these timings compare complete solver configurations and should not be interpreted as an isolated computational speedup attributable to learning.
In the fused form described in \ref{app:implementation}, evaluating the trained network requires pointwise operations and a single sparse matrix-vector product. Each smoothing sweep therefore incurs an additional cost of about one sparse matrix-vector product.\\

\noindent
The present study deliberately focuses on constant-coefficient Poisson and plane-strain elasticity problems on structured meshes,
for which the multigrid convergence mechanism and the complementary roles of smoothing and coarse-grid correction are well understood.
This controlled setting allows the effect of convergence-aligned training,
and its transfer across mesh scales and hierarchy depths, to be examined without introducing additional effects associated with coefficient heterogeneity, anisotropy, mesh irregularity, or alternative coarsening strategies.
The results therefore establish the proposed mechanism in this setting rather than universal robustness of the learned smoother.
Extension to variable coefficients, anisotropic operators, three-dimensional and nearly incompressible elasticity, and general unstructured discretizations,
together with analytical conditions relating the stochastic two-grid training objective to convergence of the resulting nonlinear multilevel preconditioner, are important directions for further work.\\

\noindent
More broadly, CTAL provides a framework for formulating learning problems within numerical algorithms.
Its extension to another numerical method requires identifying the convergence mechanism governing the role of the component to be learned, constructing an objective that measures that role in the appropriate algorithmic context,
and validating the resulting component within the complete numerical iteration.
For example, if a learned operator $\bm{\mathcal{M}}_\theta$
provides a correction from the current residual $\bm{r}$ in a stationary iteration,
it may be trained by minimizing an appropriate measure of the residual after the update, $\bm{r} - \bm{A}\bm{\mathcal{M}}_\theta\left(\bm{r}\right)$,
instead of fitting prescribed corrections.
In this setting, as in the multigrid formulation developed here,
the training objective is derived directly from the error-propagation mechanism of the underlying iterative method.
The results presented here demonstrate this principle for nonlinear learned multigrid smoothing
and show that convergence analysis can provide not only a tool for analyzing a learned numerical method after training,
but also a systematic basis for defining the learning problem itself.

\section*{Acknowledgements}
\noindent
Research reported in this publication was supported by the
\textbf{National Institute of Biomedical Imaging and Bioengineering (NIBIB) of the National Institutes of Health}
under Award Number \textbf{R01EB032820}.
The content is solely the responsibility of the authors
and does not necessarily represent the official views of the National Institutes of Health.

\section*{Code availability}
\noindent
The source code supporting the findings of this study will be made publicly available in a GitHub repository upon publication of the article.

\appendix

\section{Multigrid preconditioners with GNN-based smoothers}\label{appendix:A}
\subsection{Graph-based parameterization of the learned smoother}\label{appendix:dd smoother}
\noindent
In classical multigrid,
a smoother applies a local operator $\bm{M}_s^{-1}$ to the residual
to damp high-frequency error components.
Consistent with this interpretation,
we parameterize the smoother as a graph-based operator
that maps the normalized residual to a correction through localized message passing on the finite-element graph.
The objective is not to approximate $\bm{A}^{-1}$,
but to learn a local relaxation operator that minimizes the convergence-theoretic objective introduced in Section~\ref{sec:methodology}.\\

\noindent
Given the current solution $\mathbf{u}$, the residual is $\bm{r} = \bm{f} - \bm{Au}$.
After applying the Jacobi scaling presented in Section \ref{ssec:model problem},
we define the normalized residual
\begin{equation}
	\widehat{\bm{r}} = \bm{D}^{-1/2} \bm{r},
\end{equation}
which serves as the input to the GNN-based smoother.
The GNN outputs a correction $\delta \mathbf{u}$ of the form
\begin{equation}
	\delta \bm{u} = \bm{D}^{-1/2} \,\mathcal{N}_{\bm{\theta}}(\mathcal{G}, \widehat{\mathbf{r}}),
\end{equation}
where $\mathcal{N}_{\bm{\theta}}$ denotes a message-passing neural network parameterized by $\bm{\theta}$.
The solution update is then given by
\begin{equation}
	\mathbf{u}_{s+1} = \mathbf{u}_s + \delta \mathbf{u}.
\end{equation}
This formulation mirrors the structure of a classical relaxation step while replacing the analytically prescribed smoothing operator with a learned local operator. Because the operator acts only on local graph neighborhoods using shared parameters, the same smoother can be applied to meshes of arbitrary size while maintaining linear computational complexity with respect to the number of degrees of freedom.\\

\noindent
The particular graph neural network used to parameterize $\mathcal{N}_{\bm{\theta}}$ is described in the following section.

\subsection{Network architecture}\label{appendix:GNN architecture}
\noindent
The graph operator $\mathcal{N}_{\bm{\theta}}$ introduced in \ref{appendix:dd smoother},
is parameterized as a compact message-passing graph neural network consisting of an encoder,
a message-passing processor, and a decoder.

\paragraph{Encoder:}
Given node features $\hat{f}_i \in \mathbb{R}$ and edge features $\hat{a}_{ij} \in \mathbb{R}$,
we first embed them into latent spaces using two multi-layer perceptrons (MLPs):
$\phi_v$ for node encoder and $\phi_e$ for edge encoder.
Specifically,
\begin{equation}
	\bm{h}_i^{(0)} = \phi_v(\hat{f}_i) \in \mathbb{R}^{d_h},
	\qquad
	\bm{e}_{ij} = \phi_e(\hat{a}_{ij}) \in \mathbb{R}^{d_e}.
\end{equation}
Both encoders are implemented as two-layer MLPs with ReLU activations between the layers.
The hidden dimension of the intermediate layer is chosen to be the same as the output latent dimension in each encoder.

\paragraph{Processor:}
We apply a message-passing smoother layer repeatedly for $L$ iterations with shared parameters,
mimicking a stationary iterative scheme.
At iteration $k$, the node features are updated as
\begin{equation}\label{eqProcessor}
	\bm{h}_i^{(k+1)}
	=
	\bm{h}_i^{(k)}
	+
	\frac{1}{\lvert \mathcal{N}(i) \rvert}
	\sum_{j \in \mathcal{N}(i)}
	\psi\!\left(\bm{h}_i^{(k)},\,\bm{h}_j^{(k)},\,\bm{e}_{ij}\,\right).
\end{equation}
The message function $\psi$ is implemented as a linear map applied to the concatenation of
target node features, source node features, and edge features:
\begin{equation}
	\psi(\bm{h}_i,\,\bm{h}_j,\,\bm{e}_{ij})
	= \bm{W} \left[\bm{h}_i \,\|\, \bm{h}_j \,\|\, \bm{e}_{ij}\right] + \bm{b},
\end{equation}
with learnable parameters $\bm{W}$ and $\bm{b}$.

\paragraph{Decoder (node-wise readout):}
After $L$ smoothing steps,
we map the final hidden state at each node to a scalar output
\begin{equation}
	u_i=\psi_{\mathrm{out}}\left(\bm{h}_i^{(L)}\right),
\end{equation}
where $\psi_{\mathrm{out}}$ is a linear map from $\mathbb{R}^{d_h}$ to $\mathbb{R}$.

\paragraph{Remark:}
The network combines nonlinear feature extraction in the encoder with a linear message-passing processor and linear decoder. Throughout this work, the architecture is intentionally kept compact ($L=1,\,d_h=2,\,d_e=2$)
and is used without modification in all two- and three-dimensional experiments.\\

\begin{figure}[!htbp]
	\centering
		{\includegraphics[width=0.45\textwidth]
		{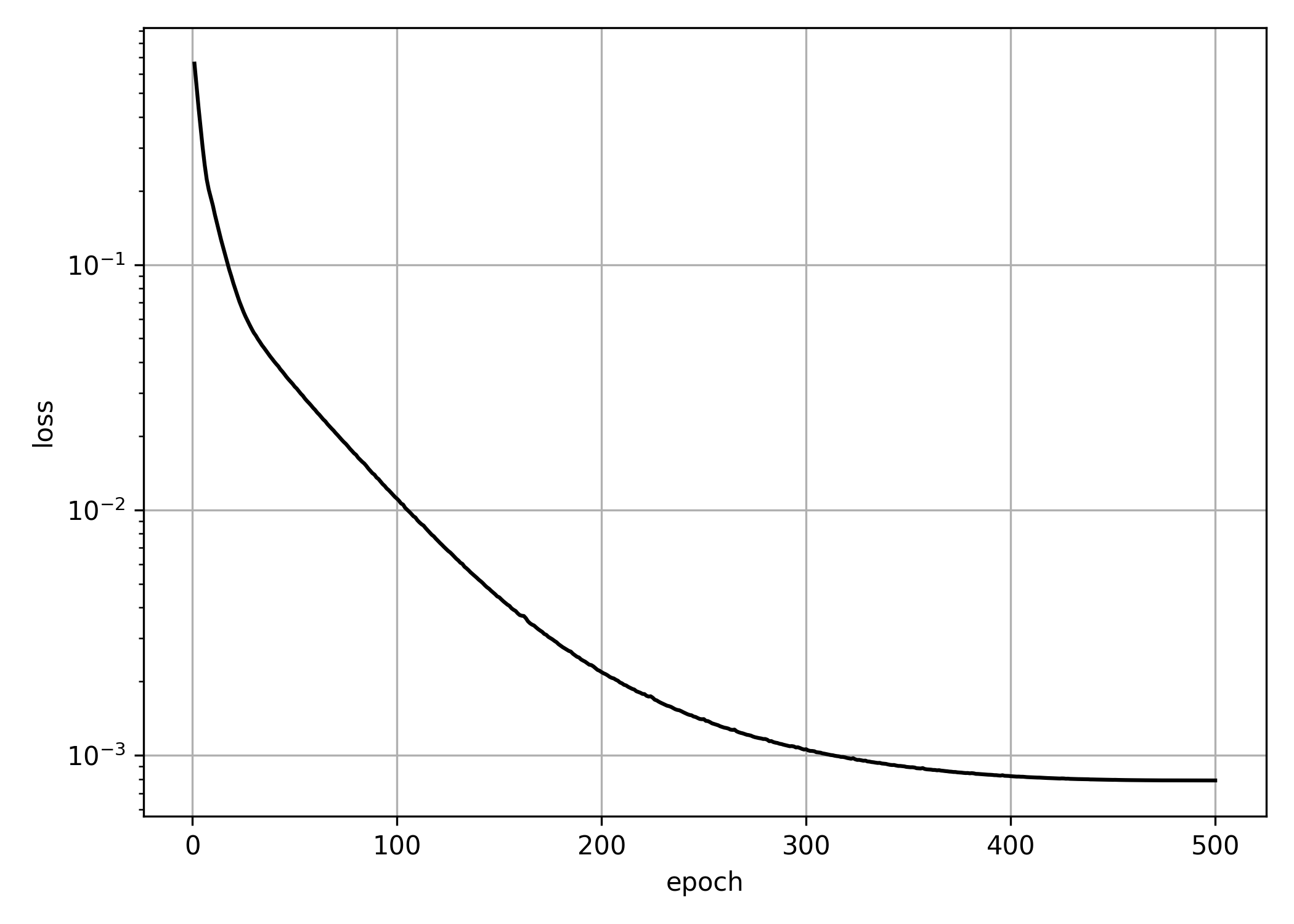}}
		{\includegraphics[width=0.45\textwidth]
		{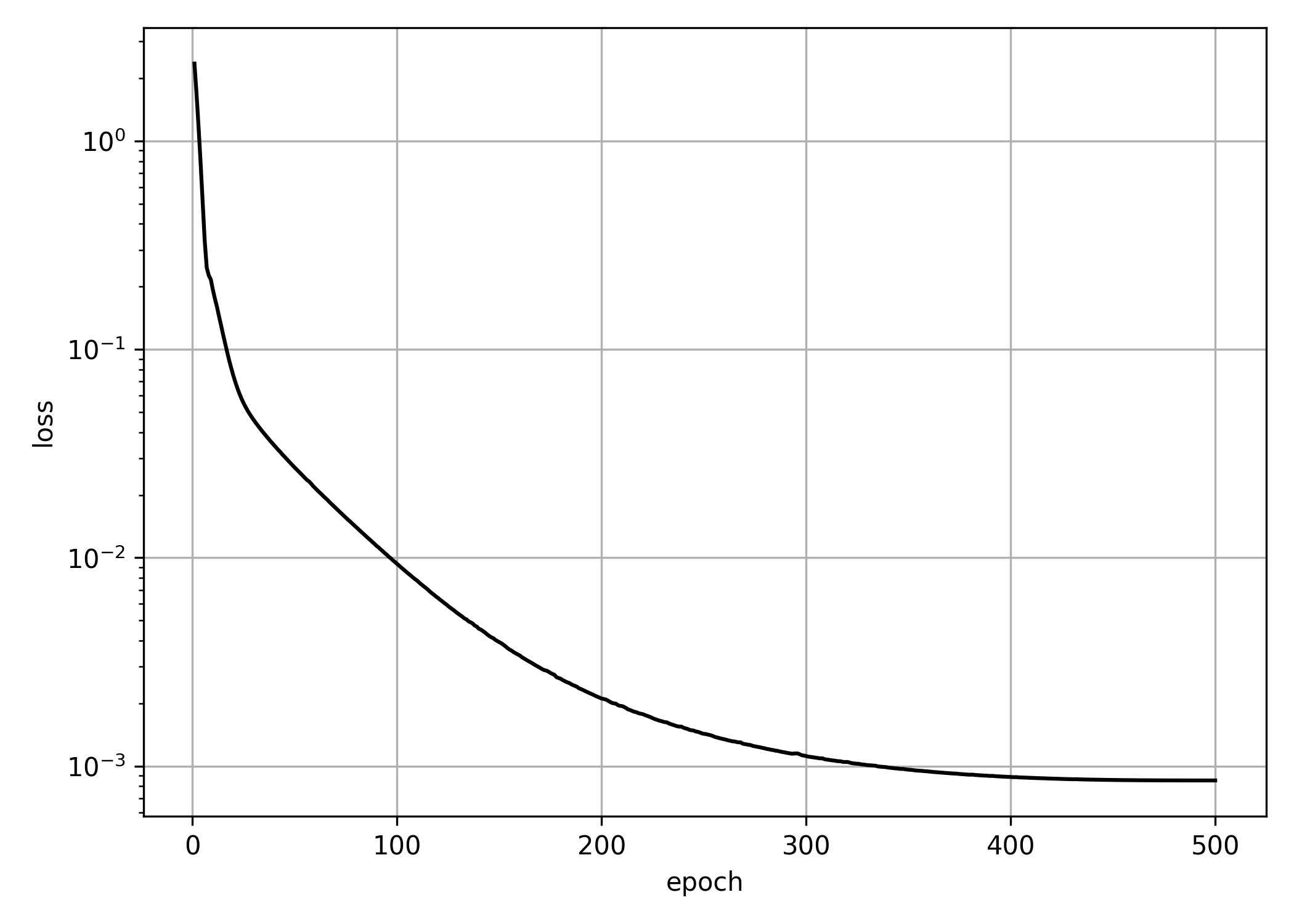}}
	\caption{Training loss curves for the two-dimensional problem (left) and the three-dimensional problem (right).}
	\label{fig:training_loss}
\end{figure}

\noindent
The GNN smoother $\bm{S}_{\bm{\theta}}$ is trained on
the small nested-grid hierarchy presented in Section \ref{sssec:training problem}
and then applied to all finer resolutions during inference with the same trained model.
For the two-dimensional problem,
with $n_{\bm{e}_0} = 25$ sampled initial errors,
minibatch size $n_{\mathrm{each\ batch}}=5$,
and $\nu_1 = \nu_2 = 1$ pre- and post-smoothing steps,
the training history is shown in Figure~\ref{fig:training_loss}.

\section{Krylov preconditioning with the learned smoother}\label{appendix:B}
\noindent
The learned smoother described in Section~\ref{ssec:ctal realization}
is trained only once on the small two-grid hierarchy and subsequently deployed,
without retraining, as the smoothing component of a multigrid preconditioner
for the much larger linear systems arising from the finite-element discretizations considered in this work.
Let $\bm{M}^{-1}_{\mathrm{CTAL}}$ denote the resulting multigrid preconditioner.
The preconditioned linear system is
\begin{equation}
	\bm{A}\bm{M}_{\mathrm{CTAL}}^{-1}\,\bm{y} = \bm{f},
\end{equation}
with the solution recovered as
\begin{equation}
	\bm{x} = \bm{M}^{-1}_{\mathrm{CTAL}}\bm{y}.
\end{equation}

\noindent
Because the learned smoother contains nonlinear mappings, the resulting V-cycle is a nonlinear preconditioning action.
We therefore use FGMRES  \cite{saad1993flexible} and store each preconditioned direction explicitly.
For CTAL there is no single fixed matrix $\bm{AM}^{-1}$ whose spectrum governs the flexible iteration.
Only the smoother is learned; the hierarchy, transfer operators, coarse-grid correction, and outer residual criterion remain classical.
The outer solver is terminated using the relative residual of the original linear system.

\begin{algorithm}[H]
	\caption{FGMRES with the \emph{right} preconditioner $\bm{M}_{\mathrm{CTAL}}^{-1}$}
	\begin{algorithmic}[1]
		\State choose $\bm{u}_0$ and compute $\bm{r}_0 = \bm{f} - \bm{Au}_0$ and $\bm{v}_1 = \bm{r}_0 / \beta$, where $\beta = \|\bm{r}_0\|$.
		\For {$j = 1, 2, \dots, k$}
		\State $\bm{z}_j = \bm{M}_{\mathrm{CTAL}}^{-1}\left(\bm{v}_j\right)$ \Comment{preconditioner operator $\bm{M}_{\mathrm{CTAL}}^{-1}$}
		\State $\bm{w} = \bm{Az}_j$
		\For {$i = 1, 2, \dots, j$}
		\State $h_{i,j} = \bm{w}^{\top}\bm{v}_i$
		\State $\bm{w} \leftarrow \bm{w} - h_{i,j} \bm{v}_i$
		\EndFor
		\State $h_{j+1,j} = \|\bm{w}\|$
		\State $\bm{v}_{j+1} = \bm{w} / h_{j+1,j}$
		\EndFor
		\State compute:
		$\bm{u}_k = \bm{u}_0 + \bm{Z}_k\bm{y}_k,\,\bm{y}_k=\arg\min_{\bm{y}}\|\beta\bm{e}_1 - \tilde{\bm{H}_k}\bm{y}\|$
	\end{algorithmic}
	\label{alg:FGMRES}
\end{algorithm}

\section{Implementation details}\label{app:implementation}
\noindent
Both AMG and CTAL preconditioners are constructed and timed under an identical division of labor between the host (CPU) and device (GPU),
so that the reported setup and solve costs measure the same stages of work for CTAL with the learned smoother and for AMG.
In both cases, the multigrid hierarchy is constructed on the host:
for AMG this includes the Ruge-Stüben coarsening and the assembly of the interpolation, restriction, and Galerkin coarse-grid operators;
for CTAL it consists of the geometric coarsening and the corresponding inter-grid transfer operators.
The resulting hierarchy of operators is then transferred to the device, and the coarsest-level factorization is performed on the device,
so that no part of the coarsest solver is charged to the host for either method.
Setup time is measured from the start of hierarchy construction through completion of the device-side factorization.
The entire Krylov process then runs on the device, including the allocation of the Krylov basis: matrix–vector products, the preconditioner application performed once per iteration,
and the Arnoldi orthogonalization and Givens least-squares update are all executed on the GPU.
Each preconditioner application consists of a complete multigrid cycle, and all of its constituent work is timed: the pre- and post-smoothing sweeps at every level, in which the network supplies the smoother;
the residual computations and the restriction and prolongation matrix–vector products;
and the coarsest-level solve against the cached device-side factorization.
No vector, operator, or hierarchy data is transferred back to the host during the iteration.\\

\noindent
Setup is performed once per linear system, not once per solve step and not once per Krylov iteration:
the hierarchy, the transfer operators, the device-side operator copies, and the coarsest-level factorization
are all constructed before the iteration begins and are reused, without modification or rebuilding,
by every preconditioner application within that solve.
For the CTAL preconditioner, we emphasize that a static hierarchy does not make the preconditioning operator linear:
because the smoother network contains ReLU activations and biases, the induced map $\bm{r}\rightarrow\bm{M}^{-1}\bm{r}$ is nonlinear,
which is why the flexible variant FGMRES is used rather than standard right-preconditioned GMRES (see \ref{appendix:B}).
For the AMG preconditioner, which is a fixed linear operator, FGMRES coincides with right-preconditioned GMRES in exact arithmetic, so both methods are compared under the same Krylov accelerator.\\

\noindent
All neural-network inference is included in the reported solve times:
each preconditioner application evaluates the network once per smoothing sweep on every non-coarsest level,
so a single V-cycle with $\nu_1 = \nu_2 = 1$ over an L-level hierarchy performs $2(L-1)$ forward passes inside the timed FGMRES loop, and no network output is cached or reused across iterations.
The only precomputed network quantities are the edge-feature encoding and the level-dependent terms used in the fused evaluation described below,
which depend solely on the static matrix entries of each level operator;
they are evaluated once per level during hierarchy construction and charged to setup.
Loading the trained weights from disk and transferring them to the device
occur once at program start and lie outside both timed regions,
with only 37 parameters this cost is negligible relative to every other stage.\\

\noindent
\textbf{Fused network evaluation.}
With $L=1$, the processor in Equation~(\ref{eqProcessor}) and the decoder are affine in the encoded node features,
so the network output admits an exact closed form.
Partitioning $\bm{W} = [\bm{W}_1\,\|\,\bm{W}_2\,\|\,\bm{W}_3]$ according to the concatenation $[\bm{h}_i\,\|\,\bm{h}_j\,\|\,\bm{e}_{ij}]$
and writing the decoder as $\psi_{\mathrm{out}}(\bm{h}) = \bm{w}^{\top}\bm{h} + c$,
the output at a node $i$ with $\mathcal{N}(i)\neq\emptyset$ is
\begin{equation}
	\begin{aligned}
		u_i &= \bm{\alpha}^{\top}\bm{h}_i^{(0)}
		+ \frac{1}{\lvert\mathcal{N}(i)\rvert}\sum_{j\in\mathcal{N}(i)} \bm{\beta}^{\top}\bm{h}_j^{(0)}
		+ \kappa_i,\\
		\bm{\alpha} &= (\bm{I}+\bm{W}_1)^{\top}\bm{w}, \qquad
		\bm{\beta} = \bm{W}_2^{\top}\bm{w}, \qquad
		\kappa_i = \bm{w}^{\top}\Big(\bm{W}_3\,\frac{1}{\lvert\mathcal{N}(i)\rvert}\sum_{j\in\mathcal{N}(i)}\bm{e}_{ij} + \bm{b}\Big) + c.
	\end{aligned}
	\label{eq:fused_network}
\end{equation}
The second term is the product of the mean-aggregation matrix $\bm{M}$,
which has the sparsity pattern of the off-diagonal entries of the level operator and the entries $M_{ij} = 1/\lvert\mathcal{N}(i)\rvert$,
with the vector of node values $\bm{\beta}^{\top}\bm{h}_j^{(0)}$.
One evaluation of the network therefore consists of the pointwise node encoder, two scalar projections per node,
and one sparse matrix-vector product with $\bm{M}$.
The matrix $\bm{M}$, the vectors $\bm{\alpha}$ and $\bm{\beta}$, and the constants $\kappa_i$
are computed from the trained parameters and the static edge encodings once per level during hierarchy construction and are charged to setup.
The trained parameters are used unchanged; the fused form differs from a direct message-passing evaluation only in the order of floating-point operations,
with relative differences of about $10^{-16}$ in the network output on every level
and identical FGMRES iteration counts in all reported timing experiments.
All reported timings use the fused form.\\

\paragraph{Software environment:}
We ran all timing experiments on a workstation with an Intel\textsuperscript{\textregistered}
Core\textsuperscript{TM} Ultra~9 285K CPU (8 performance and 16 efficiency cores), 128~GB of system memory,
and an NVIDIA GeForce RTX 5090 GPU. The software versions are listed in Table~\ref{tab:software_versions}.

\begin{table}[htbp]
	\centering
	\caption{Software versions used for the reported experiments.}
	\label{tab:software_versions}
	\begin{tabular}{lccccc}
		\hline
		Component
		& Python
		& PyTorch
		& PyAMG
		& CUDA toolkit
		& CuPy \\
		\hline
		Version
		& 3.12.10
		& 2.14.1
		& 5.4.1
		& 13.0
		& 13.6.0 \\
		\hline
	\end{tabular}
\end{table}

\paragraph{Numerical precision:} Training and evaluation use different precisions.
The smoother is trained in single precision \texttt{float32}:
the fine-grid operator, transfer operators, edge features and Jacobi scaling are all assembled in \texttt{float32}.
All reported convergence and timing experiments are run in double precision \texttt{float64}.\\

\paragraph{Device synchronization:}
Every timed region is bracketed by explicit device synchronization
(\texttt{torch.cuda.synchronize()} immediately before starting the host timer and immediately before stopping it),
ensuring that asynchronously launched GPU work from one timed region is not attributed to a neighboring region.
Timings are measured using the host monotonic clock \texttt{time.perf\_counter()}.
Consequently, the reported quantities represent end-to-end wall-clock times for the complete host-plus-device region
and include Python dispatch, kernel-launch, library-call, and synchronization overhead in addition to GPU execution time.
We deliberately report wall-clock rather than CUDA-event time because it more closely reflects the cost experienced by a user of the prototype.
On the smaller meshes, the solve phase is limited by the host-side cost of launching GPU kernels,
which depends on the CPU core issuing the launches.
We therefore pinned each timing process to the CPU's performance cores and ran it at high priority.

\bibliographystyle{elsarticle-num-names}
\bibliography{references}

\end{document}